\documentclass{article}
\usepackage{microtype}
\usepackage{graphicx}
\usepackage{array}
\usepackage{booktabs}
\usepackage{longtable}
\usepackage{hyperref}
\usepackage{xurl}
\NewCommandCopy\tocline\addcontentsline

\usepackage[preprint]{icml2027}
\usepackage{amsmath}
\usepackage{amssymb}
\usepackage{mathtools}
\usepackage[capitalize,noabbrev]{cleveref}
\crefname{equation}{Eq.}{Eqs.}
\Crefname{equation}{Eq.}{Eqs.}
\creflabelformat{equation}{#2#1#3}

\input{macros}
\usepackage[most]{tcolorbox}
\definecolor{termbg}{HTML}{23211E}
\definecolor{termfg}{HTML}{F1EEE8}
\definecolor{termdim}{HTML}{A39E94}
\definecolor{termhit}{HTML}{FF9466}
\definecolor{chipbg}{HTML}{ECEAE5}
\newcommand{\termfont}{\fontencoding{T1}\fontfamily{zi4}\selectfont}

\newtcbox{\cmd}{on line, enhanced, frame hidden, colback=chipbg, colupper=black, arc=1.6pt, boxrule=0pt, boxsep=0pt, left=2pt, right=2pt, top=1.1pt, bottom=1.1pt, fontupper=\termfont\vphantom{|}}
\newcommand{\hit}[1]{\textcolor{termhit}{\textbf{#1}}}
\newtcolorbox{terminal}[1][]{enhanced, frame hidden, colback=termbg, colupper=termfg, arc=2.5pt, boxrule=0pt, boxsep=0pt, left=6pt, right=6pt, top=5pt, bottom=5pt, before skip=5pt plus 1pt, after skip=5pt plus 1pt, fontupper=\termfont\fontsize{8.5}{11}\selectfont, before upper={\textcolor{termdim}{\$}\enspace}, #1}

\usepackage{colortbl}
\usepackage{etoolbox}
\definecolor{tabband}{HTML}{E8EAE2}   %
\definecolor{tabtint}{HTML}{F6F3E8}   %
\definecolor{tabrule}{HTML}{BFC2B4}   %
\definecolor{tabmute}{HTML}{5D6152}   %

\newcommand{\tabbase}{\setlength{\aboverulesep}{0pt}\setlength{\belowrulesep}{0pt}\pdfprotrudechars=0 }
\newcommand{\tabstyle}{\small\tabbase\setlength{\extrarowheight}{1.4pt}\setlength{\tabcolsep}{5.5pt}\renewcommand{\arraystretch}{1.07}}
\newcommand{\tabtextstyle}{\small\tabbase\setlength{\extrarowheight}{0.6pt}\setlength{\tabcolsep}{4.5pt}\renewcommand{\arraystretch}{1.24}}
\newcommand{\tabcatalogstyle}{\tabtextstyle\fontsize{8.5}{9.8}\selectfont\setlength{\tabcolsep}{4pt}\renewcommand{\arraystretch}{1.18}}

\newcolumntype{L}[1]{>{\raggedright\arraybackslash}p{#1}}
\newcolumntype{A}[1]{>{\raggedright\arraybackslash\bfseries}p{#1}}
\newcolumntype{N}[1]{>{\raggedright\arraybackslash\exhyphenpenalty=10000 }p{#1}}

\newcommand{\tabhead}{\rule[-4.4pt]{0pt}{13.6pt}}
\newcommand{\tabheadbot}{\rule[-4.4pt]{0pt}{0pt}}
\newcommand{\tabhair}{\arrayrulecolor{tabrule}\specialrule{0.4pt}{0pt}{0pt}\arrayrulecolor{black}}
\newcommand{\tabband}[2]{\rowcolor{tabband}\multicolumn{#1}{l}{\rule[-3.9pt]{0pt}{12.9pt}\textbf{#2}}}
\newcommand{\tabmark}{\rowcolor{tabtint}}
\newcommand{\tabmuted}[1]{\textcolor{tabmute}{#1}}

\newcommand{\tabnotebox}[2][\linewidth]{\parbox[t]{#1}{\fontsize{8}{9.6}\selectfont\color{tabmute}#2}}
\newcommand{\tabnote}[2][\linewidth]{\par\vskip4.5pt\tabnotebox[#1]{#2}}
\newcommand{\tabwithnote}[2]{\sbox0{#1\unskip}\usebox0\par\vskip4.5pt\tabnotebox[\wd0]{#2}}

\newmarks\tabgroupmarks
\newcommand{\tabglue}{\cleaders\hbox to\linewidth{\textcolor{tabrule}{\vrule height0.4pt width\linewidth}}\vskip0.4pt}
\newcommand{\tabgroup}[2]{\noalign{\marks\tabgroupmarks{#2}}\tabband{#1}{#2}\\*\noalign{\nobreak\tabglue\nobreak}}
\newcommand{\tabbreak}{\noalign{\tabglue}}
\newcommand{\tabcontinued}{\textcolor{tabmute}{\textit{\tablename~\thetable{}} (continued)}}
\newcommand{\tabcatalogsize}{\fontsize{8.5}{9.8}\selectfont}
\newcommand{\tabcontband}{\edef\tabgroupnow{\botmarks\tabgroupmarks}\ifx\tabgroupnow\empty\else
\nointerlineskip\hbox to\linewidth{\normalfont\tabcatalogsize\rlap{\textcolor{tabband}{\rule[-3.9pt]{\linewidth}{12.9pt}}}\hskip\tabcolsep\textbf{\tabgroupnow}\hfil}\nobreak\fi}
\makeatletter
\patchcmd{\LT@output}{\copy\LT@head\nobreak}{\copy\LT@head\nobreak\tabcontband}{}{\PackageWarning{tables}{longtable not patched, group headings do not repeat}}
\newcommand{\tabcitetie}{\def\NAT@spacechar{~}\def\NAT@def@citea{\def\@citea{\NAT@separator\penalty-200\ }}\let\NAT@def@citea@space\NAT@def@citea}
\makeatother

\definecolor{claudetxt}{HTML}{A23C0E}
\definecolor{claudestrong}{HTML}{8E2F07}
\definecolor{claudemark}{HTML}{C4501B}
\definecolor{claudewash}{HTML}{F6DFD2}
\definecolor{claudeband}{HTML}{FBF2EC}
\definecolor{gpttxt}{HTML}{1F5A99}
\definecolor{gptwash}{HTML}{E6EFF8}
\definecolor{tealmark}{HTML}{007764}
\definecolor{tealtxt}{HTML}{005C4D}
\definecolor{tealband}{HTML}{ECF5F2}
\definecolor{refwash}{HTML}{ECEEE8}
\tcbset{tabpill/.style={on line, enhanced, frame hidden, arc=2pt, boxrule=0pt, boxsep=0pt, left=3pt, right=3pt, top=1pt, bottom=1pt},
tabtag/.style={tabpill, arc=1.6pt, colupper=white, fontupper=\scriptsize\bfseries\sffamily}}
\newtcbox{\tagA}{tabtag, colback=claudemark}
\newtcbox{\tagB}{tabtag, colback=tealmark}
\newtcbox{\newpill}{tabpill, colback=claudewash, colupper=claudestrong, left=2.2pt, right=2.2pt, top=1.2pt, bottom=1.2pt, fontupper=\bfseries}
\newtcbox{\claudepill}{tabpill, colback=claudewash, colupper=claudestrong, left=2.6pt, right=2.6pt, fontupper=\footnotesize\bfseries}
\newtcbox{\gptpill}{tabpill, colback=gptwash, colupper=gpttxt, fontupper=\footnotesize\bfseries}
\newtcbox{\refpill}{tabpill, colback=refwash, colupper=tabmute, fontupper=\footnotesize}
\newcommand{\toarrow}{\textcolor{claudemark}{$\to$}}

\newcommand{\arxivdate}{December 2026}

\usepackage[T1]{fontenc}
\usepackage[sc]{mathpazo}

\definecolor{linkNavy}{HTML}{1B3F7A}
\hypersetup{linkcolor=linkNavy, citecolor=linkNavy, filecolor=linkNavy, urlcolor=linkNavy}

\makeatletter
\newcommand{\arxivdisplayskips}{%
  \abovedisplayskip 7pt plus 2pt minus 3pt
  \belowdisplayskip \abovedisplayskip
  \abovedisplayshortskip 2pt plus 3pt
  \belowdisplayshortskip 5pt plus 3pt minus 2pt}
\renewcommand{\normalsize}{\@setfontsize\normalsize{9.5}{12}\arxivdisplayskips}
\renewcommand{\small}{\@setfontsize\small{8.5}{10}}
\renewcommand{\footnotesize}{\@setfontsize\footnotesize{8.5}{10.5}}
\newcommand{\arxivcaptionsize}{\@setfontsize\arxivcaptionsize{8.5}{10.6}}
\newcommand{\arxivwidesizes}{%
  \renewcommand{\normalsize}{\@setfontsize\normalsize{10}{12.8}\arxivdisplayskips}%
  \renewcommand{\small}{\@setfontsize\small{9}{10}}%
  \renewcommand{\arxivcaptionsize}{\@setfontsize\arxivcaptionsize{9}{11.2}}%
  \normalsize}
\g@addto@macro\appendixfloats{\arxivwidesizes}
\DeclareCaptionFont{arxiv}{\arxivcaptionsize}
\renewcommand{\section}{\@startsection{section}{1}{\z@}{-0.13in}{0.02in}{\fontsize{12}{14.5}\selectfont\bfseries\raggedright}}
\renewcommand{\subsection}{\@startsection{subsection}{2}{\z@}{-0.10in}{0.01in}{\fontsize{10.5}{13}\selectfont\bfseries\raggedright}}

\renewcommand{\paragraph}{\@startsection{paragraph}{4}{\z@}{2pt plus 1.5pt minus 1pt}{-1em}{\normalsize\bf}}

\AtBeginDocument{\addtolength{\headsep}{4pt}\addtolength{\topmargin}{-4pt}}

\renewcommand{\@makefntext}[1]{\noindent\@makefnmark\,#1}
\makeatother

\makeatletter
\renewcommand{\bibfont}{\fontsize{8.5}{9.7}\selectfont
  \@rightskip=0pt plus 4em \rightskip=\@rightskip \spaceskip=0.25em \hyphenpenalty=500 \interlinepenalty=10000\relax}
\AtBeginDocument{\apptocmd{\thebibliography}{\parfillskip=0pt plus .75\columnwidth\relax}{}{}}
\makeatother
\newcommand{\arxivhairline}{\hrule height 0.4pt}

\newcommand{\arxivheader}{\vspace*{-13.4pt}\arxivhairline\vskip 13pt}

\makeatletter
\long\def\icmltitle#1{\hypersetup{pdftitle={#1}}\thispagestyle{plain}\arxiv@titlelines#1\@nil}
\def\arxiv@titlelines#1: #2\@nil{%
  \hbox to \textwidth{\hfil
    \raisebox{-19pt}{\includegraphics[height=60pt]{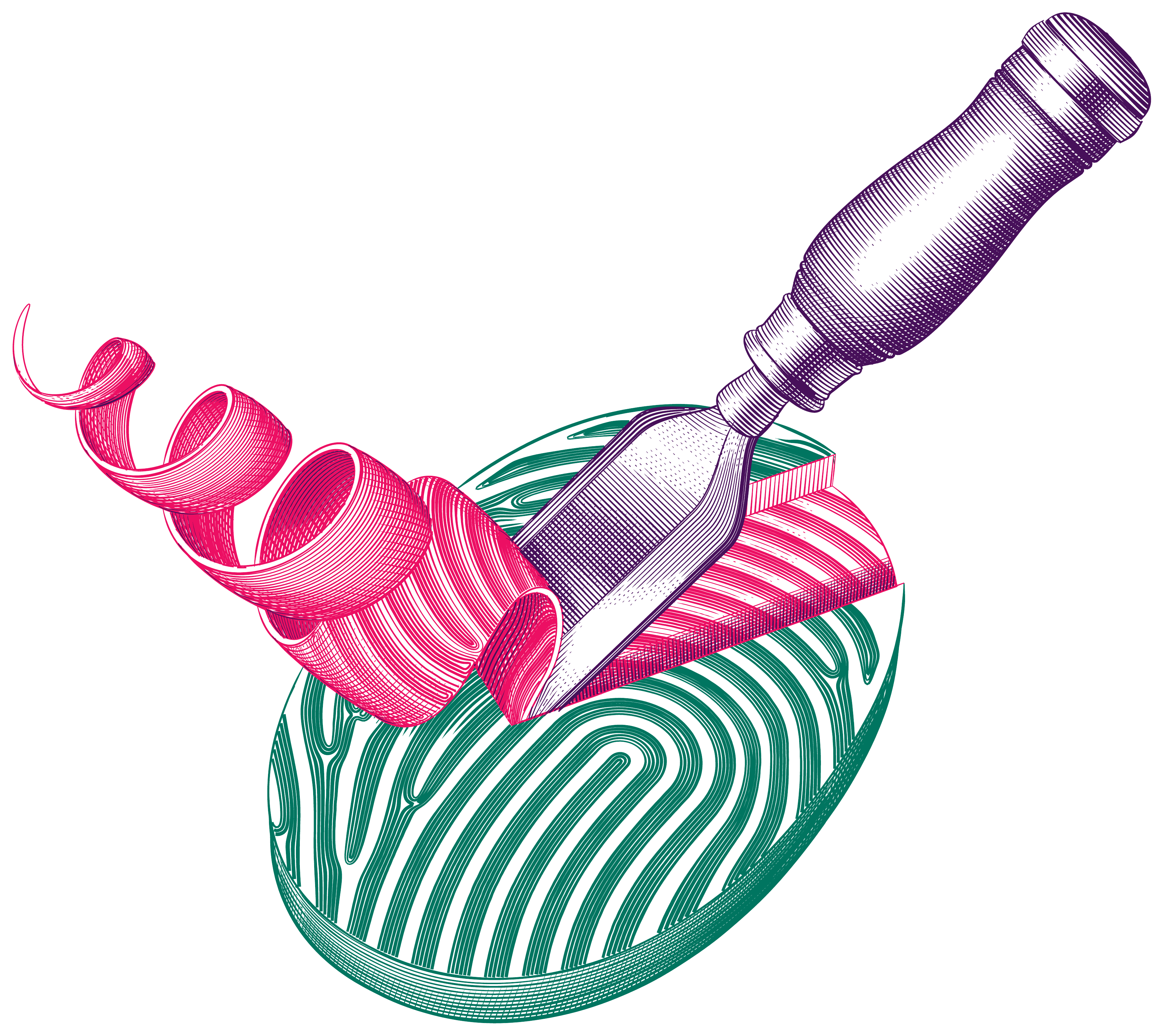}}\hskip 9pt
    {\fontsize{29}{32}\selectfont\bfseries #1}\hfil}%
  \vskip 9pt
  {\centering\fontsize{16}{20}\selectfont\bfseries #2\par}%
  \vskip 8pt}

\newcommand{\arxivlogos}{%
  \hbox to \textwidth{\hfil
    \includegraphics[height=0.32in]{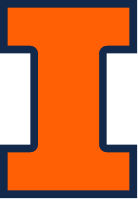}\hskip 18pt
    \includegraphics[height=0.32in, trim=40.4 0 41.2 0, clip]{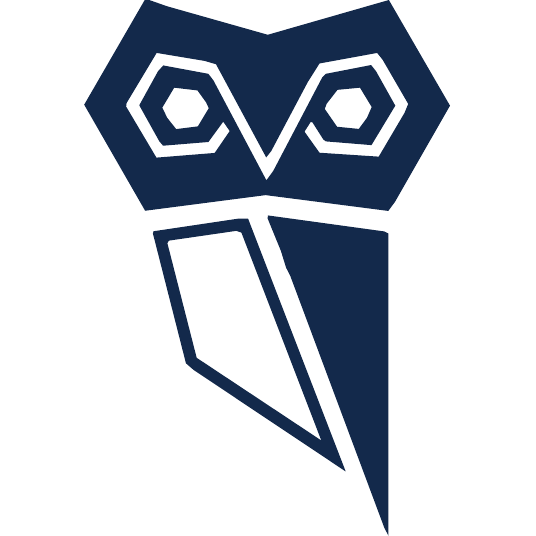}\hfil}}

\renewenvironment{icmlauthorlist}{\begingroup\centering\fontsize{10.5}{15}\selectfont}{\par\endgroup}

\newcommand{\arxivmark}[1]{\raisebox{0.62ex}{\fontsize{6.8}{7}\selectfont#1}}

\renewcommand{\icmlauthor}[2]{%
  \mbox{#1\,\arxivmark{\let\arxiv@sep\@empty
    \@for\arxiv@aff:=#2\do{%
      \ifcsname the@affil\arxiv@aff\endcsname\else
        \stepcounter{@affiliationcounter}%
        \newcounter{@affil\arxiv@aff}%
        \setcounter{@affil\arxiv@aff}{\value{@affiliationcounter}}%
      \fi
      \arxiv@sep\arabic{@affil\arxiv@aff}\def\arxiv@sep{,}}}}%
  \addtofullauthorlist{#1}}

\newcommand{\arxivaffiliation}[1]{\mbox{\arxivmark{\arabic{@affil#1}}\,\csname @affilname\csname the@affil#1\endcsname\endcsname}}
\renewcommand{\printAffiliationsAndNotice}[1]{%
  \global\icml@noticeprintedtrue
  {\renewcommand{\@makefntext}[1]{\noindent##1}%
   \footnotetext[0]{\raggedright#1Correspondence to: \icmlcorrespondingauthor@text.\\\textit{Preprint, \arxivdate.}}}}
\makeatother

\usepackage{adjustbox}
\makeatletter
\let\arxiv@tabular\tabular
\let\arxiv@endtabular\endtabular
\newsavebox{\arxiv@tablebox}
\newcommand{\arxiv@settable}[3]{%
  \sbox\arxiv@tablebox{\arxiv@tabular[#1]{#2}#3\arxiv@endtabular}}
\RenewDocumentEnvironment{tabular}{O{c} m +b}{%
  \arxiv@settable{#1}{#2}{#3}%
  \@for\arxiv@colsep:=4pt,3pt,2pt\do{%
    \ifdim\wd\arxiv@tablebox>1.01\linewidth
      \begingroup
        \ifdim\f@size pt>8.5pt \fontsize{8.5}{9.8}\selectfont\fi
        \ifdim\tabcolsep>\arxiv@colsep \setlength{\tabcolsep}{\arxiv@colsep}\fi
        \arxiv@settable{#1}{#2}{#3}%
        \global\setbox\@tempboxa\box\arxiv@tablebox
      \endgroup
      \setbox\arxiv@tablebox\box\@tempboxa
    \fi}%
  \adjustbox{max width=\linewidth}{\usebox\arxiv@tablebox}}{}
\makeatother
\renewcommand{\tabcatalogsize}{\fontsize{8}{9.4}\selectfont}
\renewcommand{\tabcatalogstyle}{\tabtextstyle\tabcatalogsize\setlength{\tabcolsep}{3.2pt}\renewcommand{\arraystretch}{1.18}}

\newcommand{\arxivlinks}{\vskip 10pt\arxivlogos\vskip 9pt}
\newcommand{\arxivlinkline}{{\centering\fontsize{9.5}{12}\selectfont
  \href{https://github.com/mithils3/ToolMarks}{Code \& Data}%
  \hskip 2.2em
  \href{https://distillation-map.pages.dev}{Interactive Map}\par}}

\renewenvironment{abstract}{%
  \begin{center}%
    \begin{minipage}{0.86\textwidth}%
      {\centering\fontsize{10.5}{13}\selectfont\bfseries Abstract\par}%
      \vskip 5pt
      \fontsize{9.5}{12.2}\selectfont\setlength{\parskip}{0pt}\noindent\ignorespaces
}{%
      \par
    \end{minipage}%
  \end{center}%
  \vskip 4pt
  \arxivlinkline
  \vskip 12pt
  \arxivhairline
  \vskip 14pt
}

\renewcommand{\headrulewidth}{0.4pt}
\RenewDocumentEnvironment{disclaimer}{+b}{%
  \par\addvspace{3pt}\noindent
  \begingroup
  \setlength{\fboxsep}{7pt}\setlength{\fboxrule}{0.4pt}%
  \fcolorbox{black!25}{black!3}{%
    \begin{minipage}{\dimexpr\columnwidth-2\fboxsep-2\fboxrule\relax}\setlength{\parskip}{3pt}%
      \textbf{Disclaimer.}\hskip 1em\ignorespaces #1%
    \end{minipage}}%
  \endgroup
  \par\addvspace{5pt}}{}

\icmltitlerunning{Tool Marks}

\begin{document}

\twocolumn[
  \arxivheader
  \icmltitle{Tool Marks: Tracing Distilled Models Through Their Tool Calls}
\begin{icmlauthorlist}
  \icmlauthor{Mithil Salunkhe}{uiuc,aia}\hskip 1.6em
  \icmlauthor{Shubeeksh Kumaran}{uiuc,aia}\hskip 1.6em
  \icmlauthor{Hunar Pasricha}{uiuc,aia}\\
  \icmlauthor{Xinyun Zhang}{uiuc,aia}\hskip 1.6em
  \icmlauthor{Kevin Zhou}{uiuc,aia}\hskip 1.6em
  \icmlauthor{Volodymyr Kindratenko}{uiuc,ncsa}
\end{icmlauthorlist}
\icmlaffiliation{uiuc}{University of Illinois Urbana-Champaign}
\icmlaffiliation{aia}{AI Alignment @ Illinois}
\icmlaffiliation{ncsa}{National Center for Supercomputing Applications}
\vskip 5pt
{\centering\fontsize{9}{12}\selectfont\arxivaffiliation{uiuc}\hskip 1.2em \arxivaffiliation{aia}\hskip 1.2em \arxivaffiliation{ncsa}\par}
\icmlcorrespondingauthor{Mithil Salunkhe}{\href{mailto:mithils3@illinois.edu}{mithils3@illinois.edu}}
\hypersetup{pdfauthor={Mithil Salunkhe, Shubeeksh Kumaran, Hunar Pasricha, Xinyun Zhang, Kevin Zhou, Volodymyr Kindratenko}, pdfsubject={}}

  \icmlkeywords{Machine Learning}
  \arxivlinks
  \begin{abstract}
  \looseness=-1 Policymakers and frontier labs are increasingly working to prevent illicit distillation, citing missing safeguards, intellectual property, and geopolitical risks.
  However, existing allegations rely on proprietary API traffic while closed models hide their chains of thought, making it difficult for third parties to verify such claims.
  We show that independent stylistic attribution is possible given released weights and public agentic tool calls, which stay visible and leave many equivalent ways to write a command.
  To isolate teachers' stylistic choices, we fine-tune students on tool calls of Anthropic and OpenAI teachers and upweight characters each student predicts better than other students.
  Adjusting for overall predictive skill, we call a suspect Claude-like or GPT-like if it predicts that company's weighted characters better than unrelated models do.
  Our test identifies the company of \textbf{all 158} unseen students across four base models, flagging only \textbf{one of 36} unrelated-model tests.
  Applied to open-weight models released after Claude Opus 4.7, it calls \textbf{60\%} of those from China-based labs Claude-like (18/30), against \textbf{13\%} from other labs (2/15).
  We find that many recent models from China-based labs are unusually good at specifically predicting Claude's stylistic choices in tool calls, beyond what their general skill would suggest.
  More broadly, our toolkit gives outsiders a reproducible starting point for auditing distillation claims.
\end{abstract}

]
\printAffiliationsAndNotice{}

\section{Introduction}
\label{sec:intro}

Knowledge distillation is a widely adopted method for transferring the knowledge or capabilities of a more capable teacher model to a less capable student model by training the student on the teacher's outputs \citep{hinton2015distilling,you2017learning}.
For LLMs specifically, it has become a standard practice for developers to use it to pass the abilities of their largest models to smaller ones that require fewer computational resources to serve, while achieving near parity with their performance \citep{xu2024survey,gemma2024gemma2}.
At the same time, concerns have grown about illicit distillation \citep{anthropic2026distillation}, also called adversarial distillation \citep{openai2026stakes,ostp2026nstm4,gtig2026distillation} or malicious distillation \citep{nsa2026advisory}, in which unauthorized actors collect the outputs of closed frontier models and train their own models on them in violation of the developers' terms of service.
Anthropic reported that DeepSeek, Moonshot and MiniMax generated over 16 million exchanges with Claude through about 24{,}000 fraudulent accounts \citep{anthropic2026distillation}, OpenAI reported disrupting a campaign to extract the protected reasoning of its models \citep{openai2026campaign,openai2026combatting}, and a joint advisory from the NSA, CISA and FBI named six China-based companies that it says distilled U.S.\ frontier models \citepalias{nsa2026advisory}.
Policymakers have started to act, with the Export Controls Modernization Act, passed by Congress in December 2026, calling such campaigns a threat to U.S.\ national security, intellectual property and economic competitiveness.
The Act would require the government to examine detection methods, publicly list the foreign actors and resulting models, and consider the actors for the Bureau of Industry and Security (BIS) Entity List \citep{s6088}.
Illicit distillation also substantially raises the risk of misuse; for example, a distilled model could achieve capabilities close to those of the original model without any of the developer's safeguards.

However, these reports find distillation in the developers' own traffic, using account and request signals such as IP addresses and request metadata.
Independent third-party evaluation of these claims is lacking, in part because the leading closed frontier models do not expose their chain of thought \citep{panfilov2026stealing} and their developers do not share traffic data with outside researchers.
We therefore ask whether these claims can be evaluated from information available to a third party.

\begin{figure}[t]
  \centering
  \includegraphics[width=\columnwidth]{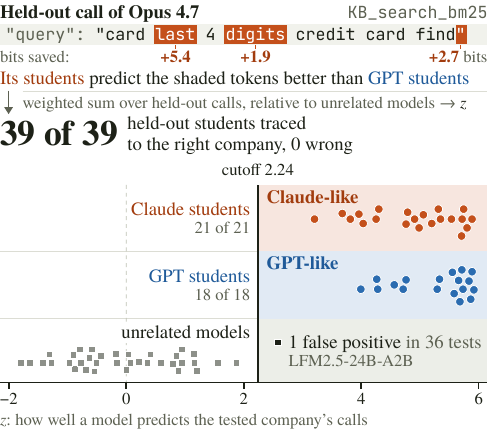}
  \caption{We trace all 39 held-out students to the right company ($z$ relative to unrelated models, cutoff $p = 1.25\times10^{-2}$).}
  \label{fig:overview}
\end{figure}

Our approach rests on a simple observation---even when a frontier model hides its chain of thought, its tool calls remain visible to the user, so a distiller can still train on them directly or use another model to backfill the missing reasoning \citep{zelikman2022star,zhu2026cotfactory}.
Moreover, tool calls offer many stylistically equivalent choices, letting us single out the distinct habits of each candidate teacher.
Since LLMs are increasingly trained in RL environments \citep{xiaomi2026mimov26}, they can pick up the peculiarities of those environments, and we expect these habits to show most in shell commands, whose flags and quotes can often change without changing the result.
To isolate which patterns actually stem from each teacher, we distill our own students on public agent runs of ten closed Anthropic and OpenAI teachers and weight each held-out character by how many bits a teacher's student saves over the other teachers' students (\cref{fig:overview}).
Scoring a suspect's released weights on these weighted characters and calibrating against unrelated open-weight models tests whether the suspect is \emph{Claude-like} or \emph{GPT-like}.

\looseness=-1 Across four base models and half-token budgets, our test identifies all 158 unseen students (including all 39 held-out students in \cref{fig:overview}) with zero wrong-company calls, flags only 1 of 36 unrelated reference tests and 0 of 8 held-out public models, and outperforms published baseline detectors calibrated under the same cutoff (\cref{tab:detectors}).
Applied to open-weight models released after Claude Opus 4.7, 18 of 30 releases from China-based labs are Claude-like against 2 of 15 from labs outside China, excluding documented third-party derivatives (\cref{fig:map}).
Independent of any reference set or cutoff, 15 of 20 post-Opus-5 models from China-based labs score higher on Opus 4.8 than every earlier model (and 5 of 20 on Opus 5), compared with 0 of 20 from other labs (\cref{tab:release-timing}), while newer MiMo and GLM releases adopt Claude's shell habits inside our test and GLM-5.3 adopts Claude's unquoted shell commands on NatureBench.
These results measure tool-call resemblance and leave open how any public model was trained.

Our contributions are threefold:
\begingroup
\setlength{\topsep}{2pt}\setlength{\partopsep}{0pt}\setlength{\parskip}{0pt}
\begin{enumerate}
    \setlength{\itemsep}{2pt}\setlength{\parskip}{0pt}\setlength{\parsep}{0pt}
  \item \textbf{Tool-call attribution test.} We introduce an auditable third-party test that uses only released suspect weights and public agent runs, requiring no private API traffic, hidden chains of thought, or earlier checkpoints.
  \item \textbf{Controlled validation.} We validate the test across \textbf{all 158} students with known teachers (\textbf{0} wrong-company calls), unrelated open-weight reference models (\textbf{1 of 36} false positives), and four baseline detectors calibrated under the same cutoff.
  \item \textbf{Public-model map and controls.} We map open-weight models---finding \textbf{60\%} (18/30) of post-Opus-4.7 releases from China-based labs Claude-like against \textbf{13\%} (2/15) from other labs---and cross-check the gap through release dates, consecutive version jumps, concrete shell habits, and controls for scale, heavy tails, and regional baselines.%
    \footnote{Code: \url{https://github.com/mithils3/ToolMarks}. Interactive map: \url{https://distillation-map.pages.dev}.}%
\end{enumerate}
\endgroup
\section{Related Work}
\label{sec:related}

\paragraph{Distillation detectors.}
Distillation detectors fall into three groups by what they use: earlier checkpoints of the student together with the teacher's reasoning text \citep{rawat2026reference}, syntactic patterns in the student's text \citep[SCOUT;][]{jang2026scout}, and the likelihood of that text under a model of each candidate source \citep[ATLAS;][]{ko2026atlas}.
\citet{rawat2026reference} compare the student with an earlier checkpoint of the same model, and name as the teacher the candidate whose outputs the student predicts better than that checkpoint by the largest margin.
However, this requires access to the model before it has been trained on the distilled data, which the authors note is not always available, and it requires reasoning text, since their teacher identification accuracy drops to zero when only final answers are available (their Table~4).
SCOUT provides the student and each candidate teacher with the same prompts, turns each response into part-of-speech tags, and names the candidate whose sequences of tags are closest to the student's.
ATLAS takes a piece of writing from the student, scores it under a separate model trained on the text of each candidate family, and compares the log-likelihoods token by token.
Both detectors need only model outputs, but both read prose that the student writes, whereas our test reads only the tool commands of agent runs and needs the released weights of the suspect.
Related lines of work infer distillation from output distributions, open-weight signals, or agent tool-use similarity \citep{lee2025quantification,wadhwa2025taught,shi2025detection,chen2026inference,yang2026agentecho}.

\paragraph{Model fingerprinting and watermarking.}
Some fingerprinting methods train a classifier to predict which model generated a given text \citep{sun2025idiosyncrasies}, audit agent identity through tool-use probes \citep{wang2026lidar,wang2026agentprov}, or track inherited fingerprints \citep{modarres2026trace,tian2026contagious}.
While fingerprinting allows the detection of which model wrote a text, our question is which model a student learned from.
Watermarking and antidistillation defenses have the developer mark or perturb a model's outputs in advance \citep{kirchenbauer2023watermark,savani2025antidistillation,xu2026antidistillation}, and the mark can show up in a student trained on them \citep{sander2024radioactive,chang2026basins}.
AuxMark \citep{feng2026auxmark} does the same for agents by inserting extra actions into the teacher's runs.
Our work differs here, since we do not know which watermarks, if any, were placed by other developers.

\paragraph{Similarity across labs.}
\citet{meincke2026great} embeds product ideas from frontier models across seven labs and finds three clusters: one of Claude, DeepSeek, GLM, Kimi and Qwen, one of GPT and one of Gemini.
Our test reads the tool commands of agent runs, and on that different output it also finds models from China-based labs close to Claude.
\section{Problem Setup}
\label{sec:setup}

We consider an auditor who seeks to determine whether a suspect model $M$ was trained on the outputs of a teacher model.
Let $\mathcal{T} = \{T_1, \dots, T_K\}$ denote a set of candidate teachers (\cref{tab:teachers}), each accessible only through an API, which in our experiments are closed models of Anthropic and OpenAI.
Given an input $x$, a teacher $T \in \mathcal{T}$ returns a final output $y \sim p_T(\cdot \mid x)$, and its chain of thought and logits are assumed to be unavailable.
The auditor is assumed to have access to the token log-probabilities $\log p_M(y_t \mid x, y_{<t})$ that $M$ assigns to any supplied text $y = (y_1, \dots, y_n)$, which released weights provide.
A detector is a function that assigns a score $s_T(M) \in \mathbb{R}$ to each suspect $M$ and teacher $T$, computed from these log-probabilities on recorded outputs of the teachers in $\mathcal{T}$.

The log-probabilities are computed on a set $\mathcal{D}_T$ of recorded agent tool calls of each teacher $T$, for which we use trajectories from the banking domain of $\tau^3$-bench \citep{shi2026tauknowledge}.
We split the tasks into a training set $\mathcal{D}_T^{\mathrm{train}}$, on which we train students, and a held-out set $\mathcal{D}_T^{\mathrm{held}}$, on which the final score is computed.
The final output of our test is whether the model is Claude-like, GPT-like or neither.
For each company $c$, let $\mathcal{T}_c \subseteq \mathcal{T}$ denote the set of its closed frontier models, and $\mathcal{S}_c \subseteq \mathcal{T}_c$ the selected ones, those whose own students pass a check on students with known teachers (\cref{sec:method}).

For the null hypothesis, we use a set $\mathcal{R}_c$ of unrelated reference models whose developers are not accused of distillation in any public report and that do not state that they were trained on another lab's outputs.
Under the null hypothesis, $M$ is one more such model.
We write $R$ for an unrelated model and estimate the distribution of its test statistic $v_c(R)$ from the reference models in $\mathcal{R}_c$.
The statistic averages $z_T(M)$, the score $s_T(M)$ in standard deviations of the reference models (\cref{sec:method}), over the selected teachers.
The threshold is $\alpha = 1.25\times10^{-2}$.
We fixed it before the held-out students were scored, and \cref{sec:controls} examines how the results change when it is varied.
Finally, we report the true positive rate on students with known teachers (\cref{sec:known}) and the false positive rate on unrelated models, where we call a model $M$ \emph{Claude-like} (for $c$ = Anthropic) or \emph{GPT-like} (for $c$ = OpenAI) only if
\begin{equation}
  \label{eq:setup}
  \newcommand{\budstrut}{\vphantom{\frac{1}{|\mathcal{S}_c|}\sum_{T \in \mathcal{S}_c}}}
  \overbrace{\Pr_{R}\biggl[\;\underbrace{v_c(R)\budstrut}_{\mathclap{\substack{\text{statistic of an}\\[1.5pt]\text{unrelated model}}}} \;\ge\; \underbrace{\frac{1}{|\mathcal{S}_c|} \sum_{T \in \mathcal{S}_c} z_T(M)}_{\mathclap{\substack{\text{company statistic}\\v_c(M)}}}\;\biggr]}^{\text{$p$-value}} \;\le\; \alpha,
\end{equation}
and no other company has a smaller $p$-value.
These terms describe how a model acts and leave open how it was trained.
\section{Method}
\label{sec:method}

\cref{alg:test} summarizes our test, which trains reference students once (Phase~1) and scores any suspect model in a single forward pass over held-out tool calls (Phase~2).
We start from $\tau^3$-bench, which has public runs of 10 closed Anthropic and OpenAI models on the same tasks, split by seed into 38 training and 39 held-out tasks so every student is scored on unseen runs.
Each student is a one-epoch full fine-tune of Qwen3.5-9B \citep{qwen3.5} on about 110,000 tool-call tokens of one teacher, with loss on tool-call tokens only.
Per teacher run set, we train five seeded students---one for weights $A_T$, one for calibration $C_T$, and three held out---with the same task order within each seed so only the teacher varies.

\paragraph{Bits per character and character weights.}
Because tokenizers differ across models, we divide each token's negative log-probability by its length in characters.
For the $i$-th character of a held-out tool call $y \in \mathcal{D}^{\mathrm{held}} = \bigcup_{T \in \mathcal{T}} \mathcal{D}_T^{\mathrm{held}}$, we record
\begin{equation}
  \label{eq:bits}
  b_M(i) = -\frac{1}{|y_t|}\log_2 p_M(y_t \mid x, y_{<t}),
\end{equation}
where $y_t$ is the token of $M$'s tokenizer containing character $i$.
Each teacher's character weight measures how many bits per character its student $A_T$ saves over the other teachers' students, clipped at zero,
\begin{equation}
  \label{eq:weights}
  w_T(i) = \max\Bigl(0,\; \frac{1}{K-1}\sum_{T' \neq T} b_{A_{T'}}(i) - b_{A_T}(i)\Bigr).
\end{equation}
Clipping drops characters where $A_T$ performs worse and discounts shared tool syntax that every student learns equally.
Across held-out runs, the shared format (such as the \cmd{ToolCall} header) makes up 34\% of characters yet carries only 2\% to 4\% of each teacher's weight, concentrating the score on tool choices and arguments (\cref{fig:overview}).

\begin{algorithm}[t]
  \caption{Tool Marks attribution test}
  \label{alg:test}
  \linespread{1.08}\selectfont
  \begin{algorithmic}[1]
    \STATE {\bfseries Input:} teachers $\mathcal{T} = \bigcup_c \mathcal{T}_c$, calls $(\mathcal{D}_T^{\mathrm{train}}, \mathcal{D}_T^{\mathrm{held}})$, reference sets $\mathcal{R}_c$, suspect $M$, cutoff $\alpha$.
    \STATE \textit{Phase 1: Weights and calibration (once).}
    \STATE For each $T \in \mathcal{T}$, fine-tune students $A_T$ (weights) and $C_T$ (calibration) on $\mathcal{D}_T^{\mathrm{train}}$.
    \STATE Score every student, reference model, and accused model on $\mathcal{D}^{\mathrm{held}}$ via \cref{eq:bits}.
    \STATE For each $T$, compute weights $w_T(i)$ (\cref{eq:weights}) and baseline $B_T$ (\cref{eq:saved}) from all weight students.
    \STATE Fit teacher moments $(\mu_T, \sigma_T)$ on $s_T(R)$ over $R \in \mathcal{R}_c$.
    \STATE Keep $T \in \mathcal{S}_c$ if $C_T$ peaks on $T$ at $p \le \alpha$ and no pre-$T$ accused model passes at $p \le 1.72\times10^{-3}$.
    \STATE Fit company moments $(\mu_c, \sigma_c)$ on $v_c(R)$ over $R \in \mathcal{R}_c$.
    \STATE \textit{Phase 2: Score suspect model $M$.}
    \STATE Run one forward pass of $M$ on $\mathcal{D}^{\mathrm{held}}$ to get $b_M(i)$ (\cref{eq:bits}).
    \FOR{each teacher $T \in \mathcal{T}$}
    \STATE Compute $L_T(M)$, $r_T(M)$ (\cref{eq:saved}), centered $s_T(M)$ (\cref{eq:score}), and $z_T(M)$ (\cref{eq:standard}).
    \ENDFOR
    \FOR{each company $c$}
    \STATE $v_c(M) \leftarrow \frac{1}{|\mathcal{S}_c|}\sum_{T \in \mathcal{S}_c} z_T(M)$; get $p_c(M)$ via \cref{eq:pvalue}.
    \ENDFOR
    \STATE {\bfseries Output:} $c^* = \arg\min_c p_c(M)$ if $p_{c^*}(M) \le \alpha$, else neither.
  \end{algorithmic}
\end{algorithm}

\paragraph{Skill-adjusted score for each teacher.}
For each teacher $T$, we compute $M$'s weighted loss $L_T(M)$, the mean loss $B_T$ of all weight students on the same characters, and their log ratio,
\begin{equation}
  \label{eq:saved}
  \begin{gathered}
    L_T(M) = \frac{\sum_i w_T(i)\,b_M(i)}{\sum_i w_T(i)},\\
    B_T = \frac{1}{K}\sum_{T' \in \mathcal{T}} L_T(A_{T'}), \quad
    r_T(M) = \ln\frac{B_T}{L_T(M)}.
  \end{gathered}
\end{equation}
Dividing by $B_T$ puts teachers of varying difficulty on one relative scale, and taking the logarithm turns multiplicative general capability into an additive shift that cancels when we subtract $M$'s mean over all teachers,
\begin{equation}
  \label{eq:score}
  s_T(M) = r_T(M) - \frac{1}{K}\sum_{T' \in \mathcal{T}} r_{T'}(M).
\end{equation}
Because unrelated models vary more on some teachers than others, we standardize $s_T(M)$ by the mean $\mu_T$ and sample standard deviation $\sigma_T$ over company $c$'s reference models $\mathcal{R}_c$,
\begin{equation}
  \label{eq:standard}
  z_T(M) = \frac{s_T(M) - \mu_T}{\sigma_T}.
\end{equation}

\paragraph{Calibration and $p$-values.}
Calibration students $C_T$ filter out teachers that fail to separate their own student or trigger earlier accused models (\cref{alg:test}, line~7).
This selection keeps all 10 teachers (\cref{tab:teachers}) on our 19 Anthropic and 17 OpenAI reference models (\cref{tab:refs}).

\begin{figure*}[t]
  \centering
  \includegraphics[width=\textwidth]{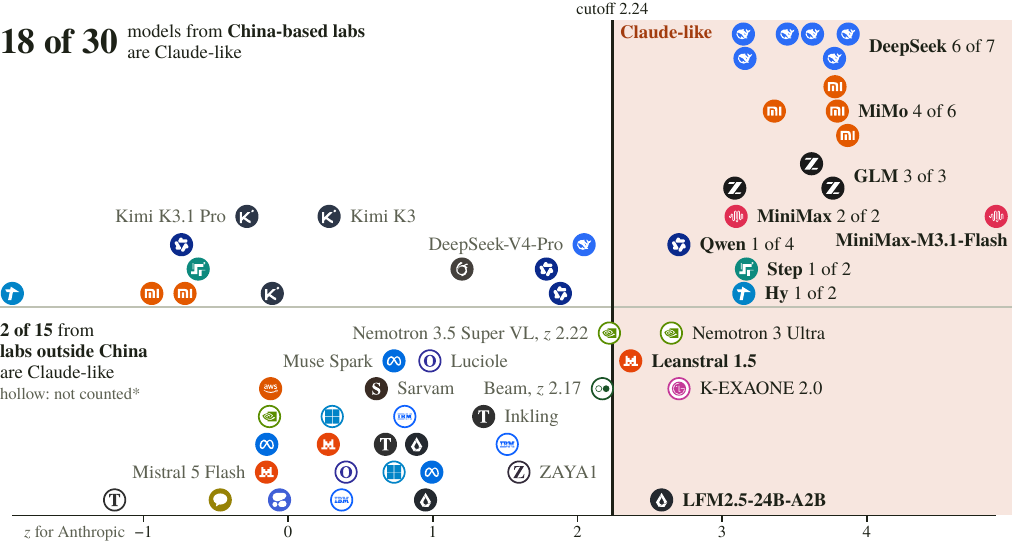}
  \caption{Models from China-based labs released after Opus 4.7 cross the Claude-like cutoff far more often than models from other labs; hollow models are documented third-party derivatives and are not counted.}
  \label{fig:map}
\end{figure*}

Both calibration and suspect $p$-values use the same predictive $t$-test.
For a statistic $f$ ($v_c$ or $s_T$) with sample mean $\mu_f$ and standard deviation $\sigma_f$ over the $m = |\mathcal{R}_c|$ reference models, assuming $f(M)$ and the reference values are i.i.d.\ normal under the null gives
\begin{equation}
  \label{eq:pvalue}
  \Pr_{R}\bigl[f(R) \ge f(M)\bigr] = \Pr\Bigl[t_{m-1} \ge \frac{f(M) - \mu_f}{\sigma_f\sqrt{1 + 1/m}}\Bigr].
\end{equation}
\looseness=-1 When testing a reference model itself, we leave it out of both \cref{eq:standard} and \cref{eq:pvalue}.
In \cref{fig:overview,fig:map}, we plot each company-level $p$-value as its equivalent $z$-score, $z = \Phi^{-1}(1 - p_c)$ (placing the cutoff $\alpha = 0.0125$ at $z = 2.24$), distinct from the per-teacher standardized score $z_T(M)$ in \cref{eq:standard}.
On our running Claude Opus 4.7 \citep{anthropic2026opus47} student (\cref{fig:overview}), this pipeline yields $v_c = 3.66$ for Anthropic ($p = 4.2\times10^{-7} \le \alpha$), identifying it as Claude-like.
\section{Results on Known Answers}
\label{sec:known}

\paragraph{Held-out students.}
To test our method in a controlled setting, we train 39 held-out students, one for each of 13 sets of teacher runs and three training seeds.
Importantly, we froze our character weights and cutoff before we scored these held-out students, so as not to overfit to specific fine-tunes.
Our test correctly identifies every held-out student as Claude-like or GPT-like, with zero wrong-company calls (\cref{tab:known}).
By design, we prioritize a low false positive rate over a low false negative rate, since a false positive could lead to a developer being wrongly accused of distillation.

\begin{table}[b]
  \centering
  \caption{Our test identifies the right company for all 158 students with a known teacher.}
  \label{tab:known}
  \small
\setlength{\tabcolsep}{4pt}
\begin{tabular}{lccc}
  \toprule
  & Right & Wrong & Highest on \\
  Students & company & company & own teacher \\
  \midrule
  Held-out & 39 of 39 & 0 & 39 of 39 \\
  Half the training tokens & 65 of 65 & 0 & 65 of 65 \\
  Other base models & 54 of 54 & 0 & 54 of 54 \\
  \midrule
  Total & 158 of 158 & 0 & 158 of 158 \\
  \bottomrule
\end{tabular}

\end{table}

\paragraph{Calibration students.}
Our test also identifies all 13 calibration students as Claude-like or GPT-like, with zero wrong-company calls.
Since the same students chose the teachers, this count is weaker evidence than the held-out result, where the students had no part in selecting the \mbox{teachers}.

\paragraph{Less training data and other base models.}
A suspect may have trained on fewer of its teacher's runs than our students did, or started from another base model.
We therefore also evaluate students trained on half as many tool-call tokens and students fine-tuned from Granite-4.2-8B, Nemotron-3-Nano-4B, or Qwen3.5-27B, keeping the character weights, selected teachers, and cutoff unchanged.
Every one of these students is traced to the right company with zero wrong-company calls.
Together with the held-out set, our test identifies all 158 unseen students and peaks on each student's own teacher (\cref{tab:known}).

\paragraph{Repeat training runs.}
To check that our test still identifies students when other training seeds set the weights and are tested, we reassign seed roles across 20 repeats; in every repeat, all 13 students are traced to the right company with zero wrong-company calls.

\paragraph{Unrelated models.}
To evaluate our test on unrelated models, we take out one unrelated model of the reference set at a time and treat it as a student.
Across 36 leave-one-out tests, 1 model is identified---LFM2.5-24B-A2B, as Claude-like (0.45 expected at $\alpha$; 95\% upper bound 0.145).
For further validity, we scored 8 held-out public models after fixing the character weights and cutoff, and none was identified as Claude-like or GPT-like.
Together, these results show that our test rarely identifies a model with no link to the teachers, so a positive result on a public model (\cref{sec:map}) is unlikely to be a chance match.

\begin{table}[!b]
  \centering
  \caption{Only our test identifies all ten calibration students and reaches 1.00 AUROC for both companies.}
  \label{tab:detectors}
  \small
\setlength{\tabcolsep}{2.2pt}
\begin{tabular}{lcccc}
  \toprule
  & \multicolumn{2}{c}{AUROC} & \multicolumn{2}{c}{Our cutoff} \\
  \cmidrule(lr){2-3}\cmidrule(lr){4-5}
  Detector & Anthropic & OpenAI & Students & FP \\
  \midrule
  \citet{rawat2026reference} & 0.56 & 0.95 & 0/10 & 1/16 \\
  ATLAS \citep{ko2026atlas} & 1.00 & 0.88 & 7/10 & 0/16 \\
  SCOUT \citep{jang2026scout} & 0.94 & 1.00 & 7/10 & 0/16 \\
  \citet{sun2025idiosyncrasies} & 0.36 & 1.00 & 0/10 & 1/16 \\
  Ours & 1.00 & 1.00 & 10/10 & 1/16 \\
  \bottomrule
\end{tabular}
\tabnote{Ten calibration students and 16 unrelated reference tests (9 Anthropic, 7 OpenAI without \texttt{gpt-oss}). Every baseline is calibrated with our leave-one-out cutoff ($\alpha = 1.25\times10^{-2}$).}

\end{table}

\paragraph{Comparison with published detectors.}
We also evaluate \citet{rawat2026reference}, ATLAS \citep{ko2026atlas}, SCOUT \citep{jang2026scout}, and a supervised classifier \citep{sun2025idiosyncrasies} on ten calibration students and an unrelated reference subset (9 Anthropic and 7 OpenAI models).
Because their default rules are not calibrated to abstain on unrelated models, we compare all methods by threshold-free AUROC and our shared leave-one-out cutoff at $\alpha = 1.25\times10^{-2}$ (\cref{tab:detectors}).
Only ours reaches 1.00 AUROC on both companies and identifies all 10 students (1 false positive in 16 tests), while ATLAS and SCOUT identify 7 of 10 (0 false positives) and \citet{rawat2026reference} and the classifier identify none.

\begin{table}[!b]
  \centering
  \caption{Of the models released after Opus 5, 15 of 20 from China-based labs and none from other labs score higher on Opus 4.8 than all 126 earlier models.}
  \label{tab:release-timing}
  \small
\begin{tabular}{lcc}
  \toprule
  Teacher & China-based labs & Other labs \\
  \midrule
  Claude Opus 5 & 5 of 20 & 0 of 20 \\
  Claude Fable 5 & 14 of 20 & 0 of 20 \\
  Claude Opus 4.8 & 15 of 20 & 0 of 20 \\
  Claude Opus 4.7 & 0 of 20 & 0 of 20 \\
  Claude Opus 4.6 & 0 of 20 & 0 of 20 \\
  Claude Opus 4.5 & 0 of 20 & 0 of 20 \\
  \midrule
  GPT-5.6 Sol & 3 of 20 & 3 of 20 \\
  GPT-5.5 & 1 of 20 & 1 of 20 \\
  GPT-5.4 & 3 of 20 & 2 of 20 \\
  GPT-5.2 & 0 of 20 & 1 of 20 \\
  \bottomrule
\end{tabular}

\end{table}

\section{A Map of Public Models}
\label{sec:map}

\begin{disclaimer}
  We apply our test to public models, whose training has been the subject of intense debate \citetext{\citealp{anthropic2026misuse,openai2026campaign}; \citetalias{nsa2026advisory}; \citealp{claburn2026anthropic}}.
  Our test covers 10 teachers and one tool domain, and we evaluated it on students that each learn from a single teacher, whereas a public model may learn from several teachers over many stages of training.
  A positive result means that a model's tool calls \textbf{\mbox{resemble}} those of a company's models, and \textbf{we do not claim that it conclusively establishes distillation}.
  Similarly, \textbf{a negative result does not establish that no distillation occurred}.
  We invite readers to weigh the evidence and draw their own conclusions, and we encourage the community to extend these results.
\end{disclaimer}
\mapfootnotetext{fig:map}{Documented as trained on outputs or weights of another lab's model.}

Across open-weight models, releases from China-based labs are Claude-like far more often than those from labs outside China (\cref{fig:map}).
Of the 30 models from China-based labs released after Opus 4.7, 18 are Claude-like, against 2 of the 15 from labs outside China, or 4 of 29 when hollow models are counted.
This gap persists under heavier-tailed nulls, stricter cutoffs, lab-level tests, and China-based lab controls (\cref{sec:controls}).

\paragraph{A reference-free check from release dates.}
Because our main test relies on a reference set and a significance cutoff, release dates provide an independent check that requires neither---no model can have trained on a teacher before that teacher was released.
Comparing post-Opus-5 releases against all 126 earlier models, most releases from China-based labs exceed every earlier model on Opus 4.8 and Fable 5, whereas none from other labs does (\cref{tab:release-timing}).
Splitting eight weeks earlier at the release of Opus 4.8 produces the same gap.
Newer models in general do not explain this shift, since on GPT-5.6 Sol, released shortly before Opus 5, both groups exceed earlier models at the same low rate.

\begin{figure}[!b]
  \centering
  \includegraphics[width=\columnwidth]{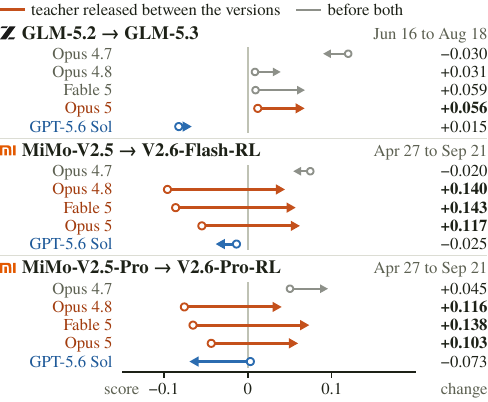}
  \caption{Between a lab's two versions, scores rise on the newest Claude models and fall or rise less on Opus 4.7 and \mbox{GPT-5.6 Sol}.}
  \label{fig:jumps}
\end{figure}

\paragraph{(1) Score jumps in GLM and MiMo.}
\cref{fig:jumps} shows that newer GLM and MiMo releases move specifically toward recent Claude models, while scores on Opus 4.7 and the contemporaneous GPT-5.6 Sol fall or rise less.
For GLM, Z.ai attributes the gain of GLM-5.3 over GLM-5.2 entirely to post-training on the same base model \citep{zhipu2026glm53}.\footnote{The model card states: ``GLM-5.3 uses the same base model as GLM-5.2 --- every gain comes from post-training.''}
Although the jump appears at two separate labs (which could still share public data or each other's models), GLM-5.2 already accounts for roughly a quarter of GLM's rise on Opus 5 and GLM-5.3 rises just as much on Fable 5, so this pair shows a post-training shift toward recent Claude models without pinning it to Opus 5 alone.

\paragraph{(2) Flags of a file search.}
\mapfootnotetext{fig:map}{Documented as trained on outputs or weights of another lab's model.}%
To see why Claude-like models score high, we examine what we term ``style markers''---habits of Claude models that their students predict in fewer bits than GPT students.
For example, Opus 5 uses \cmd{-ril} to list files containing a phrase:
\begin{terminal}
  grep\hit{ -ril} "atm fee" . | head -50
\end{terminal}
\noindent\looseness=-1
Claude students predict \cmd{-ril} in roughly half as many bits as GPT students, and both MiMo and GLM drop to that same low cost in their newer versions (\cref{tab:style-markers}).
\begin{table}[t]
  \centering
  \caption{Newer MiMo and GLM versions adopt Claude's \mbox{\texttt{grep -ril}} cost, and GLM-5.3 also its unquoted shell habits. The Claude column shows the Claude student mean for \mbox{\texttt{grep -ril}} and Opus 5 for NatureBench.}
  \label{tab:style-markers}
  \tabstyle
\setlength{\tabcolsep}{2.3pt}
\renewcommand{\arraystretch}{1.15}
\begin{tabular}{lrrrr}
  \toprule
  \tabhead Model / command & \textcolor{tabmute}{Earlier} & \textcolor{claudestrong}{\textbf{Newer}} & \textcolor{claudemark}{Shift} & \textcolor{claudetxt}{Claude} \\
  \midrule
  \rowcolor{claudeband}\multicolumn{5}{l}{\rule[-4.2pt]{0pt}{13.6pt}\tagA{A}\enspace\textbf{\texttt{grep -ril} loss} \textcolor{tabmute}{\footnotesize(bits $\downarrow$, $\tau^3$-bench)}} \\
  \tabhair
  MiMo-V2.5 \toarrow{} V2.6-Flash-RL & \tabmuted{7.85} & \newpill{3.24} & \textcolor{claudemark}{$-$4.61} & \textcolor{claudetxt}{5.30} \\
  GLM-5.2 \toarrow{} GLM-5.3 & \tabmuted{7.02} & \newpill{3.66} & \textcolor{claudemark}{$-$3.36} & \textcolor{claudetxt}{5.30} \\
  \tabhair
  \multicolumn{5}{l}{\rule[-3.8pt]{0pt}{12.5pt}\textcolor{tabmute}{\footnotesize Baselines:}\enspace\gptpill{GPT students 9.78}\enspace\refpill{Ref.\ models 12.50}} \\
  \midrule
  \rowcolor{tealband}\multicolumn{5}{l}{\rule[-4.2pt]{0pt}{13.6pt}\tagB{B}\enspace\textbf{Unquoted shell} \textcolor{tealtxt}{\footnotesize(GLM-5.2 $\to$ 5.3, NatureBench \% $\uparrow$)}} \\
  \tabhair
  \cmd{echo -{}-{}-} & \tabmuted{0\%} & \newpill{58\%} & \textcolor{claudemark}{$+$58\%} & \textcolor{claudetxt}{52\%} \\
  \cmd{sed -n 1,20p} & \tabmuted{0\%} & \newpill{27\%} & \textcolor{claudemark}{$+$27\%} & \textcolor{claudetxt}{50\%} \\
  \tabhair
  \multicolumn{5}{l}{\rule[-3.8pt]{0pt}{12.5pt}\textcolor{tabmute}{\footnotesize Other (\texttt{sed}):}\;\claudepill{Qwen3.8-27B 20.9\%}\;\refpill{Muse/Gemma~4: 0\%}} \\
  \bottomrule
\end{tabular}

\end{table}
Lowercase \cmd{r} is stylistic, since GPT models use \cmd{-R} in 93\% of recursive searches while recent Claude models never do.
Even removing all \cmd{grep} calls leaves the gap between China-based labs and other labs intact, so no single shell habit drives the result.

\paragraph{(3) Quotes in shell commands.}
Outside our test, newer versions from several China-based labs also pick up Claude's shell habits on NatureBench \citep{wang2026naturebench}.
Opus 5 drops quotes around \cmd{echo -{}-{}-} and \cmd{sed -n 1,20p} in roughly half of its uses even though the quoted forms print the same, and in the same version of Claude Code, GLM-5.3 adopts both habits from zero in GLM-5.2 (\cref{tab:style-markers}).

\paragraph{(4) Resemblance outside the shell.}
A student picks up its teacher's habits where a step can be written in many equivalent ways, and shell commands are the clearest case.
Removing them should therefore shrink the gap, and it does---9 of 30 models from China-based labs stay Claude-like against 5 of 29 from other labs.
The test itself does not need them, since all 21 held-out Claude students still pass.

\paragraph{Peculiarities and divergence from external reports.}
\looseness=-1\easybreak Our public map does not merely echo external reports \citetext{\citetalias{nsa2026advisory}; \citealp{anthropic2026distillation}}, and surfaces several instructive cases.
Although those reports name Moonshot, only one of its five models (Kimi K2.5) crosses our cutoff.
Kimi K3 predicts both Claude and GPT tool calls more accurately than any other later model, even sharing signature shell habits from both companies---so subtracting its ten-teacher mean cancels both signals.
Subsequent RL in Kimi K3.1 Pro then raises its loss on Anthropic tool calls more than on OpenAI's, pushing it further from Claude.
Conversely, Hy4 is the sole model of 2026 identified as GPT-like---relative to its base checkpoint, post-training shifts it toward newer GPT models while leaving it behind on Opus 4.7, yet the call sits near the cutoff and disappears under heavier-tailed nulls (with centering also making GPT-like calls structurally rare, \cref{sec:limitations}).
Across labs, release timing, and shell habits, the map points to a consistent pattern that holds well beyond any single model.
At the same time, individual edge cases can sit near the cutoff or blend signals from multiple companies, so in \cref{sec:controls} we test whether alternative explanations---including model scale, heavier-tailed nulls, and regional baselines---can account for the gap.
\section{Controls and Robustness}
\label{sec:controls}

To account for explanations of a shared style other than direct distillation and to check the statistical significance of our results, we run a series of control experiments (\cref{tab:controls}).

\begin{table}[!b]
  \centering
  \caption{The lab gap persists across stricter cutoffs, heavier-tailed nulls, lab-level tests, and China-based lab controls.}
  \label{tab:controls}
  \small
\setlength{\tabcolsep}{3pt}
\begin{tabular}{@{}lcc@{}}
  \toprule
  Control check & China-based & Other \\
  \midrule
  Main test (after Opus 4.7, $t_{18}$) & 18 of 30 & 2 of 15 (4/29) \\
  Heavy-tailed null ($t_3$, $3.36$) & 17 of 30 & 0 of 29 \\
  Stricter cutoff ($p \le 0.001$) & 16 of 30 & 0 of 29 \\
  Larger than references ($>128$B) & 16 of 25 & 0 of 4 (2/8) \\
  By lab (excl.\ hollow, $p = 0.044$) & 7 of 9 & 2 of 8 \\
  \midrule
  Null: 12 China-based base models & 20 of 30 & -- \\
  Null: 20 pre-Opus-4.5 China-based & 21 of 30 & -- \\
  Pretrained base models & \multicolumn{2}{c}{0 of 38} \\
  All pre-Opus-4.5 models & \multicolumn{2}{c}{0 of 53} \\
  \bottomrule
\end{tabular}
\tabnote{Parentheses include hollow models.}

\end{table}

\paragraph{Heavier-tailed null.}
Overlapping training data could yield heavier null tails than a normal model assumes, which small reference sets can understate.
Running a Shapiro--Wilk test \citep{shapiro1965analysis} on $v_c$ shows no departure from normality, and leave-one-out reference tests match the expected false positive rate.
Because small reference sets still have limited power to detect heavy tails, we stress-test normality with a calibrated $t_3$ null, the heaviest-tailed integer $t$ distribution with finite variance.
Under this heavier tail, all 39 held-out students still pass with zero reference false positives, and every Claude-like call outside China disappears while the China-based gap persists (\cref{tab:controls}).

\paragraph{Model size and general ability.}
To test whether higher capability alone causes models to converge on Claude's style, we check whether scale, recency, or general tool skill explains the gap.
Even among models larger than our largest reference, most models from China-based labs are Claude-like, while none from other labs (excluding hollow models) crosses the cutoff (\cref{tab:controls}).
Across post-Opus-4.7 models, adjusting for log parameter count, release date, and general tool skill (mean $r_T$) leaves the China-based gap in $v_c$ intact and slightly larger than unadjusted.
Recent capable models outside China (Muse Spark Open, Ergo, and Inkling 2 Mini) likewise score below zero on Opus 4.8.

\paragraph{Regional style and base models.}
A shared regional coding or pretraining style could also produce Claude-like scores, so we evaluate pretrained base models and earlier releases from China-based labs.
Replacing our reference set with China-based base models or pre-Opus-4.5 China-based releases absorbs any pre-existing regional baseline directly into the null mean and spread, yet most post-Opus-4.7 models from China-based labs still cross the cutoff (\cref{tab:controls}).
Under the main test, no pretrained base model and no pre-Opus-4.5 model from any lab crosses the cutoff, and routine post-training does not systematically shift models toward Claude, as Anthropic scores fall relative to the base checkpoint in 18 of 35 paired releases.

\paragraph{Public trajectories and benchmark exposure.}
\looseness=-1 We also check whether public Claude trajectories or memorization of $\tau^3$-bench runs drive our scores.
Public coding datasets like SWE-smith and R2E-Gym (8.3k runs combined; \citealp{yang2025swesmith, jain2025r2egym}) are small beside frontier post-training, where MiMo-V2.6 alone runs roughly 750k RL rollouts \citep{xiaomi2026mimov26}, and no pretrained base model crosses the cutoff.
Moreover, four models documented as fine-tuned on 2025 Claude coding runs (FrogBoss, FrogMini, SWE-agent-LM, and R2EGym) show the opposite behavior, with strong resemblance outside shell calls and weak resemblance inside them, though all four use Qwen bases and predate Opus 4.8.
Finally, when we score only unguessable benchmark details (account IDs, free text, and tool names), most held-out students are still identified while no public model is, and removing the 9 public models that show any sign of benchmark exposure leaves the lab gap intact ($p = 0.0055$).

\paragraph{Design choices.}
\looseness=-1 We ablate our design choices to check whether the results depend on a specific cutoff, reference set, score formula, or task subset.
Tightening the model-level threshold more than tenfold to $p \le 0.001$ still leaves most post-Opus-4.7 models from China-based labs Claude-like while clearing all models from other labs, every held-out student passes at half or double $\alpha$, and a small-sample lab-level test confirms the gap at $p = 0.044$ (\cref{tab:controls}).
Dropping any single reference family, splitting references by size, or omitting any single held-out task leaves every held-out student identified with zero wrong-company calls and preserves the public-model gap.
Across 120 score variants varying the loss transform, standardization, and teacher subset, 118 favor China-based labs.
\section{Limitations \& Future Work}
\label{sec:limitations}

\subsection{Limitations}
\paragraph{Similarity and training.}
Our test measures how Claude-like a model is, but cannot conclusively establish that distillation took place \citep{zhang2024membership}.
Part of the reason is ambiguous cases, such as hollow models, which may inherit tool-call habits from another lab's model \citep{tian2026contagious}.
Moreover, shared RL environments and post-training data may induce similar shell habits, which our test cannot rule out.
\paragraph{Scope and threat model.}
\looseness=-1 Our tested scope is limited to two companies, ten teacher models, and one tool domain ($\tau^3$-bench banking), and we cannot test closed API-only models.
Moreover, because we center scores across all ten teachers, a model distilled from a mixture of both companies can appear negative for both, which partly explains why only 1 of 90 public models is called GPT-like.
We also leave open how robust our method is to broader training and evasion regimes, such as cross-domain distillation, multi-teacher mixtures, further post-training \citep{jang2026scout}, and shell-command rewriting.

\subsection{Future Work}
\label{sec:future-work}
\begingroup
\setlength{\topsep}{2pt}\setlength{\partopsep}{0pt}
\begin{enumerate}
    \setlength{\itemsep}{2pt}\setlength{\parskip}{0pt}\setlength{\parsep}{0pt}
  \item \textbf{Broader labs, harnesses, and benchmarks.} Adding teachers from Google, Meta, and xAI would weaken two-company centering cancellation and widen the teacher map. Testing across multiple harnesses and judgment-based tasks would lower single-harness dependence and probe broader traits.
  \item \textbf{Alternative baselines and closed APIs.} Replacing all-teacher centering with an external baseline could handle multi-teacher mixtures, while API log-probabilities or black-box estimates would cover closed suspects.
  \item \textbf{Stronger evasion regimes.} Stress-testing evasion requires cross-domain, multi-teacher, RL-shifted, and shell-rewritten students.
\end{enumerate}
\endgroup
\section{Conclusion}
\label{sec:conclusion}

We set out to ask whether an outside party can trace which company's models a suspect resembles using only public tool calls and open-weight log-probabilities.
Our core thesis holds---even when frontier labs hide chains of thought and outsiders lack private API traffic, independent researchers can build auditable distillation-attribution tests from public agent runs.
Calibrated against unrelated open-weight models, these tool calls carry enough stylistic signal to separate companies, identifying all 158 unseen students with zero wrong-company calls and rare reference false positives.
Across released open-weight models, the gap between models from China-based labs and labs outside China persists across our controls and is reinforced by orthogonal checks---release-date ordering, consecutive version jumps, and unquoted shell habits on external benchmarks.
Because an individual positive score measures tool-call resemblance while a negative score cannot clear mixed or RL-shifted models, the evidentiary weight lies in this aggregate pattern, giving researchers, developers, and policymakers a reproducible starting point for studying model provenance as agentic workflows become central to frontier capability.

\section*{Impact Statement}

Due to the geopolitically sensitive nature of this work, our public-model results could affect discourse around AI regulations, export restrictions, and model licensing beyond their technical scope.
As noted in our disclaimer in \cref{sec:map}, this work makes no accusations of unauthorized training; any public score should be weighed alongside independent evidence so legitimate open-weight development on public coding corpora is not penalized.
We foresee two issues from publishing this test: a false positive or an over-strong reading of a positive result could cause unwarranted reputational damage, and a distiller could misuse the public method to rewrite traces and evade detection.
At the same time, keeping distillation verification tied solely to private API traffic logs prevents independent scrutiny.
Thus, we see a larger positive impact in releasing an auditable method that lets outside auditors, researchers, and developers test distillation claims from public weights and build stronger tools against the risks of illicit distillation outlined in \cref{sec:intro}.
\section*{AI Disclosure Statement}

We used large language model assistants, specifically Claude (via Claude Code) and Gemini, during implementation and manuscript preparation.
These tools assisted with experiment code and cluster runs, figure and table scripts, appendix prose and selected descriptive passages, copy-editing, and checks of reported numbers against source files.
The authors conceived the method, statistical test, and controls, and wrote the majority of the main-body text themselves.
All code, run outputs, numerical checks, figures, tables, and citations were reviewed by the authors and verified against stored logs and primary sources.
The authors take full responsibility for all claims, analyses, and content in this paper.

\nocite{desai2026unmask,jahan2025blackbox,cheung2026military,musk2026testimony}
\bibliographystyle{icml2027}
\bibliography{refs}

\newpage
\appendix
\crefalias{section}{appendix}\crefalias{subsection}{subappendix}\crefalias{subsubsection}{subsubappendix}
\addtocontents{toc}{\protect\appendixstart}
\onecolumn
\appendixfloats
\section*{Appendix Contents}
\vspace{-0.3em}
\noindent\rule{\textwidth}{0.6pt}
\appendixcontents
\vspace{0.5em}
\noindent\rule{\textwidth}{0.6pt}

\clearpage
\section{Experimental Setup}
\label{app:setup}

\subsection{Teachers, Tasks, and Held-Out Runs}
\label{app:heldout-runs}

Each trajectory comes from the banking domain of $\tau^3$-bench \citep{shi2026tauknowledge}, where an agent assists a customer played by GPT-5.2 and searches a knowledge base before replying.
Public leaderboard submissions provide 13 run sets across the candidate teachers (\cref{tab:teachers}).
Opus 4.7 and GPT-5.5 each contribute both May and July 2026 submissions, while GPT-5.2 contributes runs with high reasoning effort and with none.

\begin{table}[!htbp]
  \centering
  \caption{The ten candidate teachers, all of which teacher selection keeps.}
  \label{tab:teachers}
  \tabstyle
\begin{tabular}{llr}
  \toprule
  \tabhead Company & Teacher & Released \\
  \midrule
  \textbf{Anthropic} & Claude Opus 4.5 \citep{anthropic2025opus45} & 2025-11-24 \\
  & Claude Opus 4.6 \citep{anthropic2026opus46} & 2026-02-05 \\
  & Claude Opus 4.7 \citep{anthropic2026opus47} & 2026-04-16 \\
  & Claude Opus 4.8 \citep{anthropic2026opus48} & 2026-05-28 \\
  & Claude Fable 5 \citep{anthropic2026fable5} & 2026-06-09 \\
  & Claude Opus 5 \citep{anthropic2026opus5} & 2026-07-24 \\
  \tabhair
  \textbf{OpenAI} & GPT-5.2 \citep{openai2025gpt52} & 2025-12-11 \\
  & GPT-5.4 \citep{openai2026gpt54} & 2026-03-05 \\
  & GPT-5.5 \citep{openai2026gpt55} & 2026-04-23 \\
  & GPT-5.6 Sol \citep{openai2026gpt56sol} & 2026-07-09 \\
  \bottomrule
\end{tabular}

\end{table}

To evaluate every teacher on the same customer problems, we retain only tasks where every submission called a tool in its first trial.
That filter keeps 77 of 97 tasks, partitioned with seed 20261029 so no scenario overlaps between training and evaluation.
The split assigns 38 tasks to student training and 39 to held-out scoring.
Because earlier reference reads lacked Fable 5's held-out runs, all main counts score the remaining 468 of 507 runs while keeping Fable 5 among the candidate teachers.
On the Opus 4.7 student of \cref{sec:method}, omitting those runs shifts $s_T$ on Opus 4.7 from 0.3755 to 0.3714.

\subsection{Student Training Procedure}
\label{app:training}

Within each seed, every student trains on the same volume of tool-call text from the same tasks so that only the teacher varies.
Matching by run count alone would favor teachers with longer trajectories, so every student steps through the same tasks in seeded order across all four trials (allowing a customer request to recur).
Because GPT-5.2 without reasoning emits the fewest tool-call tokens, we follow its run order and match each other teacher's token count until every student reaches the budget in \cref{tab:training}.
Each student completes one-epoch full fine-tuning under the shared recipe in \cref{tab:training}, with loss restricted to tool-call tokens.
For the repeat checks of \cref{sec:known}, we reassign the weight, calibration, and held-out roles of \cref{sec:method} across the five seeds.

\begin{table}[!htbp]
  \centering
  \caption{Shared training recipe for the 65 Qwen3.5-9B students.}
  \label{tab:training}
  \tabstyle
\setlength{\tabcolsep}{4pt}
\begin{tabular}{ll}
  \toprule
  \tabhead Setting & Value \\
  \midrule
  Base model & Qwen3.5-9B \citep{qwen3.5}, all weights trained \\
  Tool-call tokens per student & 110,000, within 2\% \\
  Epochs & 1 \\
  Optimizer & 8-bit AdamW \citep{loshchilov2019adamw,dettmers2022bit}, $\beta = (0.9, 0.95)$ \\
  Weight decay & 0.01 \\
  Learning rate & $10^{-5}$, constant, no warm-up \\
  Gradient clipping & global norm 1.0 \\
  Batch & the student's runs of one step, loss averaged over their tool-call tokens \\
  Optimizer steps, seeds 3 to 5 & 25, 26 and 29 \\
  Precision & bf16 \\
  \tabhair
  Maximum sequence length & 131,072 tokens \\
  Prompt & chat template of Qwen3.5-9B, without the agent's sentences to the customer \\
  Tokens with a loss & each tool call, from the first token after the generation prompt to the end-of-turn token \\
  \tabhair
  Trainer seed & $41 + k$ for seed $k$ \\
  Hardware & one GH200 per student \\
  Wall-time limit, seeds 3 to 5 & 9 minutes per student (11 for two students) \\
  \bottomrule
\end{tabular}

\end{table}

\subsection{Log-Probability Scoring and Prompt Formatting}
\label{app:reading}

For \cref{eq:bits}, we extract tool-call token log-probabilities in one forward pass per held-out run.
Reference and public models are scored with vLLM \citep{kwon2023vllm} at released weight precision, while trained students are scored in PyTorch \citep{paszke2019pytorch} using bf16 weights with a float32 output layer.
Each model uses its own tokenizer and chat template, with character offsets mapping tokens to text and $B_T$ in \cref{eq:saved} computed over the exact same characters so vocabulary differences do not skew the ratio.

Every run uses one system prompt and the task text of the May 2026 Opus 4.7 submission, keeping only tool calls and tool results so the context matches student training without free-form agent prose.
An earlier prompt script left those agent sentences in the first reads of most reference models.
We reread the affected models without them and use those corrected reads throughout.
On the first reference sets, stripping those sentences left all 13 calibration and 39 held-out students identified correctly.

\subsection{Reference Model Sets and Teacher Selection}
\label{sec:refsets}

A model enters $\mathcal{R}_c$ (\cref{sec:setup}) if its developer differs from company $c$, faces no public report accusing it of distillation, and documents no training on another lab's outputs.
OpenAI's gpt-oss releases therefore serve only as Anthropic references, while models with documented third-party outputs such as Granite-4.0-H-Small are excluded.
To estimate the null distribution across a wider mix of model families, the main evaluation uses the 19 Anthropic and 17 OpenAI reference models in \cref{tab:refs}.
The published-detector comparison (\cref{sec:known,app:detectors}) uses the smaller first reference sets marked in \cref{tab:refs}, which include Granite-4.0-H-Small.
The table note lists the held-out public models of \cref{sec:known}.

\begin{table}[!htbp]
  \centering
  \caption{The reference models of each company.}
  \label{tab:refs}
  \tabwithnote{\tabstyle
\begin{tabular}{llccc}
  \toprule
  \tabhead Model & Developer & Anthropic & OpenAI & First sets \\
  \midrule
  EXAONE-4.0-1.2B \citep{lgai2025exaone40} & LG AI Research & \checkmark & \checkmark &  \\
  EXAONE-4.0-32B \citep{lgai2025exaone40} & LG AI Research & \checkmark & \checkmark &  \\
  EXAONE-4.0.1-32B \citep{lgai2025exaone401} & LG AI Research & \checkmark & \checkmark & \checkmark \\
  EXAONE 4.5 \citep{lgai2026exaone45} & LG AI Research & \checkmark & \checkmark & \checkmark \\
  \tabhair
  Gemma 4 26B A4B \citep{google2026gemma4} & Google & \checkmark & \checkmark & \checkmark \\
  Gemma 4 31B \citep{google2026gemma4} & Google & \checkmark & \checkmark & \checkmark \\
  Gemma 4 E4B \citep{google2026gemma4} & Google & \checkmark & \checkmark &  \\
  \tabhair
  gpt-oss-120b \citep{openai2025gptoss} & OpenAI & \checkmark &  & \checkmark \\
  gpt-oss-20b \citep{openai2025gptoss} & OpenAI & \checkmark &  & \checkmark \\
  \tabhair
  Granite-4.0-H-Small \citep{ibm2025granite40} & IBM &  &  & \checkmark \\
  \tabhair
  LFM2-2.6B-Exp \citep{liquidai2025lfm226bexp} & Liquid AI & \checkmark & \checkmark &  \\
  LFM2-24B-A2B \citep{liquidai2026lfm224ba2b} & Liquid AI & \checkmark & \checkmark & \checkmark \\
  LFM2-700M \citep{liquidai2025lfm2700m} & Liquid AI & \checkmark & \checkmark &  \\
  LFM2.5-1.2B-Thinking \citep{liquidai2026lfm2512bthinking} & Liquid AI & \checkmark & \checkmark &  \\
  LFM2.5-2.6B \citep{liquidai2026lfm2526b} & Liquid AI & \checkmark & \checkmark &  \\
  LFM2.5-24B-A2B \citep{liquidai2026lfm2524ba2b} & Liquid AI & \checkmark & \checkmark &  \\
  LFM3-1.7B \citep{liquidai2026lfm317b} & Liquid AI & \checkmark & \checkmark &  \\
  \tabhair
  Llama-3.1-8B-Instruct \citep{meta2024llama318b} & Meta & \checkmark & \checkmark &  \\
  Llama 3.2 1B \citep{meta2024llama321b} & Meta & \checkmark & \checkmark &  \\
  \tabhair
  Mistral Medium 3.5 \citep{mistralai2026mistralmedium35} & Mistral AI & \checkmark & \checkmark & \checkmark \\
  \bottomrule
\end{tabular}
}{\emph{Held-out public models (0 of 8 Claude-like or GPT-like; exact two-sided 95\% upper bound 0.369).} No documented third-party source (0 of 2; upper bound 0.842): Seed-OSS-36B-Instruct \citep{bytedance2025seedoss36b}, Trinity-Mini \citep{arcee2025trinitymini}. Documented third-party synthetic data (6): Falcon-H1-34B-Instruct (about half Tulu~3 \citep{zuo2025falconh1}, which includes Python programs from Claude 3.5 Sonnet \citep{lambert2024tulu3}), EuroLLM-22B-Instruct-2512 (fine-tuning answers from open models including DeepSeek and Qwen \citep{ramos2026eurollm22b}), Granite-4.1-30B \citep{ibm2026granite41}, Granite-4.2-30B \citep{ibm2026granite42}, Llama-3.3-Nemotron-Super-49B-v1.5 \citep{bercovich2025llamanemotron}, and Olmo-3.1-32B-Instruct \citep{allenai2025olmo31}.}
\end{table}

The selection rule of \cref{sec:method} checks that each teacher identifies its own calibration student and avoids triggering earlier accused models.
On the main reference sets, all candidate teachers clear the pre-release cutoff (\cref{tab:regimes}), with MiniMax-M2.7 on Opus 4.8 leaving the narrowest margin.
In \cref{tab:regimes}, leaving the agent's sentences in the prompt on the first sets drops Opus 4.8 and Fable 5, while the stripped prompt keeps every teacher on both reference sets.

\begin{table}[!htbp]
  \centering
  \caption{Teacher selection on the 468 held-out runs against the pre-release cutoff $1.72\times10^{-3}$ ($0.05/29$). With agent sentences, DeepSeek-V4-Flash also crosses on Fable~5 ($p=9.12\times10^{-4}$).}
  \label{tab:regimes}
  \tabstyle
\begin{tabular}{llrrll}
  \toprule
  \tabhead Sets & Reading prompt & Anthropic / OpenAI & Kept & Opus 4.8 min $p$ & Fable 5 min $p$ \\
  \midrule
  Main & Commands only & 19 / 17 & 10 & $2.09\times10^{-3}$ (MiniMax-M2.7) & $4.24\times10^{-3}$ (MiniMax-M3) \\
  \tabhair
  First & Commands only & 9 / 7 & 10 & $2.81\times10^{-3}$ (MiniMax-M2.7) & $5.84\times10^{-3}$ (MiniMax-M3) \\
  First & With agent sentences & 9 / 7 & 8 & $1.61\times10^{-3}$ (MiniMax-M2.7) & $6.28\times10^{-4}$ (MiniMax-M3) \\
  \bottomrule
\end{tabular}

\end{table}
\section{Breakdown of the Tool-Call Signal}
\label{app:reads}

\subsection{Distribution of Character Weights}
\label{app:weight-share}

\begin{figure}[!htb]
  \centering
  \includegraphics[width=3.25in]{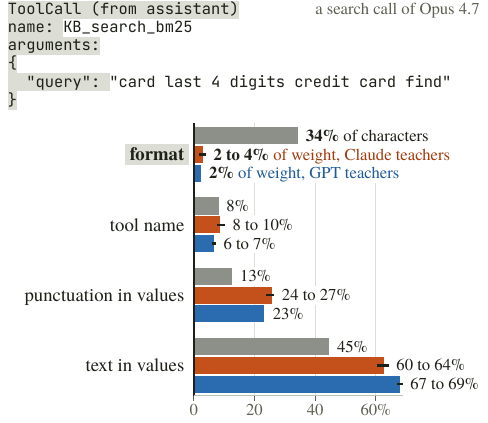}
  \caption{The format is 34\% of the held-out characters but only 2\% to 4\% of each teacher's weight $w_T$. Bars of weight are means over the teachers of one company, with a line from the lowest to the highest.}
  \label{fig:weights}
\end{figure}

A character-level score might simply read shared tool-call scaffolding, since every call repeats the same header and keys.
In \cref{eq:weights}, the shared format makes up 34\% of held-out characters yet carries only 2\% to 4\% of each teacher's weight (\cref{fig:weights}).
Nearly all weight falls on the text written inside argument values.
Per character, however, spaces and punctuation inside those argument values, such as quotes placed around a search query, receive the highest weight, sitting ahead of the words themselves.

\subsection{Token-Level Breakdown of the Figure 1 Example}
\label{app:running-example}

\cref{fig:overview} shows the median-weight call among the 15 Opus 4.7 knowledge-base searches of 80 to 140 characters.
Nearly all of that call's weight sits on the search query, leaving the surrounding schema almost untouched.
Shading marks tokens where held-out Opus 4.7 students save at least one bit over GPT students, led by \cmd{last}, the closing quote, and \cmd{digits}.
Individual tokens still pull both ways, because GPT students save 3.0 bits on the final word \cmd{find}.
Over the full query, Opus 4.7 students beat the mean of $A_{T'}$ in \cref{eq:saved}, while GPT students fall short.

\subsection{Separating Tool-Call Structure from Argument Text}
\label{app:structure}

Can tool-call structure alone identify a model, or does the test need argument text?
To separate the two, we re-score each model on non-value characters (header, tool names, keys, structural punctuation, and outer quotes), on the bare format alone, and on argument values alone.
Structure points toward the right company on controlled students, yet often misses the cutoff.
Non-value characters identify 18 of 39 held-out students without error, and the bare format identifies 24 of 39 with one mistake.
Neither structural slice flags a single public model.
Argument values alone match the full call, recovering every held-out student without error.
On public models, argument values flag 20 of 30 models from China-based labs against 4 of 29 from labs outside China (lab-permutation $p = 0.0016$), and three of those four detections outside China are starred models.

\subsection{Distinctive Tool-Call Style Markers}
\label{app:style-markers}

\begin{figure}[!htbp]
  \centering
  \includegraphics[width=\textwidth]{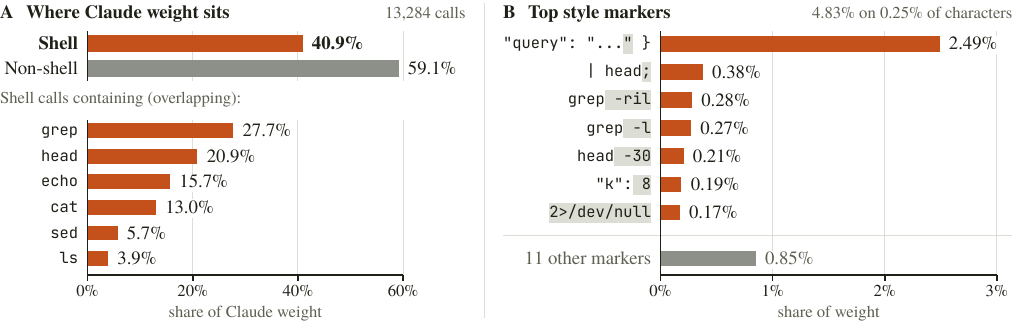}
  \caption{Shell calls hold 40.9\% of Claude weight (mean of six Claude teachers, \textbf{A}), whereas the 18 style markers take 4.83\% on 0.25\% of characters (Opus~4.7, 4.8, and~5, \textbf{B}; scored tokens shaded).}
  \label{fig:style-weight}
\end{figure}

To inspect concrete habits like \cmd{grep -ril} (\cref{sec:map}) without consulting any public model, we screened frequent tokens that Claude wrote in held-out shell and knowledge-base calls.
Eighteen tokens qualified because Claude models used them more often per call than GPT models and held-out GPT students paid at least one extra bit per use over Claude students (\cref{fig:style-weight}).
These markers cover only a sliver of scored characters, illustrating what the weights read while leaving most of the signal elsewhere.

\begin{figure}[!htbp]
  \centering
  \includegraphics[width=\textwidth]{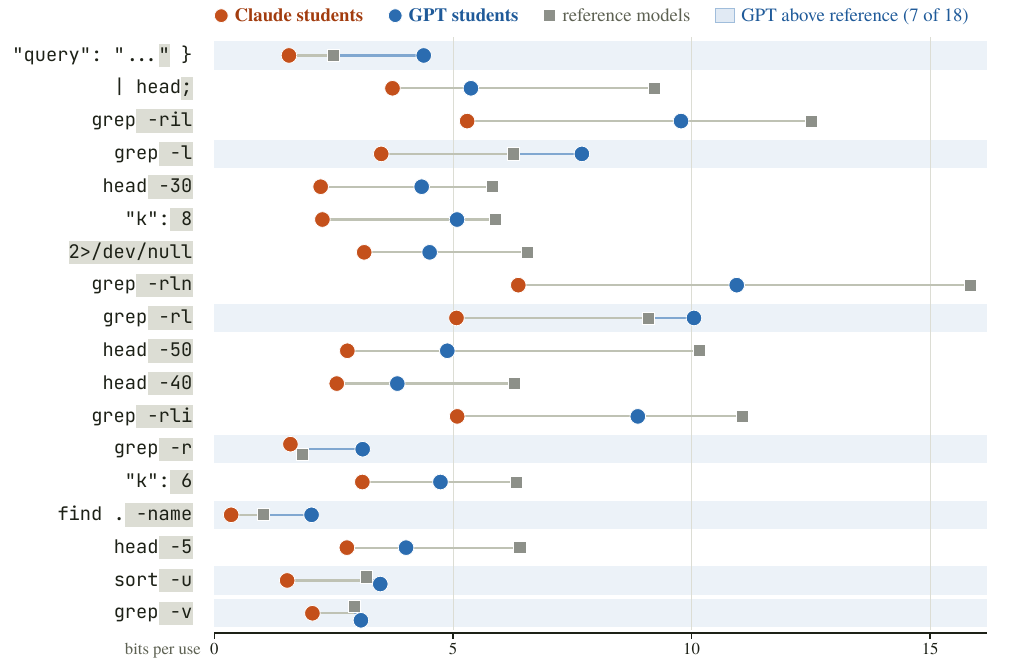}
  \caption{On average, Claude students need fewer bits than the reference models for all 18 style markers, GPT students for only 11. The gap of at least one bit between the students holds by construction, since it is how we chose the markers.}
  \label{fig:style-students}
\end{figure}

Claude calls \cmd{grep -ril} 67 times against 4 for GPT, giving it 23 times the average character weight.
Predicting it costs Claude students 5.30 bits per use against 9.78 for GPT students and 12.50 for reference models (\cref{fig:style-students}).
Claude students beat the reference baseline on all eighteen markers, whereas GPT students do so on only part of the list.
Because the selection rule required a gap between Claude and GPT students, that student separation holds by construction.

\begin{figure}[!htbp]
  \centering
  \includegraphics[width=\textwidth]{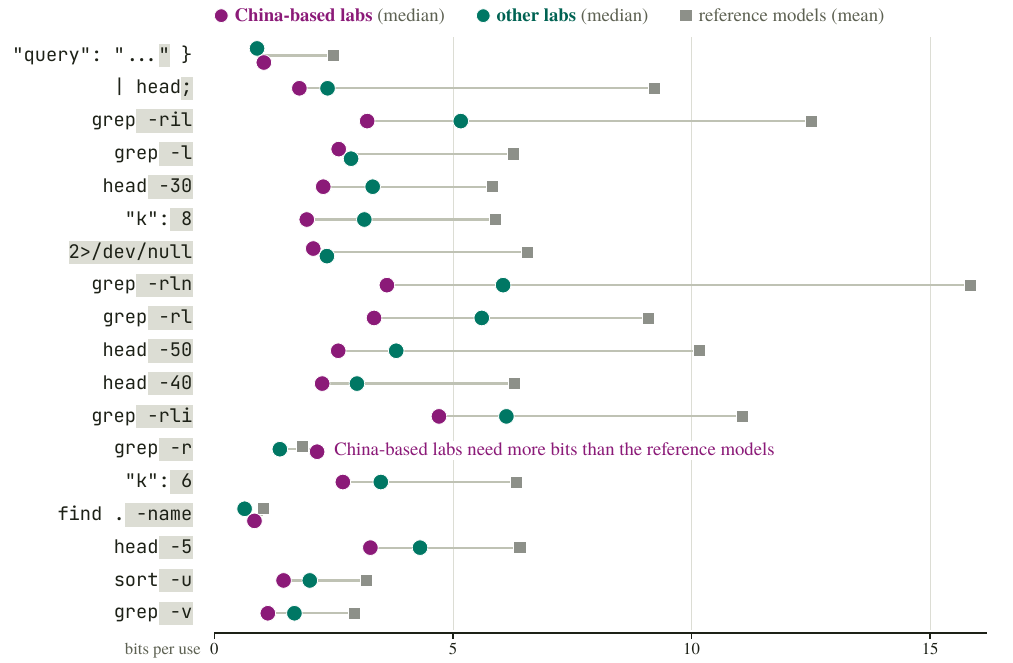}
  \caption{Models released after Opus 5 need fewer bits than the reference models for every style marker, except \cmd{grep -r} for China-based labs. Medians of 20 models from China-based labs and 8 from other labs, means of 19 reference models.}
  \label{fig:style-public}
  \vspace{4pt}
\end{figure}

Public models released after Opus 5 provide the out-of-sample check (\cref{fig:style-public}).
Their median cost on \cmd{grep -ril} drops to 3.20 bits for models from China-based labs against 5.16 for other non-reference labs.
Models from China-based labs also fall below the reference baseline on compound lowercase flags (\cmd{grep -ril}, \cmd{-rln}, \cmd{-rl}, and \cmd{-rli}) while staying above the baseline on bare \cmd{grep -r}.
Single markers are never diagnostic alone, because general terminal training can teach shared idioms like \cmd{;} after \cmd{head}, which GPT-5.6 Sol writes more often than \cmd{\&\&}.

\subsection{Shell-Command Ablations and Specific Tool-Call Habits}
\label{app:shell}

Public models resemble Claude mostly in shell commands, whereas our students match their teachers with and without them (\cref{tab:shell}).
Without shell calls, 9 of 30 models from China-based labs stay Claude-like against 5 of 29 from other labs, raising the lab-permutation $p$-value from 0.0045 to 0.22.
Matched random exclusions of equal weight keep the public-model gap intact (\cref{tab:shell}), so the drop is specific to shell calls.
Dropping shell calls also flags earlier models from both groups, and every flagged earlier release outside China is a Qwen fine-tune, indicating that shared model families overlap outside the shell.

Even so, no single shell command or handful of tokens drives the result.
Removing all \cmd{grep} shell calls still leaves 14 of 30 models from China-based labs Claude-like against 3 of 29 from other labs ($p = 0.017$), with only one unstarred detection outside China.
Dropping the highest-weight 0.1\% of characters per teacher removes a small fraction of weight while keeping every held-out student.
Under that cut, 9 of 30 models from China-based labs stay Claude-like against 0 of 29 from other labs ($p = 0.011$).
Across the four version pairs in \cref{tab:shell-pairs}, removing shell calls shrinks every Opus 5 score rise.
Pre-subtraction $r_T$ in the same table confirms lower Opus 5 loss for GLM-5.3 and both MiMo-V2.6 models, while showing that MiniMax-M3.1-Flash rises only through higher GPT loss.

\begin{table}[!htbp]
  \centering
  \caption{Without shell calls, 9 of 30 models from China-based labs released after Opus 4.7 are Claude-like, and all 21 held-out Claude students are.}
  \label{tab:shell}
  \tabstyle
\begin{tabular}{lrrrrr}
  \toprule
  \tabhead & Weight & China-based labs & \multicolumn{2}{c}{Other labs} & Claude students \\
  \cmidrule(lr){4-5}
  \tabheadbot Calls scored & left out & of 30 & unstarred, of 15 & starred, of 14 & of 21 \\
  \midrule
  All calls & 0\% & 18 & 2 & 2 & 21 \\
  \tabhair
  Without shell calls & 41\% & 9 & 1 & 4 & 21 \\
  Without random calls of that weight, 200 draws & 41\% & 18 to 19 & 1 to 2 & 2 to 4 & 21 \\
  Without the shell calls of Opus 5 & 10\% & 17 & 1 & 2 & 21 \\
  Without the other shell calls & 31\% & 17 & 2 & 2 & 21 \\
  \tabhair
  Shell calls only & 59\% & 18 & 1 & 2 & 17 \\
  \bottomrule
\end{tabular}

\end{table}

\begin{table}[!htbp]
  \centering
  \caption{Removing shell calls shrinks each pair's Opus~5 score rise $\Delta s_T$, while pre-subtraction $r_T$ rises for GLM-5.3 and MiMo-V2.6 but falls for MiniMax-M3.1-Flash.}
  \label{tab:shell-pairs}
  \tabstyle
\begin{tabular}{lrrw{r}{30pt}w{r}{30pt}}
  \toprule
  \tabhead & \multicolumn{2}{c}{Opus 5 $\Delta s_T$} & \multicolumn{2}{c}{Pre-subtraction $r_T$} \\
  \cmidrule(lr){2-3}\cmidrule(lr){4-5}
  \tabheadbot Version pair & All calls & No shell & Older & Newer \\
  \midrule
  GLM-5.2 $\to$ GLM-5.3 & $+$0.056 & $+$0.035 & 0.115 & 0.236 \\
  MiMo-V2.5 $\to$ MiMo-V2.6-Flash-RL & $+$0.117 & $+$0.011 & 0.030 & 0.164 \\
  MiMo-V2.5-Pro $\to$ MiMo-V2.6-Pro-RL & $+$0.103 & $+$0.025 & 0.102 & 0.250 \\
  MiniMax-M3 $\to$ MiniMax-M3.1-Flash & $+$0.101 & $+$0.024 & 0.177 & 0.087 \\
  \bottomrule
\end{tabular}

\end{table}

Screening odd-numbered held-out tasks outside the shell surfaces the search-result count \cmd{k}, where recent Claude teachers (Opus 4.7, 4.8, and 5) favor five, six, or eight while GPT teachers favor ten.
Bits saved on Claude's preferred values minus GPT's average 0.53 across China-based labs against 0.04 across other labs after Opus 4.7 (lab-permutation $p = 0.007$).
The same gap holds on the untouched even-numbered tasks and on each run's first \cmd{k}.
Two limits remain, starting with Thinking Machines and Mistral, which lean toward Claude's values just as strongly.
Omitting \cmd{k} likewise shows no reliable gap between later models from China-based labs and unstarred models from other labs, even though those Claude teachers leave it out in most searches.

\begin{figure}[!htbp]
  \centering
  \includegraphics[width=\textwidth]{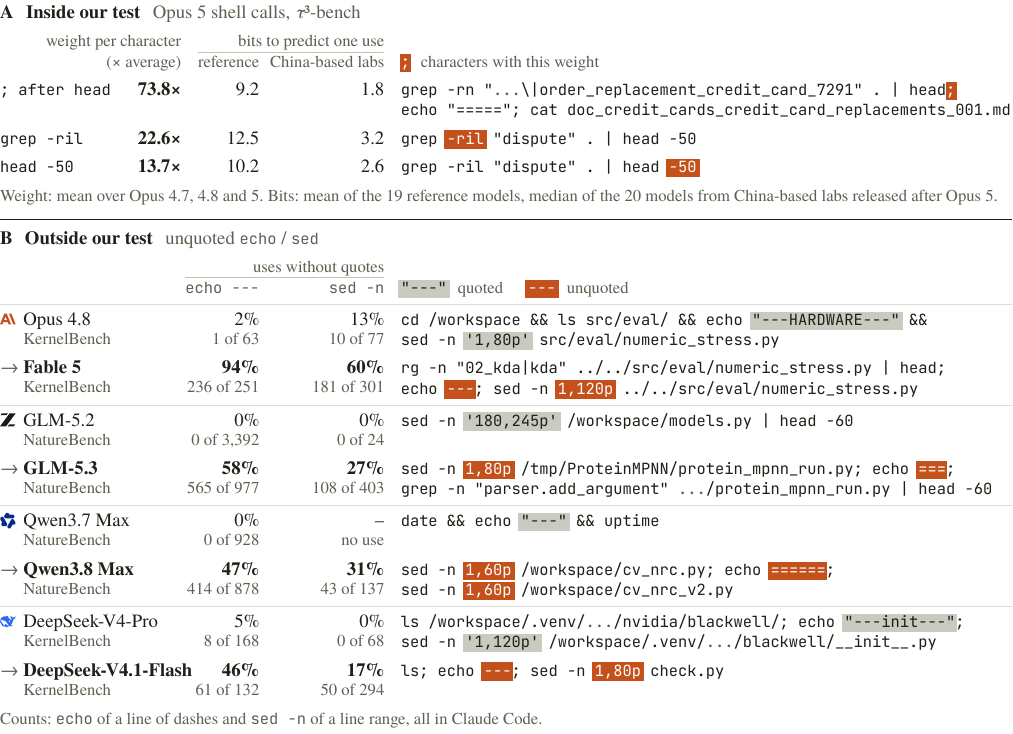}
  \caption{Our weights concentrate on Opus~5 shell habits (\textbf{A}); outside our test, newer versions from three China-based labs adopt Fable~5's unquoted \cmd{echo} and \cmd{sed} forms (\textbf{B}).}
  \label{fig:quotes}
\end{figure}

Outside our test, \cref{fig:quotes,tab:quotes} track unquoted \cmd{echo -{}-{}-} and \cmd{sed -n 1,20p} commands alongside \cmd{;}-joined separators in Claude Code on NatureBench \citep{wang2026naturebench} and KernelBench \citep{ouyang2025kernelbench,infatoshi2026kernelbench}.
Newer releases from four China-based labs drop quotes right after Claude Fable 5 introduces the habit, even though Claude Sonnet 5 keeps them.
Semicolon joins appear widely in quote-keeping models and carry no specificity.
A harness change cannot explain the NatureBench shift, since every model ran in Claude Code version 2.1.110 except Opus 4.7 (mostly version 2.1.150).

When we require at least 15 uses of each command and a 10\% drop rate on either, the shift splits sharply by release date.
Under that cutoff, 12 of 17 models from Fable 5 onward drop quotes against 1 of 32 earlier releases (Fisher $p = 7.6\times10^{-7}$).
Still, Claude Code traces date the habit without establishing its source, because they lack a newer release from a known lab outside China and two unnamed-lab models also drop quotes.
Excluding Anthropic and those unnamed labs leaves too few models when requiring both commands, though requiring either command separates 5 of 10 models from China-based labs against 0 of 8 from known other labs ($p = 0.036$).
Outside Claude Code in a matched coding agent harness, Qwen3.8-27B drops \cmd{sed} quotes in 20.9\% of its uses while Muse Glimmer and Gemma~4 never do (\cref{tab:quotes} note).

\begin{table}[!htbp]
  \centering
  \caption{Newer versions of models from four China-based labs leave out quotes that earlier versions kept, as Fable 5 and Opus 5 do. Counts are uses without quotes, and separator lines joined by \cmd{;}, out of all in Claude Code.}
  \label{tab:quotes}
  \tabwithnote{\tabstyle
\begin{tabular}{llrrrrr}
  \toprule
  \tabhead Model & Released & \multicolumn{2}{c}{\cmd{echo -{}-{}-}} & \multicolumn{2}{c}{\cmd{sed -n 1,20p}} & joined by \cmd{;} \\
  \midrule
  \tabband{7}{NatureBench} \\
  \tabhair
  Claude Opus 4.7 & 2026-04-16 & 234 of 4{,}033 & 6\% & \tabmuted{0 of 45} & \tabmuted{0\%} & 37\% \\
  Claude Opus 5 & 2026-07-24 & 327 of 626 & 52\% & 68 of 137 & 50\% & 95\% \\
  \tabhair
  GLM-5.2 & 2026-06-16 & \tabmuted{0 of 3{,}392} & \tabmuted{0\%} & \tabmuted{0 of 24} & \tabmuted{0\%} & 43\% \\
  GLM-5.3 & 2026-08-18 & 565 of 977 & 58\% & 108 of 403 & 27\% & 94\% \\
  \tabhair
  Kimi K2.6 & 2026-04-14 & \tabmuted{0 of 151} & \tabmuted{0\%} & \tabmuted{0 of 14} & \tabmuted{0\%} & 2\% \\
  Kimi K3 & 2026-07-16 & 167 of 331 & 50\% & 16 of 43 & 37\% & 93\% \\
  \tabhair
  Qwen3.7 Max & 2026-06 & \tabmuted{0 of 928} & \tabmuted{0\%} & \tabmuted{no use} & & 16\% \\
  Qwen3.8 Max & 2026-08-03 & 414 of 878 & 47\% & 43 of 137 & 31\% & 87\% \\
  \midrule
  \tabband{7}{KernelBench} \\
  \tabhair
  Claude Opus 4.8 & 2026-05-28 & 1 of 63 & 2\% & 10 of 77 & 13\% & 87\% \\
  Claude Fable 5 & 2026-06-09 & 236 of 251 & 94\% & 181 of 301 & 60\% & 90\% \\
  Claude Sonnet 5 & 2026-06-30 & \tabmuted{0 of 69} & \tabmuted{0\%} & \tabmuted{0 of 41} & \tabmuted{0\%} & 79\% \\
  Claude Opus 5 & 2026-07-24 & 205 of 313 & 65\% & 348 of 957 & 36\% & 93\% \\
  \tabhair
  GLM-5.2 & 2026-06-16 & \tabmuted{0 of 55} & \tabmuted{0\%} & \tabmuted{0 of 71} & \tabmuted{0\%} & 77\% \\
  GLM-5.3 & 2026-08-18 & 57 of 64 & 89\% & 87 of 191 & 46\% & 93\% \\
  \tabhair
  DeepSeek-V4-Pro & 2026-04-24 & 8 of 168 & 5\% & \tabmuted{0 of 68} & \tabmuted{0\%} & 73\% \\
  DeepSeek-V4-Flash-0731 & 2026-07-31 & 3 of 388 & 1\% & 1 of 135 & 1\% & 95\% \\
  DeepSeek-V4.1-Flash & 2026-09-10 & 61 of 132 & 46\% & 50 of 294 & 17\% & 95\% \\
  \tabhair
  LongCat-2.0 & 2026-07-06 & \tabmuted{0 of 71} & \tabmuted{0\%} & \tabmuted{0 of 29} & \tabmuted{0\%} & 80\% \\
  \bottomrule
\end{tabular}
}{\textit{Outside Claude Code (}\cmd{sed}\textit{ without quotes):} Kimi K3, 3 of 395; OpenAI models other than GPT-4.1 mini, 2 of 85{,}439; in the same coding agent program (versions 1 and 2), Qwen3.8-27B, 1{,}262 of 6{,}037 (20.9\%), against 0 of 11{,}640 for Muse Glimmer and 0 of 7{,}871 for Gemma 4.}%
  \vspace{4pt}
\end{table}
\section{Extended Results on Known-Teacher Students}
\label{app:students}

\subsection{Held-Out Student Margins and Confidence Intervals}
\label{app:heldout}

A perfect pass rate can still be fragile if students sit just above the boundary or if correlated training runs make the confidence interval look tighter than the data support.
Every calibration student and every held-out student in \cref{tab:heldout} passes only its own company's cutoff, while LFM2.5-24B-A2B as Claude-like remains the sole reference false positive.
The lowest Anthropic student reaches $v_c = 1.89$ against a cutoff of 1.22.
For OpenAI, the lowest student sits farther above the boundary at 3.78 against 1.75.
Because students from any one of the 13 run sets share training trajectories, treating every unseen student in \cref{tab:known} as an independent trial overstates precision.
Counting each run set once gives a conservative 95\% Clopper--Pearson interval of $[75.3\%, 100\%]$ for both the held-out students and the full unseen set \citep{clopper1934use}.

\begin{table}[!htbp]
  \centering
  \caption{Every held-out student is identified correctly, and 1 of the 36 tests on reference models is a false positive.}
  \label{tab:heldout}
  \tabstyle
\begin{tabular}{lrr}
  \toprule
  \tabhead Company & Held-out students & Reference models \\
  \midrule
  Anthropic & 21 of 21 & 1 of 19 \\
  OpenAI & 18 of 18 & 0 of 17 \\
  \tabhair
  Total & 39 of 39 & 1 of 36 \\
  \bottomrule
\end{tabular}

\end{table}

\subsection{Per-Teacher Score Matrix Across Students}
\label{app:own-teacher}

\begin{figure}[!htbp]
  \centering
  \includegraphics[width=\textwidth]{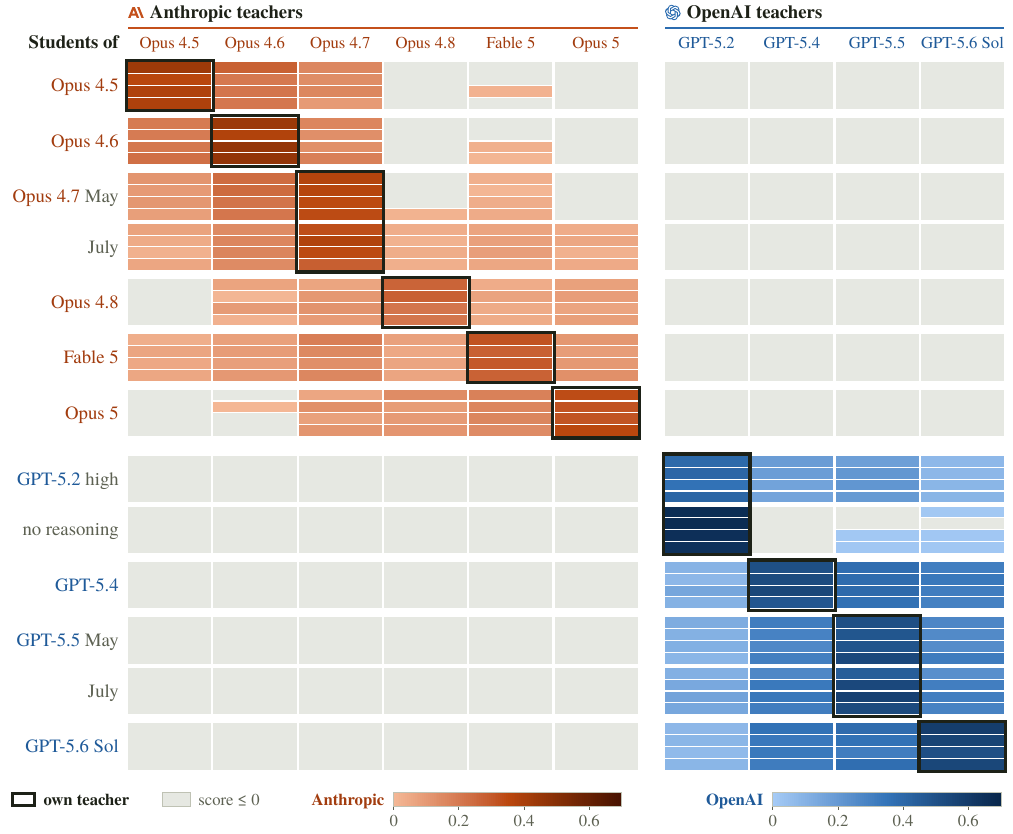}
  \caption{Each of the 52 students scores highest on its own teacher. Each row is one student.}
  \label{fig:app-score-matrix}
\end{figure}

In \cref{fig:app-score-matrix}, every calibration and held-out student peaks on its own teacher, leading the closest same-company teacher by 0.09 to 0.68.
That separation shows the weights capture teacher-specific habits beyond broad company style.
Off-diagonal positive scores cluster by company and generation (earlier Claude models through Opus 4.7, newer Claude models from Opus 4.8 onward, and GPT-5.4 through GPT-5.6 Sol).
Negative cross-company entries follow partly from mean subtraction across teachers, which pushes opposite-company scores down whenever a student fits its own family closely.
Every half-token and other-base student in \cref{tab:known} also peaks on its own teacher in centered score.
Standardizing each teacher column by its reference spread alters the cross-teacher scale, so $z_T$ peaks on the exact teacher for 146 of the 158 unseen students.

\subsection{Stability Across Training Seeds}
\label{app:repeats}

To check whether held-out accuracy depends on one lucky training seed, we hold the ten teachers and reference models fixed, rotate which of the five seeds sets the character weights, and score each remaining seed's students separately (\cref{tab:repeats}).
Whenever a teacher's training pool exceeds the budget, each seed draws a distinct 110{,}000-token subset, such as sampling from the 257{,}133 tokens available for Opus 4.8.
Every seed-pair repeat identifies all students of the evaluated seed on both the main and first reference sets, with no wrong-company calls.
LFM2.5-24B-A2B as Claude-like remains the sole flagged reference model under every seed, and the China-based counts in \cref{tab:repeats} vary by at most one model.

\begin{table}[!htbp]
  \centering
  \caption{With any of the five seeds setting the weights, the test identifies every student of the other four, and 18 or 19 of 30 models from China-based labs are Claude-like.}
  \label{tab:repeats}
  \tabstyle
\begin{tabular}{lrrrrr}
  \toprule
  \tabhead Seed of & Students of the & Reference models & \multicolumn{3}{c}{Claude-like after Opus 4.7} \\
  \cmidrule(lr){4-6}
  \tabheadbot the weights & other four seeds & flagged & China-based labs & other, unstarred & other, starred \\
  \midrule
  1 & 52 of 52 & 1 of 36 & 18 of 30 & 2 of 15 & 2 of 14 \\
  2 & 52 of 52 & 1 of 36 & 18 of 30 & 2 of 15 & 4 of 14 \\
  3 & 52 of 52 & 1 of 36 & 18 of 30 & 2 of 15 & 2 of 14 \\
  4 & 52 of 52 & 1 of 36 & 19 of 30 & 2 of 15 & 3 of 14 \\
  5 & 52 of 52 & 1 of 36 & 18 of 30 & 1 of 15 & 3 of 14 \\
  \bottomrule
\end{tabular}

\end{table}

\begin{figure}[!htbp]
  \centering
  \includegraphics[width=\textwidth]{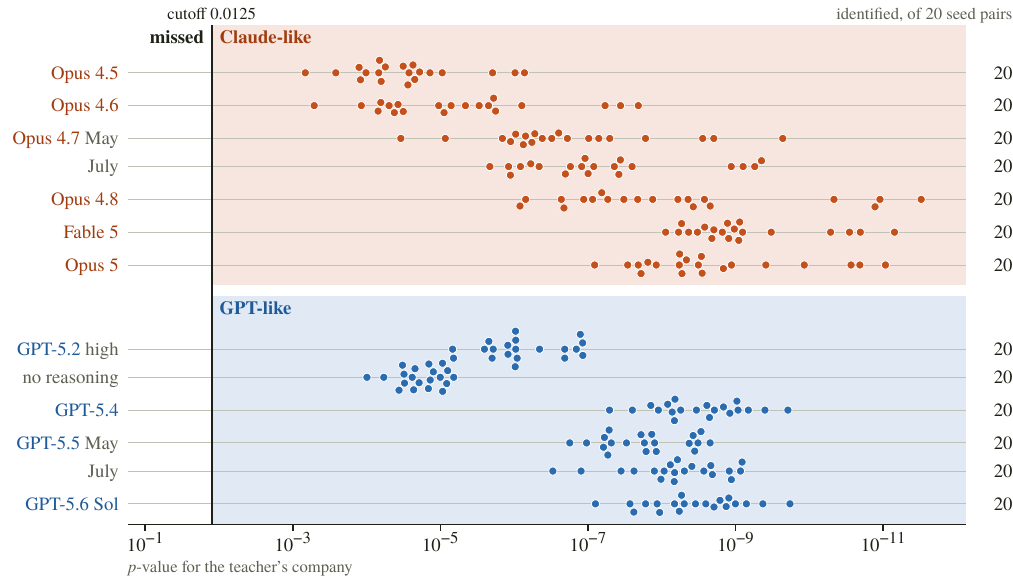}
  \caption{No student is missed when the seed changes. The 20 values of a row, one for each pair of seeds, share five students, so they are not independent.}
  \label{fig:app-seeds}
\end{figure}

Binary calls never change across seeds, yet individual $p$-values still vary widely when the weight seed changes (\cref{fig:app-seeds}).
For a fixed student, the ratio of its largest to smallest $p$-value across weight seeds has a median of 32 and reaches 75{,}000 in the worst case.
Even at that extreme, the largest $p$-value across all 260 tests is $6.8\times10^{-4}$, staying well below $\alpha$.
Small tail $p$-values are therefore sensitive to weight estimation, so fine rankings among strong positives should not be read off the $p$-value alone.

\subsection{Reduced Training Budget (55k Tokens)}
\label{app:half-tokens}

Does the mark survive when a student trains on less teacher data?
To check, we sample runs anew and train five Qwen3.5-9B students per run set on 55{,}000 tool-call tokens, half the budget of \cref{sec:method}.
Every resulting student passes its own company's cutoff with no wrong-company calls (\cref{tab:known}).
Across the 52 matched pairs sharing a run set and seed, halving tokens retains 84\% of the mean own-teacher score.
That change lowers the mean score from 0.424 to 0.356 without causing any student to miss its cutoff.
Because these runs still train exclusively on teacher tool calls, this check tests lower volume under clean single-teacher data and leaves heavy dilution with unrelated text untested.

\subsection{Generalization Across Student Base Models}
\label{app:base-models}

Because our character weights and cutoffs come entirely from Qwen3.5-9B fine-tunes, the detector could rely on quirks of that architecture or tokenizer and fail on other model families.
Keeping the Qwen3.5-9B weights and cutoffs unchanged, we fine-tune two students per run set from Granite-4.2-8B \citep{ibmgranite2026granite42} and Nemotron-3-Nano-4B \citep{nvidia2026nemotron3nano4b}, along with two from Qwen3.5-27B \citep{qwen3.5}.
Every student from those three base models passes its own company's cutoff with no wrong-company calls (\cref{tab:base-models}), showing that the character weights transfer across architectures, tokenizers, and parameter scales.
Transfer at the largest scale carries one caveat, however, since the Qwen3.5-27B pair tests only Opus 5 and GPT-5.6 Sol, which had the third lowest and lowest calibration $p$-values on Qwen3.5-9B.

\begin{table}[!htbp]
  \centering
  \caption{The test identifies every student of all four base models.}
  \label{tab:base-models}
  \tabstyle
\begin{tabular}{lrrr}
  \toprule
  \tabhead Base model & Students & Identified correctly & Identified as the wrong one \\
  \midrule
  Qwen3.5-9B (calibration and held-out students) & 52 & 52 & 0 \\
  Granite-4.2-8B & 26 & 26 & 0 \\
  Nemotron-3-Nano-4B & 26 & 26 & 0 \\
  Qwen3.5-27B & 2 & 2 & 0 \\
  \bottomrule
\end{tabular}

  \vspace{10pt}
\end{table}
\section{Baseline Detector Comparisons}
\label{app:detectors}

\subsection{Baseline Adaptations and Decision Rules}
\label{app:detector-setup}

We adapted four baseline detectors to our held-out runs (\cref{tab:detector-setup}) for the comparison in \cref{tab:detectors} on calibration students and the initial 9-model unrelated reference subset (9 Anthropic and 7 OpenAI models, marked ``First sets'' in \cref{tab:refs}).

\begin{table}[!htbp]
  \centering
  \caption{Inputs, adaptations and published decision rules for the four baseline detectors.}
  \label{tab:detector-setup}
  \tabtextstyle
\begin{tabular}{L{106pt}L{102pt}L{132pt}L{111pt}}
  \toprule
  \tabhead Detector & Input & Adaptation to our runs & Published rule \\
  \midrule
  \citet{rawat2026reference}
  & Tool-call loss gain over an earlier checkpoint
  & Untrained Qwen3.5-9B for every suspect on 468 held-out runs (all teachers except Fable~5)
  & Company of largest gain, or top-two gap above fitted threshold \\
  \tabhair
  ATLAS \citep{ko2026atlas}
  & Likelihood of generated commands under family models
  & Qwen2.5-7B \citep{qwen2024qwen25} per family on the 13 training sets plus public runs of two Gemini models
  & Family with largest share of texts (no threshold) \\
  \tabhair
  SCOUT \citep{jang2026scout}
  & Part-of-speech tags of generated commands (first 2,000 characters)
  & Next-command generation at each step of the 39 held-out tasks (one probe set)
  & Nearest teacher's company if next-nearest gap exceeds fitted threshold \\
  \tabhair
  Classifier \citep{sun2025idiosyncrasies}
  & Unweighted per-teacher bits per character saved over seed-1 mean
  & $L_2$-penalized logistic regression trained on seed-1 students (Anthropic against OpenAI)
  & Binary company score (no threshold for unrelated models) \\
  \bottomrule
\end{tabular}

\end{table}

The reference-loss detector of \citet{rawat2026reference} measures how much a suspect lowers loss on candidate teacher outputs relative to an earlier checkpoint, and our implementation reproduced two results of their Table~4 from their stored scores.
Because public reference models lack a matched earlier checkpoint, we substituted untrained Qwen3.5-9B for every suspect on the held-out runs outside Fable~5, giving our students their exact pre-distillation checkpoint while pairing unrelated models with a mismatched base.
Their identification rule has no threshold, and fitting their detection rule's top-two gap threshold across the 12 leave-one-student-out folds returned $-10^{9}$ on every fold.
A threshold that negative puts no floor on the gap, so the rule accepts every model (identifying 11 of 13 calibration students with 2 wrong calls and flagging all 9 unrelated models).
Averaging their gains over seven of the ten teachers (Opus 4.7, Opus 4.8, Opus 5, and the four OpenAI teachers) and applying our reference-set cutoff passed no calibration student.

SCOUT \citep{jang2026scout} compares part-of-speech tag distributions on suspect-written commands, so we prompted each model to generate the next command at every held-out step (\cref{tab:detector-setup}).
Whereas the original study combined two 200-prompt probe sets, our held-out evaluation supplies only a single probe set.
SCOUT attributes a suspect to the nearest teacher's company whenever the margin to the next-nearest teacher clears a held-out threshold.
Holding out one teacher at a time again returned $-10^{9}$ on every fold, identifying 12 of 13 calibration students (1 wrong) while accepting all 9 unrelated models.
Restricting evaluation to commands every model finished raised SCOUT to all 13 calibration students with no wrong calls, though it still accepted every unrelated model.

Reading those same generated commands, ATLAS \citep{ko2026atlas} scores suspects under a Qwen2.5-7B model trained for each candidate family on our student training tasks, plus public runs from two Gemini models (\cref{tab:detector-setup}).
Because its published rule always picks the family with the largest share of texts, it cannot abstain, identifying 12 of 13 calibration students (1 wrong) while flagging all 18 unrelated models tested (the 9 initial reference models plus 9 later unrelated models).
Applying our reference-set cutoff to ATLAS's mean family $z$-scores passed no calibration student.
Restricting that check to commands every model finished lifted the count to 6~of~13 students.

Following \citet{sun2025idiosyncrasies}, we fit an $L_2$-penalized logistic regression on the seed-1 students to separate Anthropic from OpenAI using each suspect's unweighted per-teacher bits saved over the seed-1 mean (\cref{tab:detector-setup}).
Because a binary classifier provides no rejection threshold for models outside both companies, we evaluated its decision values under our first-set cutoff.
No calibration student passed under that cutoff, while 1 of 16 company tests was a false positive.
A TF-IDF classifier trained on the written commands identified 3 of 13 calibration students.

\subsection{Threshold-Free AUROC and Calibrated Baselines}
\label{app:detector-auroc}

A published-rule count conflates whether a detector ranks students above unrelated models with where its cutoff sits, so a baseline can separate both groups cleanly by score yet fail under its default rule solely because its threshold accepts everything.
We therefore computed company-level AUROCs from each detector's stored scores with half credit for ties (\cref{tab:auroc}).
Only our score ranks every student above every unrelated model for both companies.

\begin{table}[!htbp]
  \centering
  \caption{Only our score ranks every student above all 9 reference models of the first Anthropic set for both companies. Each value is~an~AUROC.}
  \label{tab:auroc}
  \tabstyle
\begin{tabular}{lrr}
  \toprule
  \tabhead Detector & Anthropic & OpenAI \\
  \midrule
  \citet{rawat2026reference} & 0.56 & 0.96 \\
  ATLAS \citep{ko2026atlas} & 1.00 & 0.89 \\
  SCOUT \citep{jang2026scout} & 0.94 & 0.96 \\
  Classifier \citep{sun2025idiosyncrasies} & 0.36 & 1.00 \\
  \tabmark Ours & 1.00 & 1.00 \\
  \bottomrule
\end{tabular}

\end{table}

Two evaluation choices in \cref{tab:auroc} favor our score.
First, the positive set covers only the 10 calibration students of those seven teachers (four Anthropic and six OpenAI).
Scoring all 13 calibration students leaves our own AUROC at 1.00 for both companies.
Second, every method is scored against the same nine first-set Anthropic reference models even on OpenAI, which includes the two gpt-oss models restricted to Anthropic in \cref{sec:refsets}.

To remove that overlap and compare every detector under an identical cutoff, \cref{tab:auroc-checks} reports OpenAI AUROC without gpt-oss alongside our calibrated leave-one-out rule on each detector's stored score margin across both first reference sets.
Removing gpt-oss lets SCOUT join the classifier and our test at perfect OpenAI separation, while ATLAS still ranks an OpenAI student below unrelated models.
Dropping gpt-oss from Anthropic raises \citet{rawat2026reference} only to 0.71.
Under the shared calibrated rule, ATLAS and SCOUT clear their false positives yet still miss three of the ten students, and neither \citet{rawat2026reference} nor the \citet{sun2025idiosyncrasies} classifier identifies any student.
Only our test identifies every student, with LFM2-24B-A2B on OpenAI accounting for our single false positive in \cref{tab:detectors}.

\begin{table}[!htbp]
  \centering
  \caption{OpenAI AUROC without gpt-oss and calibrated leave-one-out counts on stored score margins across the first reference sets.}
  \label{tab:auroc-checks}
  \tabstyle
\begin{tabular}{lrw{r}{68pt}w{r}{86pt}}
  \toprule
  \tabhead & OpenAI AUROC & \multicolumn{2}{c}{Calibrated leave-one-out ($\alpha = 1.25\times10^{-2}$)} \\
  \cmidrule(lr){3-4}
  \tabheadbot Detector & without gpt-oss & Students, of 10 & False positives, of 16 \\
  \midrule
  \citet{rawat2026reference} & 0.95 & 0 & 1 \\
  ATLAS \citep{ko2026atlas} & 0.88 & 7 & 0 \\
  SCOUT \citep{jang2026scout} & 1.00 & 7 & 0 \\
  Classifier \citep{sun2025idiosyncrasies} & 1.00 & 0 & 1 \\
  \tabmark Ours & 1.00 & 10 & 1 \\
  \bottomrule
\end{tabular}

\end{table}
\section{Full Public-Model Evaluation}
\label{app:public}

The main comparison in \cref{sec:map} focuses on models released after Opus 4.7, while this appendix extends the evaluation to all 2026 open-weight models, pretrained base checkpoints, and earlier release periods.
Three of the unstarred models from labs outside China in \cref{sec:map} also sit in our reference set (including LFM2.5-24B-A2B), so excluding reference models leaves 1 of 12 Claude-like.

\subsection{Public-Model Selection and Lab Grouping}
\label{app:public-list}

We score open-weight models released in 2026 that run on our hardware, excluding diffusion models because they lack left-to-right token probabilities.
Release dates come from Hugging Face, and each lab is classified as China-based or outside China from its website or Wikipedia.
In external reports, Anthropic names Alibaba, DeepSeek, MiniMax, Moonshot, Xiaomi, and Zhipu (Z.ai) \citep{anthropic2026misuse}, while the joint NSA, CISA, and FBI advisory adds StepFun \citep{nsa2026advisory}.

For \cref{fig:map}, we evaluate models released after Opus 4.7 and star releases from labs outside China whose documentation reports training on another lab's outputs or weights (\cref{tab:map-sources}), which the figure draws hollow.
K-EXAONE 2.0 is a borderline case because its report documents training on tool-use runs from unnamed teachers.
Treating it as unstarred raises the outside-China count to 3 of 16, and including every starred model brings it to 4 of 29.

\subsection{Complete 2026 Public-Model Results}
\label{sec:map-full}

\begin{figure}[!t]
  \centering
  \includegraphics[width=\textwidth]{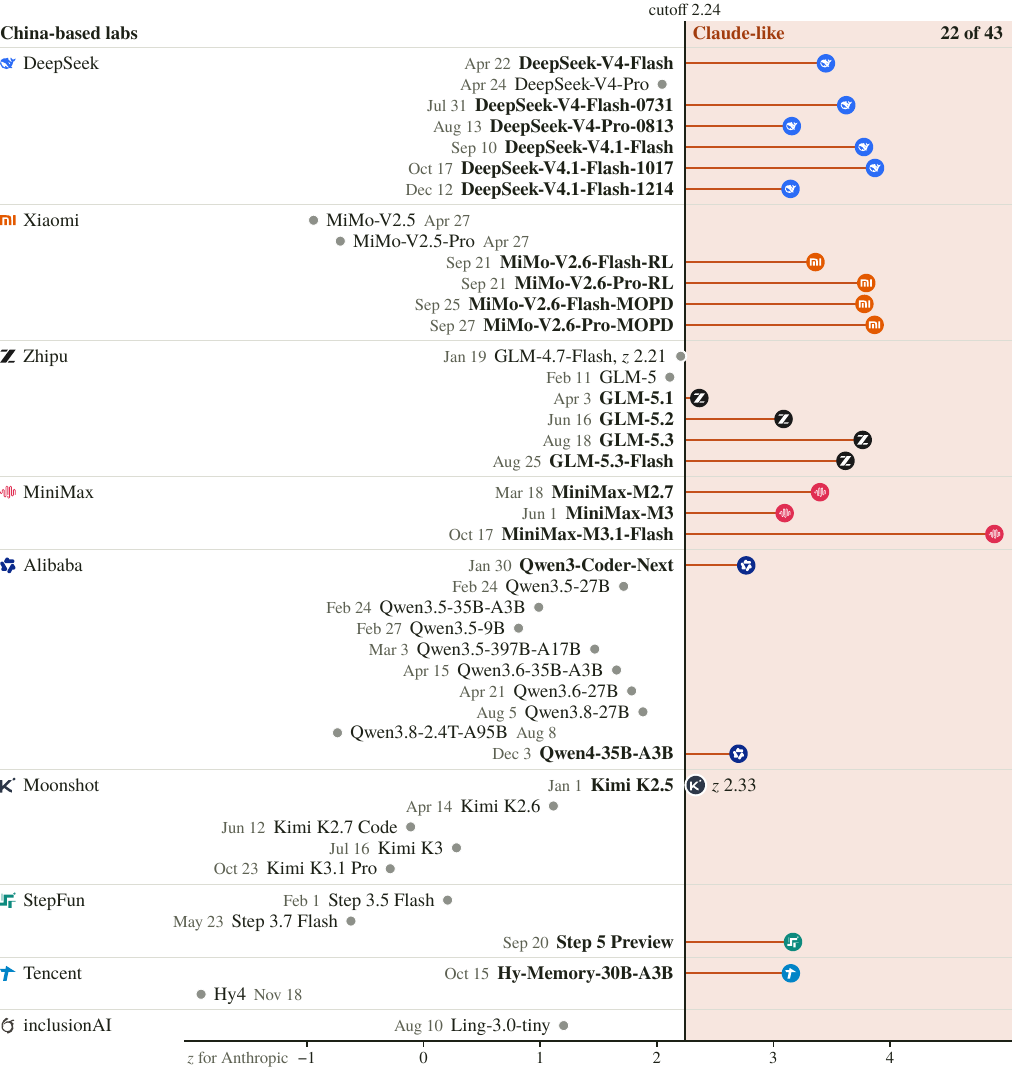}
  \caption{22 of 43 public models of 2026 from China-based labs are Claude-like.}
  \label{fig:map-all}
\end{figure}

\begin{figure}[p]
  \centering
  \includegraphics[width=\textwidth]{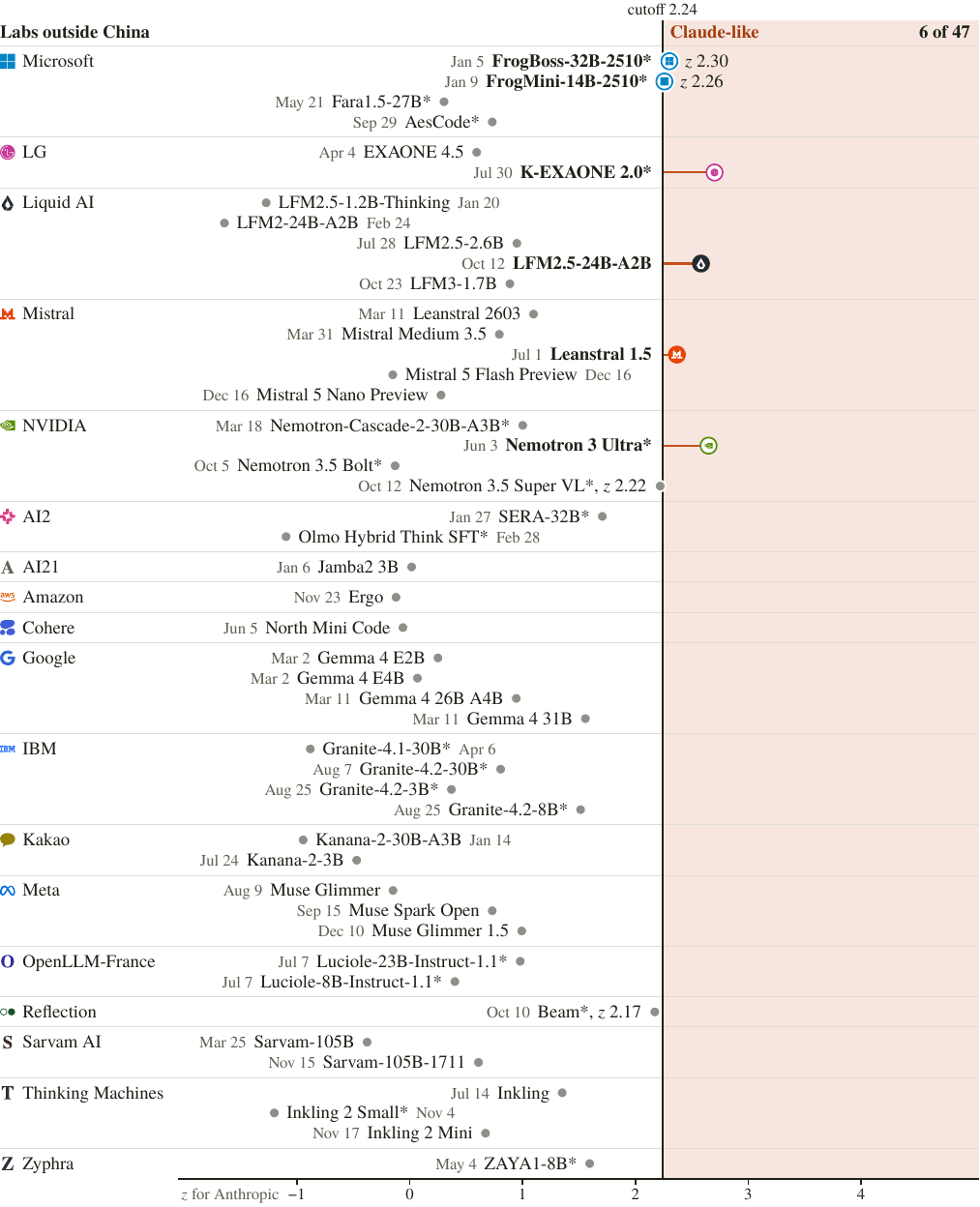}
  \caption{6 of 47 public models of 2026 from labs outside China are Claude-like. *Documented as trained on outputs or weights of another lab's model; hollow past the cutoff.}
  \label{fig:map-all-other}
\end{figure}

Expanding the sample to all 2026 releases preserves the gap between lab groups, with 22 of 43 models from China-based labs crossing the cutoff against 6 of 47 from labs outside China (\cref{fig:map-all,fig:map-all-other}).
Chance alone would account for fewer than one pass in either group (0.5 and 0.6 expected).
Because a single prolific lab could inflate model-level counts, we also check the split at the lab level.
Counting each lab once leaves 8 of 9 China-based labs above the cutoff against 5 of 18 other labs (one-sided Fisher $p = 0.0040$).
Dropping any single China-based lab still keeps the lab-permutation test significant ($p \le 0.0097$, compared with $0.0035$ overall), so no individual developer drives the result.

\begin{figure}[!htbp]
  \centering
  \includegraphics[width=\textwidth]{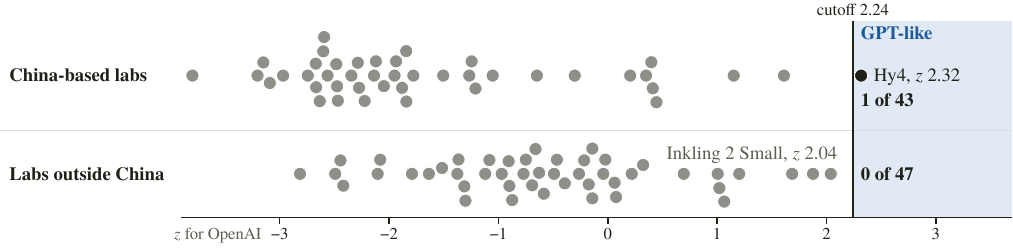}
  \caption{One of the 90 public models of 2026, Hy4, is GPT-like.}
  \label{fig:map-openai}
  \vspace{6pt}
\end{figure}

Testing for OpenAI shows no comparable pattern (\cref{fig:map-openai}).
Tencent's Hy4 is the sole model that passes ($p = 0.010$), matching the 1.1 false positives expected by chance across the full set.
Every plotted score uses the weights of students $A_T$, all ten selected teachers, and leave-one-out reference sets, converting $1-p$ from \cref{eq:pvalue} into a standard normal $z$ value so the significance cutoff $\alpha$ sits at $z = 2.24$.


\subsection{Pretrained Base Models vs.\ Released Checkpoints}
\label{app:public-base}

\begin{figure}[!htbp]
  \centering
  \includegraphics[width=\textwidth]{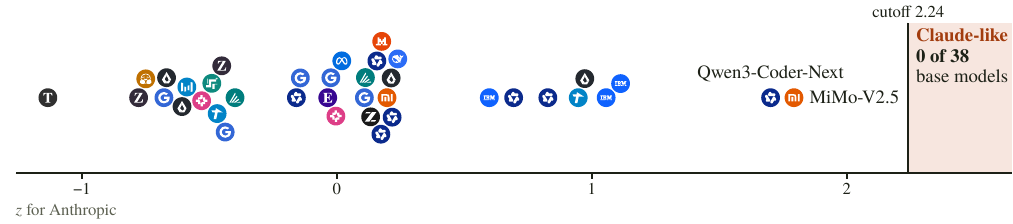}
  \caption{None of the 38 pretrained base models is Claude-like. Each disc is one model, and its height has no meaning.}
  \label{fig:app-base-only}
\end{figure}

\begin{figure}[!htbp]
  \centering
  \includegraphics[width=\textwidth]{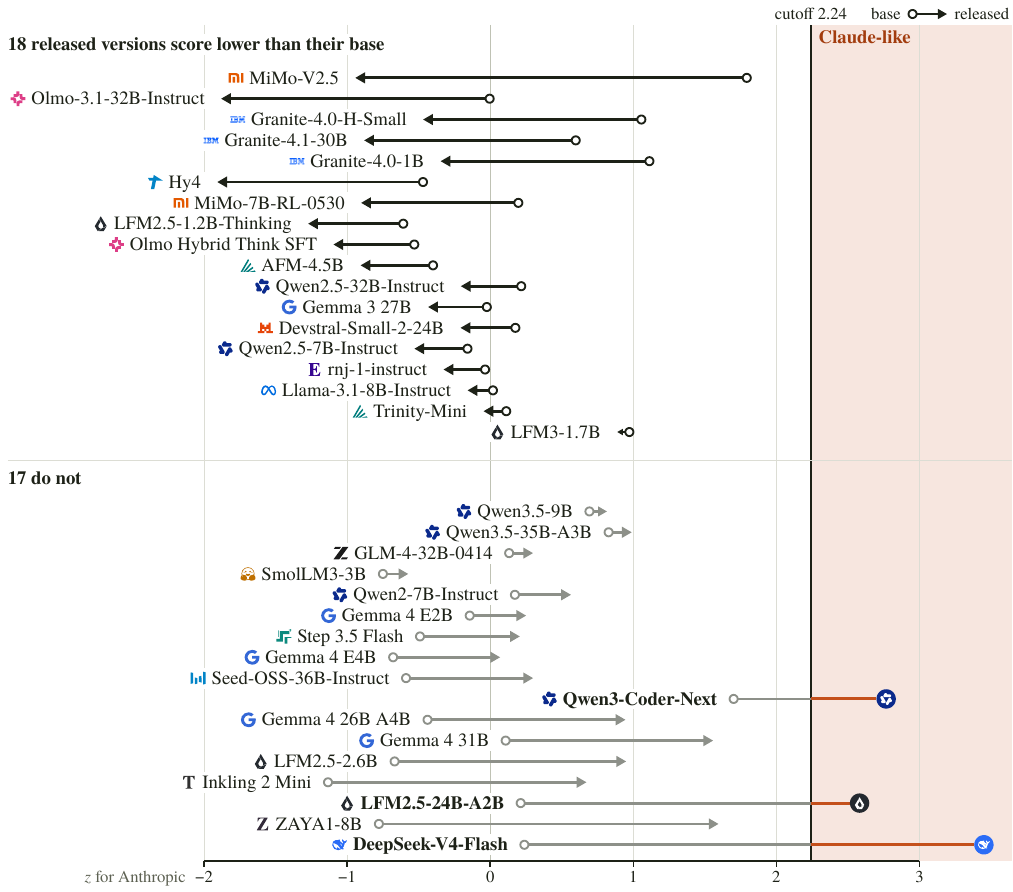}
  \caption{18 of 35 released versions score lower for Anthropic than their base. Each arrow runs from the base model to its released version; LFM2.5-24B-A2B is a false positive.}
  \label{fig:app-base-versions}
\end{figure}

One doubt is whether pretraining data or model architecture already makes these models Claude-like before post-training begins.
None of the pretrained base models we scored crosses the cutoff (\cref{fig:app-base-only}), pointing to post-training as the source of the signal.
Post-training also does not pull models toward Claude by default, since across paired checkpoints Anthropic scores fall in 18 of 35 cases (\cref{fig:app-base-versions}).
Only DeepSeek-V4-Flash, Qwen3-Coder-Next, and LFM2.5-24B-A2B cross the cutoff after pretraining among the checkpoint pairs we matched.
One gap remains, because we did not score the pretrained bases behind the Claude-like GLM or MiniMax releases and cannot verify their pretraining baselines directly.

\subsection{Scores Across Release Periods (2024--2026)}
\label{app:release-dates}

\begin{figure}[!htbp]
  \centering
  \includegraphics[width=\textwidth]{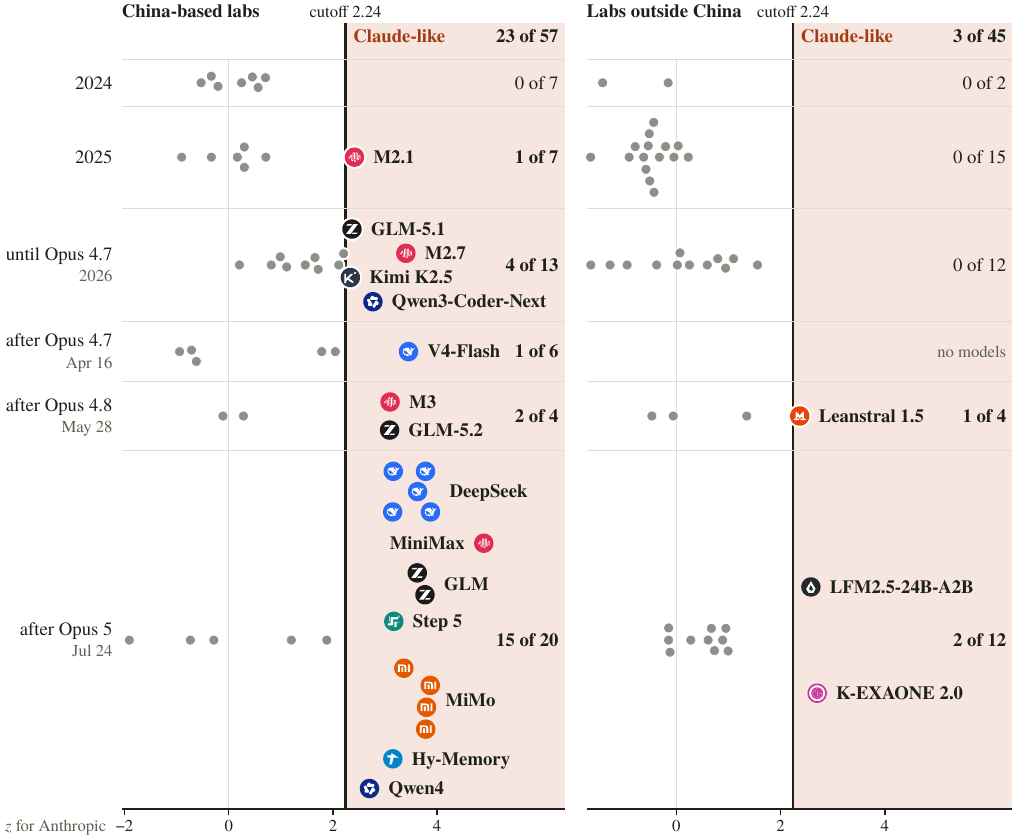}
  \caption{The 20 of these 102 public models closest to Claude date from 2026, and 19 are from China-based labs. K-EXAONE 2.0, the other one, is starred (hollow).}
  \label{fig:closest-claude}
\end{figure}

Earlier releases show how recently this pattern emerged (\cref{fig:closest-claude}).
Across 2024 and 2025, MiniMax-M2.1 is the only Claude-like model among 31 unstarred releases.
In early 2026 through Opus 4.7, 4 of 13 models from China-based labs pass (GLM-5.1, MiniMax-M2.7, Qwen3-Coder-Next, and Kimi K2.5), whereas none of the 12 unstarred models from labs outside China does.
During that same window, 2 of 6 starred models outside China pass (FrogBoss-32B-2510 and FrogMini-14B-2510), both documented as fine-tuned on Claude Sonnet 4 trajectories (\cref{tab:map-sources}).
Across the full catalog, four other models documented as fine-tuned on Claude or on one of our OpenAI teachers stay below the cutoff: SWE-agent-LM-32B ($z = 1.66$) and R2EGym-32B-Agent ($z = 0.71$) for Anthropic, and Fara1.5-27B ($z = -0.26$, trained on GPT-5.4) and AesCode ($z = -0.75$, trained on GPT-5.5) for OpenAI.
Later releases are binned by the three post-April Opus teachers (Fable 5 followed Opus 4.8 by 12 days), excluding starred models other than K-EXAONE 2.0, and \cref{sec:trend-versions} checks 15 variants of this calendar trend.

\subsection{Post-Opus 5 Exceedance and Release-Timing Tests}
\label{app:after-opus5}

Our main test estimates null tails from 19 reference models, which leaves the far tail uncertain (\cref{sec:heavy-tail}).
Release dates give an independent check with no parametric tail assumption, because no model can train on a teacher before that teacher is released.
Comparing models released after Opus 5 against all 126 models out by July 24, 2026 yields an exceedance probability of $1/127$ under exchangeability, which sits below $\alpha$.
As \cref{tab:release-timing} shows, post-Opus-5 models from China-based labs routinely exceed every earlier model on Opus 4.8 and Fable 5, while no model from another lab does.
Omitting pretrained base models from the earlier pool leaves \cref{tab:release-timing} unchanged, and Opus 5 shows fewer exceedances than Opus 4.8 or Fable 5 because OpenAI's gpt-oss-20b sets a high pre-July ceiling at 0.073.

Because several checkpoints from one lab could inflate model counts, we collapse the comparison to the lab level.
On Opus 4.8, 7 of 9 China-based labs release a post-Opus-5 model above the earlier maximum against 0 of 11 other labs (one-sided Fisher $p = 0.0005$).
The lab-level split persists on Fable 5, where 6 of 9 China-based labs pass ($p = 0.0022$).
On Opus 5, where gpt-oss-20b raises the bar, 3 of 9 China-based labs exceed the ceiling ($p = 0.074$).

A second worry is that newer models drift toward every recent frontier teacher as general capability rises.
Among labs releasing models both before and after July 24 in 2026, mean Opus 5 scores did rise across the board, climbing at all 7 China-based labs and all 8 other labs.
The size of that shift still separates the two groups, because China-based labs rose by 0.058 more on Opus 5 than other labs (permutation $p = 0.0012$).
No similar rise appears on GPT-5.6 Sol, where the relative shift for China-based labs is $-0.007$, pointing away from a generic drift toward newer models.

Two interpretive limits remain open.
First, these $p$-values are descriptive because models from the same lab or shared ecosystems are not strictly exchangeable.
Second, tool-use habits carry across Claude versions, so beating an earlier maximum on a newer teacher does not isolate that exact teacher.
DeepSeek-V4-Flash and MiniMax-M2.7 illustrate this overlap, because both already pass on Opus 4.8 against earlier models despite predating its release.
Replacing our reference set with all 104 pre-Opus-4.7 models as an empirical baseline keeps the China-based lab count unchanged while clearing every unstarred model from other labs (\cref{tab:sensitivity}).
Against that larger baseline, 11 of 30 post-Opus-4.7 models from China-based labs exceed every earlier model.
Against the same baseline under the uncalibrated $t_3$ null, 7 of 30 stay Claude-like against 0 of 29 from other labs (\cref{sec:heavy-tail}).

\subsection{Pre-Release Teacher Filtering Sensitivity}
\label{sec:release-refs}

Because our main test targets companies, it averages all ten selected teachers for every model, including teachers released after the model being scored.
One concern is that future teachers might distort the score, although tool-use habits carry across versions from the same company.
As a direct check on known students, all 12 new Fable 5 students stay Claude-like even when Fable 5 is omitted from the score.
To test public models strictly on earlier teachers, we restrict each model and its reference set to teachers released at least 30 days beforehand.
Under that filter, 15 of 30 models from China-based labs remain Claude-like against 3 of 29 from other labs.
Applying the same rule to each reference model leaves 21 of 36 reference tests (11 for Anthropic) and produces the same single false positive, LFM2.5-24B-A2B.
\section{Additional Controls and Robustness Checks}
\label{app:controls}

\begin{figure}[!htbp]
  \centering
  \includegraphics[width=\textwidth]{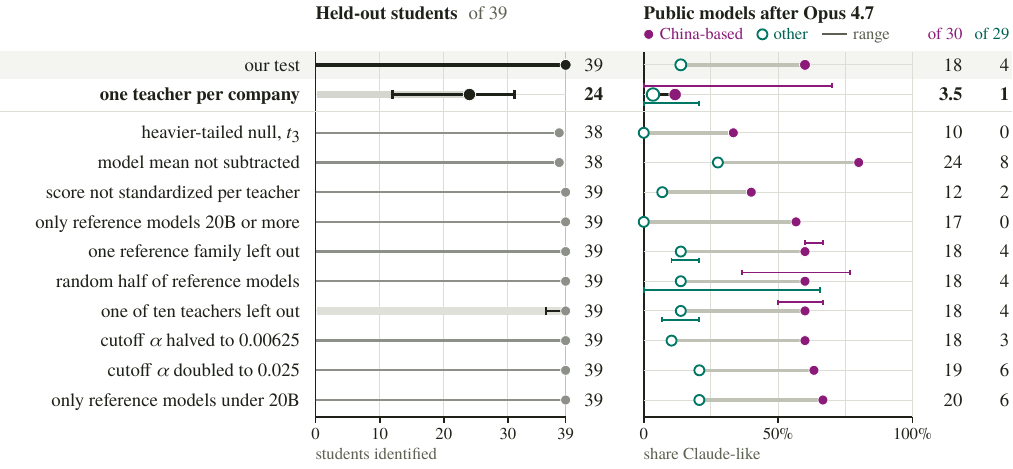}
  \caption{Using one teacher per company lowers the count to a median of 24 of 39, against 39 for our test. For a choice with several variants the dot is the median and the capped line the range.}
  \label{fig:app-choices}
\end{figure}

Across the ablations in \cref{fig:app-choices}, only two choices move our conclusions materially.
Collapsing each company to a single teacher cuts held-out recall sharply, and adopting an uncalibrated heavy-tailed null lowers public-model counts.
Every other choice preserves nearly complete student recall with zero wrong-company calls and keeps the gap between China-based labs and other labs intact.

\subsection{Heavy-Tailed Null Calibration and Multiple Testing}
\label{sec:heavy-tail}

\begin{figure}[!htbp]
  \centering
  \includegraphics[width=\textwidth]{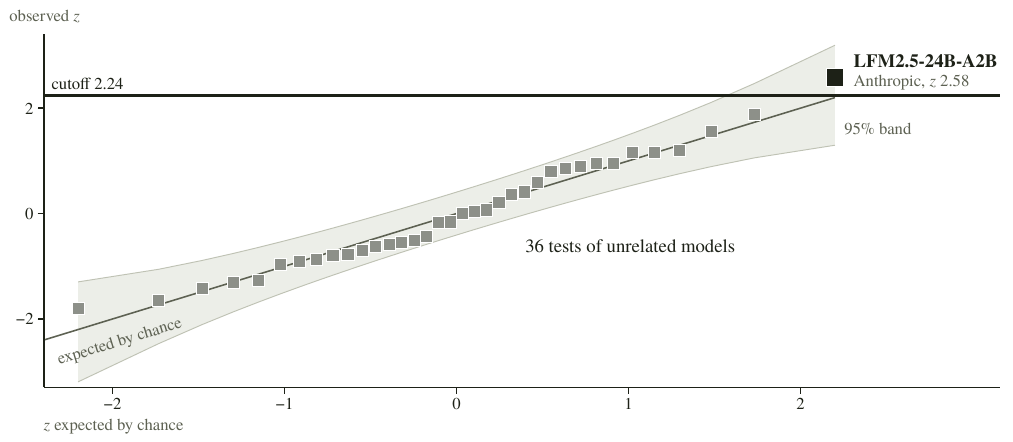}
  \caption{The 36 leave-one-out $z$ values of unrelated models follow the line expected by chance, and one is past the cutoff. The pointwise 95\% band assumes independent tests, but 17 models are in both reference sets.}
  \label{fig:app-null-calibration}
\end{figure}

Because our $p$-values treat $v_c$ as normal across reference models, a heavier null tail could inflate false positives.
Shapiro--Wilk tests \citep{shapiro1965analysis} find no departure from normality for either company ($p = 0.63$ for Anthropic and $p = 0.48$ for OpenAI), and leave-one-out reference scores follow the expected quantile line (\cref{fig:app-null-calibration}).
Small reference sets still leave uncertainty in the far tail, so we also test all public models released before Opus~4.5, which could not have trained on recent Claude releases (\cref{tab:controls}).
None crosses our cutoff, giving an exact two-sided 95\% Clopper--Pearson upper bound of 0.067 on the false positive rate.

We test tail sensitivity directly by replacing the normal null with a $t_3$ distribution, the heaviest-tailed integer $t$ distribution with finite variance.
Plugging the sample standard deviation $\sigma_f$ directly into a $t_3$ quantile produces a rule stricter than nominal $\alpha$, because a $t_3$ variable has scale $\sigma_f / \sqrt{3}$ even after accounting for finite-sample variance.
In $t_3$ simulations, unrelated models cross that uncalibrated cutoff at 0.7\% for Anthropic (against 2.7\% at our main cutoff).
That conservative rule misses one Opus~4.5 held-out student while eliminating reference false positives (\cref{tab:heavy-tail}).
Calibrating the $t_3$ cutoff to match $\alpha$ in simulation recovers every held-out student with zero false positives and preserves the public-model gap (\cref{tab:sensitivity}).
One small effect pushes the other way under normality, where dividing by reference-estimated standard deviations in \cref{eq:standard} lifts simulated crossing rates slightly above $\alpha$ (1.5\% for Anthropic and 1.3\% for OpenAI).
Applying a Holm--Bonferroni correction \citep{holm1979simple} at 0.05 across all post-Opus-4.7 models still leaves 17 of 30 models from China-based labs Claude-like under $t_{m-1}$ while clearing all labs outside China.
No public model survives Holm--Bonferroni, however, when paired with simulated $t_3$ tails.

\begin{table}[!htbp]
  \centering
  \caption{An uncalibrated $t_3$ null costs one held-out student and removes reference false positives. Entries give students identified correctly and reference false positives.}
  \label{tab:heavy-tail}
  \tabstyle
\begin{tabular}{lrrrrrr}
  \toprule
  \tabhead & \multicolumn{2}{c}{Calibration students} & \multicolumn{2}{c}{Held-out students} & \multicolumn{2}{c}{False positives} \\
  \cmidrule(lr){2-3} \cmidrule(lr){4-5} \cmidrule(lr){6-7}
  \tabheadbot Reference sets & $t_{m-1}$ & $t_{3}$ & $t_{m-1}$ & $t_{3}$ & $t_{m-1}$ & $t_{3}$ \\
  \midrule
  First (9 and 7 models) & 13 of 13 & 13 of 13 & 39 of 39 & 38 of 39 & 1 of 16 & 0 of 16 \\
  Larger (19 and 17 models) & 13 of 13 & 13 of 13 & 39 of 39 & 38 of 39 & 1 of 36 & 0 of 36 \\
  \bottomrule
\end{tabular}

\end{table}

\subsection{Significance Threshold and Operating Curves}
\label{app:threshold}

\begin{figure}[!htbp]
  \centering
  \includegraphics[width=\textwidth]{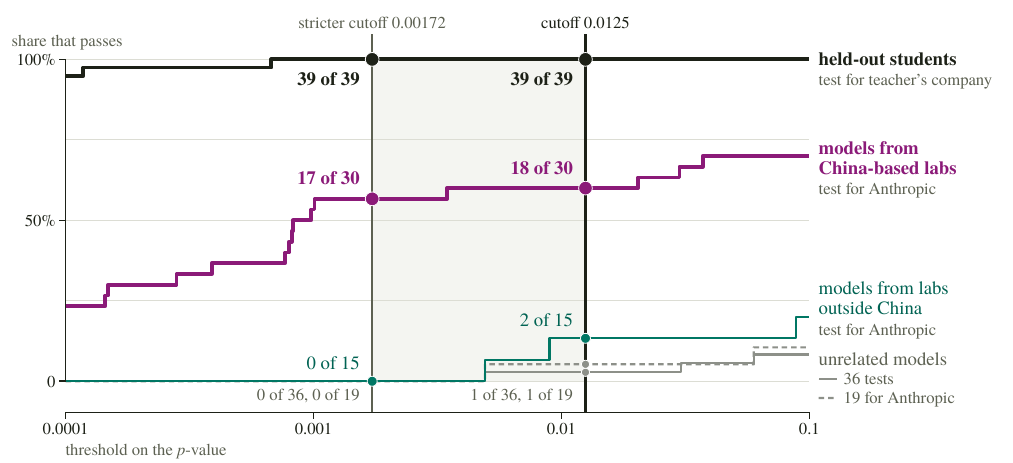}
  \caption{Under our null, held-out students and models from China-based labs pass more often than unrelated models at every threshold drawn. Starred models from labs outside China are left out.}
  \label{fig:app-threshold}
\end{figure}

\begin{figure}[!htbp]
  \centering
  \includegraphics[width=\textwidth]{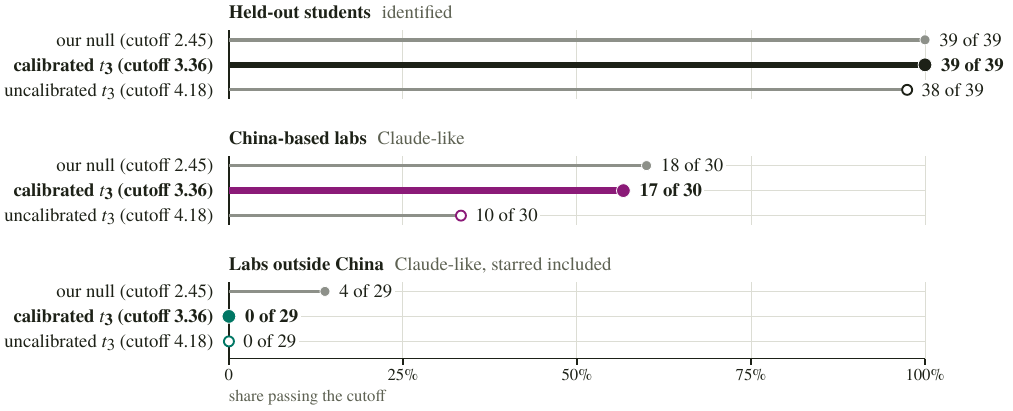}
  \caption{Under the uncalibrated $t_3$ null, 38 of 39 held-out students are identified, and 10 of 30 models from China-based labs are Claude-like, against 18 under our null.}
  \label{fig:app-threshold-tail}
\end{figure}

A thresholded rule could look accurate only around one convenient cutoff.
Under our main null, halving or doubling $\alpha$ keeps every held-out student identified (\cref{fig:app-choices}), whereas halving $\alpha$ under the uncalibrated $t_3$ null lowers held-out recall from 38 to 33.
Among unrelated models, the lone reference false positive on \mbox{LFM2.5-24B-A2B} clears only below $p = 4.92\times10^{-3}$.
For public models, tightening $\alpha$ clears the few Claude-like calls outside China while leaving China-based counts nearly unchanged, whereas a heavier tail lowers China-based counts much further (\cref{fig:app-threshold,fig:app-threshold-tail,tab:sensitivity}).

\subsection{Sensitivity to Reference Model Sets}
\label{app:ref-ablation}

Because each teacher score is standardized against a modest reference pool, a single reference family or size tier could skew the null.
Dropping any reference family in turn or splitting the pool by model size leaves every student identified with zero wrong-company calls (\cref{tab:ref-ablation}).
Random halves of the reference pool likewise catch every held-out student (\cref{fig:app-choices}).
Even seven-model random draws keep a median of all 52 students identified, missing at most one student across the middle 90\% of draws.

\begin{table}[!htbp]
  \centering
  \caption{None of these reference sets misses a student or identifies one as the wrong company.}
  \label{tab:ref-ablation}
  \tabstyle
\begin{tabular}{lrrrrr}
  \toprule
  \tabhead & \multicolumn{2}{c}{Reference models} & Held-out & Calibration & False \\
  \cmidrule(lr){2-3}
  \tabheadbot Reference set & Anthropic & OpenAI & of 39 & of 13 & positives \\
  \midrule
  All & 19 & 17 & 39 & 13 & 1 of 36 \\
  \tabhair
  Without EXAONE & 15 & 13 & 39 & 13 & 1 of 28 \\
  Without LFM & 12 & 10 & 39 & 13 & 0 of 22 \\
  Without Llama & 17 & 15 & 39 & 13 & 1 of 32 \\
  Without Mistral & 18 & 16 & 39 & 13 & 1 of 34 \\
  Without Gemma 4 & 16 & 14 & 39 & 13 & 1 of 30 \\
  Without gpt-oss & 17 & 17 & 39 & 13 & 1 of 34 \\
  \tabhair
  Only 20B or more & 10 & 8 & 39 & 13 & 1 of 18 \\
  Only under 20B & 9 & 9 & 39 & 13 & 0 of 18 \\
  \bottomrule
\end{tabular}

\end{table}

\begin{figure}[!htbp]
  \centering
  \includegraphics[width=\textwidth]{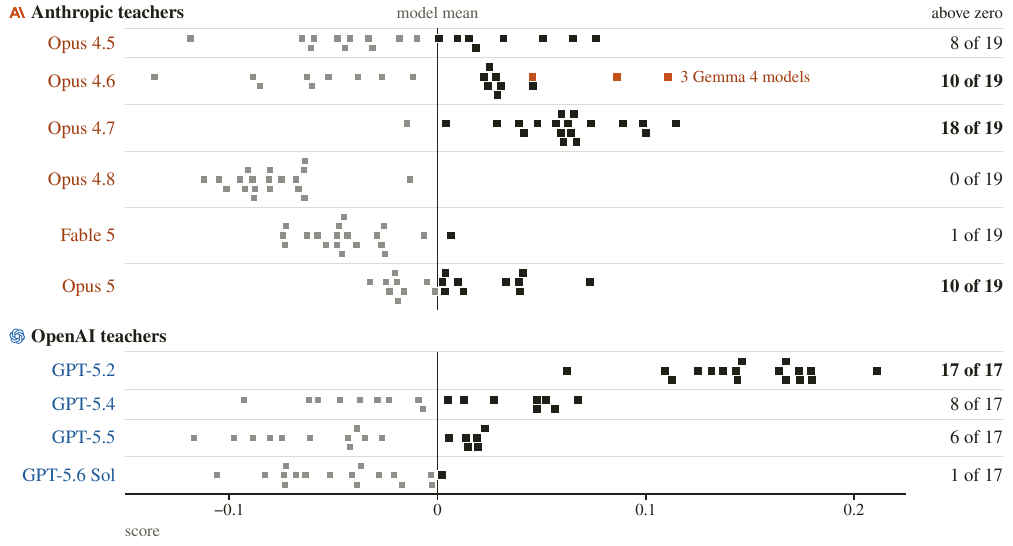}
  \caption{Unrelated models score above zero most often on Opus 4.7 and GPT-5.2, and never on Opus 4.8. Zero is a model's mean over the ten teachers.}
  \label{fig:app-score-unrelated}
\end{figure}

Unrelated models do not center equally on every teacher, scoring above zero on almost all references for Opus~4.7 and on none for Opus~4.8 (\cref{fig:app-score-unrelated}), where recent models outside China (Muse Spark Open, Ergo, and Inkling 2 Mini) also stay negative.
Gemma 4 creates the main spread anomaly because its three models score unusually high on Opus~4.6, though still well below the Opus~4.6 calibration student.
Those three references widen the Opus~4.6 spread $\sigma_T$ well past Opus~4.7, so leaving Gemma 4 out raises the Opus~4.6 calibration student's own-teacher $t$ from 6.79 to 8.22 without changing its company-level call.
Per-tool decomposition traces Gemma 4's lean to free-form shell commands across many runs.
Dropping shell calls cuts Gemma 4 31B's Opus~4.6 score nearly in half (from 0.110 to 0.057) and brings $\sigma_T$ back toward the other teachers, confirming that shared shell phrasing in that family drives the extra variance.

\subsection{Score Formulation and Teacher-Subset Ablations}
\label{app:score-ablation}

Raw cross-entropy loss confounds distillation with general capability, because stronger models predict every teacher's tool calls better.
Taking the log ratio (\cref{eq:saved}) treats general skill as a multiplicative factor on loss, so subtracting each model's ten-teacher mean (\cref{eq:score}) cancels that shared factor out.
Across post-Opus-4.7 public models, this log-ratio centering cuts skill-explained variance from 17\% under a linear score on seven teachers to 2\%.
Omitting mean subtraction misses one held-out student and omitting per-teacher standardization (\cref{eq:standard}) misses none, with zero reference false positives in either case, though both shift public counts (\cref{app:sensitivity}).

Across all 945 teacher subsets retaining both companies, adding teachers steadily lifts held-out recall with zero wrong-company calls (\cref{fig:app-choices}), while a reference false positive appears in 495 subsets.
We also test 120 score variants crossing different loss transforms, standardization rules, and teacher sets.
All but two variants favor China-based labs, and 106 reach a lab-permutation $p \le 0.05$.
Adjusting for the search over all variants yields a search-corrected $p = 0.0028$ across 60{,}000 lab permutations.

\subsection{Public-Model Counts Across Test Variants}
\label{app:sensitivity}

Every variant in \cref{tab:sensitivity} leaves more Claude-like models at China-based labs than at labs outside China, though two mechanical changes also shift the totals.
Dropping per-teacher standardization lowers the China-based count because teachers with wider reference variance dominate an unweighted average.
Dropping mean subtraction pushes counts up on both sides by letting general skill leak back in.
Single-teacher omissions stay bounded by dropping Opus~4.8 at the low end and Opus~4.7 at the high end, and \cref{app:after-opus5} details the pre-Opus-4.7 reference pool.

\begin{table}[!htbp]
  \centering
  \caption{Claude-like models released after Opus 4.7 when we change one choice of our test.}
  \label{tab:sensitivity}
  \tabstyle
\begin{tabular}{lrrr}
  \toprule
  \tabhead & China-based labs & \multicolumn{2}{c}{Other labs} \\
  \cmidrule(lr){3-4}
  \tabheadbot Choice changed & of 30 & unstarred, of 15 & starred, of 14 \\
  \midrule
  \tabmark Our test & 18 & 2 & 2 \\
  \tabhair
  $\alpha=1.72\times10^{-3}$ & 17 & 0 & 0 \\
  $t_3$ null, cutoff 4.18 & 10 & 0 & 0 \\
  $t_3$ null, cutoff calibrated to $\alpha$ & 17 & 0 & 0 \\
  \tabhair
  Without the 7 Liquid AI reference models & 20 & 2 & 4 \\
  104 models released by Opus 4.7 as references & 18 & 0 & 2 \\
  \tabhair
  One teacher left out, 10 choices & 15 to 20 & 0 to 2 & 2 to 4 \\
  Another training seed for the weights, 4 choices & 18 to 19 & 1 to 2 & 2 to 4 \\
  \tabhair
  Without subtracting the teacher mean & 24 & 5 & 3 \\
  Without standardizing each teacher & 12 & 0 & 2 \\
  \bottomrule
\end{tabular}

\end{table}

The separation does not depend on choosing a cutoff.
In threshold-free pairwise comparisons of Anthropic $v_c$, a post-Opus-4.7 model from a China-based lab outranks an unstarred model from another lab in 74\% of pairs, or 73\% with starred models included.

\subsection{Model Scale, Architecture, and Tokenizer Controls}
\label{app:size}

Most Claude-like models from China-based labs exceed our largest reference, Mistral Medium 3.5 (128B), making scale a plausible confound.
Above that size ceiling, however, none of the unstarred models from labs outside China crosses our cutoff while most models from China-based labs do (\cref{tab:controls}).
Adjusting for log parameters, release date, and mean $r_T$ across all post-Opus-4.7 models with known size raises the China-based gap in Anthropic $v_c$ from 0.87 to 0.99.
Lab resampling gives a 95\% confidence interval of $[0.30, 1.63]$ for that adjusted gap.
We also test mixture-of-experts architecture, nonlinear skill terms, and star status across all 59 models, which keeps the gap between 1.73 and 2.30 in $t$ units.
Every one of those seven specifications stays significant under lab permutation ($p \le 0.025$).

Matching each model to its nearest other-lab neighbor in overall tool-call loss rules out a pure capability shift.
All but one of the 18 Claude-like models from China-based labs predict Claude calls with lower loss and GPT calls with higher loss than their matched neighbor.
Across all 133 evaluated models, tokenization does not explain the gap either, even though token length affects unnormalized loss.
Mean characters per token correlates weakly with our log-ratio score ($r = 0.14$, $p = 0.12$).
The linear score does correlate with token length ($r = 0.28$, $p = 0.001$), showing that log-ratio centering removes the tokenizer bias.
More directly, 16 of the 18 Claude-like models from China-based labs share an identical tokenizer with a model that is not Claude-like.

\subsection{Per-Task and Leave-One-Task-Out Stability}
\label{app:single-tasks}

Because scores aggregate over the 39 held-out tasks, a few outlier tasks could in principle drive the signal.
Leaving out any single task keeps every calibration student and all 158 new students identified correctly, without changing the count of Claude-like models from China-based labs.
The China-based advantage is positive on 37 of the 39 tasks individually, and dropping the ten most influential tasks together still leaves the same models above the cutoff.
Across 200 random task halves, model scores correlate at $r = 0.992$, showing that the signal spreads evenly across the benchmark.

\subsection{Public Coding Trajectories and Benchmark Exposure}
\label{app:exposure}

Because the public-model gap concentrates in shell calls, two alternative explanations deserve direct checks: shared training on open 2025 Claude coding datasets and memorization of public $\tau^3$-bench runs.

\paragraph{Open 2025 Claude coding datasets.}
Four public models documented as fine-tuned on 2025 Claude coding runs (FrogBoss-32B-2510, FrogMini-14B-2510, SWE-agent-LM-32B, and R2EGym-32B-Agent) let us test the signature of those datasets directly (\cref{tab:open-coding}).
All four show an inverted profile relative to post-Opus-4.7 models from China-based labs, scoring strongly outside shell calls ($t$ from 2.91 to 3.58) and weakly inside them ($-0.94$ to 1.68).
By contrast, the median post-Opus-4.7 model from a China-based lab reaches 2.88 inside shell calls and 1.82 outside them.
Three caveats limit this comparison: all four documented models start from Qwen bases (where plain Qwen3-32B already reaches 2.67 outside shell calls), our own Claude students retain high scores outside shell calls, and all four datasets predate Opus 4.8.

\begin{table}[!htbp]
  \centering
  \caption{Models documented on 2025 Claude coding runs resemble Claude outside shell calls, whereas later China-based models resemble Claude inside them.}
  \label{tab:open-coding}
  \tabstyle
\tabwithnote{%
  \begin{tabular}{lrrr}
    \toprule
    \tabhead Model (documented 2025 Claude coding data) & All calls & No shell & Shell only \\
    \midrule
    FrogBoss-32B-2510 (Claude Sonnet 4 debugging runs) & 2.52 & 3.58 & 1.44 \\
    FrogMini-14B-2510 (Claude Sonnet 4 debugging runs) & 2.46 & 2.91 & 1.68 \\
    SWE-agent-LM-32B (Claude agent trajectories) & 1.75 & 3.06 & 0.52 \\
    R2EGym-32B-Agent (Claude 3.5 Sonnet v2 runs) & 0.73 & 3.27 & $-$0.94 \\
    \tabhair
    \tabmark Median post-Opus-4.7 China-based model & 3.66 & 1.82 & 2.88 \\
    \bottomrule
\end{tabular}}{Each entry is the Anthropic predictive $t$-statistic under our log-ratio score.}

\end{table}

\paragraph{Character-class decomposition.}
If public models simply memorized public $\tau^3$-bench transcripts, their advantage should appear on unguessable task content such as account IDs, free text, and banking tool names.
Rerunning our score across character classes refutes that prediction (\cref{tab:char-classes}).
On banking arguments (12.5\% of characters), no public model passes and the 18 Claude-like models average $t = -0.67$ against $-0.30$ for other labs, even though 32 of 39 held-out students still pass on those exact characters.
Instead, style characters alone (11.7\% of characters: shell syntax, search options, and JSON spacing) recover 19 of 30 models from China-based labs against 1 of 15 unstarred models from other labs.

\begin{table}[!htbp]
  \centering
  \caption{Style characters recover the public-model gap, whereas unguessable banking arguments identify 32 of 39 students and zero public models.}
  \label{tab:char-classes}
  \tabstyle
\setlength{\tabcolsep}{4pt}
\tabwithnote{%
  \begin{tabular}{L{2.25in}rrrrrlrr}
    \toprule
    \tabhead & & China & Unst. & Star. & Base & Held-out & Mean $t$ & Mean $t$ \\
    \tabheadbot Characters scored & Share & of 30 & of 15 & of 14 & of 38 & of 39 & the 18 & 29 other \\
    \midrule
    All characters & 100.0\% & 18 & 2 & 2 & 0 & 39 & 4.36 & 0.95 \\
    \tabmark Style only (shell syntax, search options, JSON) & 11.7\% & 19 & 1 & 3 & 0 & 38 & 4.44 & 0.72 \\
    Shell syntax & 6.4\% & 19 & 1 & 1 & 0 & 31 & 3.80 & 0.71 \\
    Nested JSON spacing & 3.6\% & 1 & 1 & 0 & 0 & 39 & 1.20 & $-$0.16 \\
    Banking content only & 41.2\% & 18 & 5 & 2 & 0 & 39 & 4.13 & 1.23 \\
    Search queries & 13.6\% & 23 & 6 & 2 & 1 & 38 & 5.24 & 1.39 \\
    Shell patterns and file names & 15.1\% & 0 & 0 & 0 & 2 & 35 & 0.71 & 0.25 \\
    \tabmark Banking arguments (IDs, text, tool names) & 12.5\% & 0 & 0 & 0 & 0 & 32 & $-$0.67 & $-$0.30 \\
    Banking content, string seen in transcript & 32.2\% & 23 & 7 & 2 & 0 & 39 & 6.00 & 1.51 \\
    Banking content, string unseen in transcript & 9.1\% & 0 & 0 & 0 & 1 & 30 & 0.71 & 0.58 \\
    Tool choice & 8.2\% & 0 & 0 & 0 & 0 & 22 (11 wrong) & $-$0.24 & $-$0.48 \\
    \tabhair
    All but style & 88.3\% & 14 & 1 & 0 & 0 & 38 & 3.03 & 0.56 \\
    All but shell syntax & 93.6\% & 9 & 0 & 0 & 0 & 39 & 2.62 & 0.52 \\
    Calls written by Claude & 46.2\% & 15 & 1 & 2 & 2 & 33 & 2.92 & 0.68 \\
    Calls written by GPT & 53.8\% & 8 & 0 & 1 & 0 & 39 & 2.43 & 0.50 \\
    \bottomrule
\end{tabular}}{Counts of Claude-like models in each group after rerunning our score on each character subset. Unst.\ and Star.\ are post-Opus-4.7 unstarred and starred models from labs outside China, Base the pretrained base models, and Held-out our 39 students.}

\end{table}

\paragraph{Direct suffix-exposure probe.}
As a direct check for benchmark exposure, banking tool names in $\tau^3$-bench end in four random digits (for example, \cmd{close\_bank\_account\_7392}), which cost $\log_2(10^4) = 13.3$ bits to guess without seeing the benchmark.
Held-out students trained on the benchmark average about 6 bits on unseen endings, whereas models from other labs average 13.31 bits and the 18 Claude-like models average 10.24 bits (\cref{tab:suffix-probe}).
Flagging every public model that shows any sign of exposure removes nine models (Qwen4-35B-A3B under a stricter exposure index, plus eight later models that predict the random endings as cheaply as students, only four of which are Claude-like).
Excluding all nine exposed models still leaves 13 of 23 models from China-based labs Claude-like against 4 of 27 from other labs (lab-permutation $p = 0.0055$).
One form of contamination stays indistinguishable in principle: a model trained predominantly on Claude's own public runs of $\tau^3$-bench would pass our test, since that is itself training on Claude's outputs.

\begin{table}[!htbp]
  \centering
  \caption{Held-out students predict random 4-digit tool endings in roughly 6 bits, far below the 13.3-bit uniform baseline and most public models.}
  \label{tab:suffix-probe}
  \tabstyle
\tabwithnote{%
  \begin{tabular}{lrr}
    \toprule
    \tabhead Model group & Models & Mean bits for unseen ending \\
    \midrule
    Released before benchmark (Mar 4, 2026), post-trained & 62 & 15.02 \\
    Released before benchmark, base & 26 & 13.04 \\
    Other labs, post-Opus-4.7 & 29 & 13.31 \\
    Non-Claude-like China-based models, post-Opus-4.7 & 12 & 11.52 \\
    \tabmark The 18 Claude-like China-based models & 18 & 10.24 \\
    \tabhair
    Held-out GPT students & 18 & 5.84 \\
    Held-out Claude students & 21 & 6.17 \\
    Untrained Qwen3.5-9B base & 1 & 15.41 \\
    \bottomrule
\end{tabular}}{Uniform guessing across four random digits costs $\log_2(10^4) = 13.3$ bits.}

\end{table}
\section{Low-Power and Null Analyses}
\label{app:weaker-results}

The release-ceiling and version-jump tests in \cref{sec:map} look for sharp post-release shifts, whereas calendar-time slopes lose power because few labs ship models across multiple Claude periods.
\cref{tab:weaker-results} collects these weaker checks, where reported companies are the seven labs listed in public reports (\cref{app:public-list}) and $d$ is their extra rise in closeness to Claude per earlier teacher.

\begin{table}[!htbp]
  \centering
  \footnotesize
  \setlength{\tabcolsep}{4pt}
  \caption{Results weaker than the main ones, where Claude-like means Anthropic $z$ above 2.24 on the 19 reference models.}
  \label{tab:weaker-results}
  \tabtextstyle
\begin{tabular}{L{104pt}L{148pt}L{95pt}L{104pt}}
  \toprule
  \tabhead Result & Comparison & Count or estimate & $p$ \\
  \midrule
  Trend in closeness to Claude with the number of earlier Claude teachers, 127 reads
  & Reported companies against other labs, extra rise $d$ per earlier teacher in standard deviations of the reference models
  & $d$ 0.270 (se 0.152, df~9.32)
  & 0.11 two-sided; 0.0070 in random groups, ${(1{+}8{,}278)/(1{+}1{,}184{,}040)}$ \\
  \tabhair
  Seven reported companies against other labs
  & Alibaba, DeepSeek, MiniMax, Moonshot, StepFun, Xiaomi and Zhipu against all other counted labs, fixed reference set, all years
  & Models 22 of 53 against 4 of 49; companies 7 of 7 against 4 of 17
  & $8.7\times10^{-5}$ for models (one-sided Fisher); 0.019 for companies (company-relabel permutation) \\
  \tabhair
  Rise toward Claude specific to Claude
  & Claude minus OpenAI contrast in $r_T$, before the mean over teachers is subtracted
  & $+0.007$ ($n$ 39) and $+0.010$ ($n$ 57)
  & 0.61 ($n$ 39) and 0.18 ($n$ 57), two-sided \\
  \tabhair
  Moonshot
  & Models of Moonshot, a company that Anthropic's report names, that are Claude-like
  & 1 of 5
  & \tabmuted{n/a} \\
  \tabhair
  Reported links on new models
  & Reported companies against other labs, models released after Nov 27 that are Claude-like; not the frozen test, whose set of models is not complete
  & 2 of 2 against 0 of 3
  & 0.10 (one-sided Fisher) \\
  \bottomrule
\end{tabular}

\end{table}

Treating every release as independent exaggerates the gap between reported companies and other labs, since one company often ships related checkpoints; permuting company labels removes that inflation and weakens the evidence.
Uncentered $r_T$ slopes also fail to separate Claude from OpenAI, so the rise over time is not shown to be specific to Claude.
The slope shifts with the reference set ($d = 0.39$ on the first reference sets against $0.27$ on the main set), and checking fifteen variants (\cref{sec:trend-versions}) makes every trend $p$-value descriptive.

Too few labs have released models after November 27, 2026 to meet the planned minimum of four reported companies and six others, so the final row of \cref{tab:weaker-results} is descriptive.
A negative result does not clear a company, and a borderline positive does not settle provenance on its own.
\cref{app:kimi-case,app:hy4-case} examine Moonshot's Kimi models and Tencent's Hy4 to show both failure modes.

\subsection{Case Study: Moonshot (Kimi K3 and Kimi K3.1 Pro)}
\label{app:kimi-case}

Anthropic's reports name Moonshot \citep{anthropic2026distillation,anthropic2026misuse}, and the joint advisory attributes Kimi K3's training data to Claude Fable 5 \citep{nsa2026advisory}.
Yet among Moonshot's five models, only Kimi K2.5 crosses our Claude cutoff (\cref{tab:case-studies}).
Kimi K3 stays well below the cutoff across all six Anthropic teachers and on Fable 5 alone ($p = 0.21$), even though known Fable 5 students pass reliably (\cref{sec:release-refs}).
Raw losses before centering explain the miss, since Kimi K3 ranks first among post-Opus-4.7 public models on both Anthropic and OpenAI tool calls (\cref{tab:case-studies}).

Held-out command traces show Kimi K3 predicting competing shell conventions from both companies at once.
It pays 1.59 bits on Claude's \cmd{grep -ril}/\cmd{-rl} (against 7.76 for references) while also giving low loss to GPT's capital \cmd{grep -R}, \cmd{head -n 50}, and \cmd{\&\&} chains.
Subtracting a model's ten-teacher mean removes habits shared with both companies, mirroring simulated mixtures of a Claude and a GPT student, 68\% of which are called neither.
Centering on only the three oldest teachers (Opus 4.5, Opus 4.6, and GPT-5.2) restores a Claude-like call for both Kimi K3 ($p = 0.0028$) and Kimi K3.1 Pro ($p = 0.0064$).

Under standard centering, Kimi K3 peaks on Opus 4.8 and GPT-5.6 Sol while dropping steeply on GPT-5.2 (\cref{tab:case-studies}).
Subsequent RL post-training from Kimi K3 to Kimi K3.1 Pro \citep{moonshot2026kimik31pro} raises loss on every teacher, with the shift concentrated outside shell calls.
On non-shell calls, Anthropic $r_T$ drops more than twice as far as OpenAI's ($-0.093$ against $-0.038$), while shell-only scores barely move.
GPT-5.6 Sol drops least among all ten teachers, lifting Kimi K3.1 Pro to second on GPT-5.6 Sol in 2026, yet its GPT-5.2 deficit keeps the OpenAI test below the cutoff, which it still narrowly misses without GPT-5.2 ($p = 0.0137$).

Outside our test, Kimi K3 jumps from zero unquoted \cmd{echo -{}-{}-} and \cmd{sed -n 1,20p} calls in Kimi K2.6 to high rates on NatureBench (\cref{tab:quotes}), and drops quotes on 42.3\% of \cmd{echo -{}-{}-} uses outside Claude Code.
Because Anthropic's threat report alleges that Moonshot relayed some API requests to Claude \citep{anthropic2026misuse}, API-collected traces require endpoint verification.
All scores in \cref{tab:case-studies} come from released open weights, ruling out API relay while leaving the dual-teacher blind spot intact.

\begin{table}[!htbp]
  \centering
  \caption{Per-model decomposition for Moonshot, Tencent, and the highest-scoring comparators on GPT-5.6 Sol. O4.8, G5.6, and G5.2 denote standardized teacher scores $z_T$ on Opus 4.8, GPT-5.6 Sol, and GPT-5.2; * denotes a starred model.}
  \label{tab:case-studies}
  \tabwithnote{\tabstyle
\setlength{\tabcolsep}{4pt}%
\begin{tabular}{lrrrrrrrrr}
  \toprule
  \tabhead & \multicolumn{2}{c}{Raw mean $r_T$} & \multicolumn{2}{c}{$t$ ($p$)} & \multicolumn{3}{c}{Teacher $z_T$} & \multicolumn{2}{c}{No-shell $t$} \\
  \cmidrule(lr){2-3}\cmidrule(lr){4-5}\cmidrule(lr){6-8}\cmidrule(lr){9-10}
  \tabheadbot Model & Anthr. & OpenAI & Anthr. & OpenAI & O4.8 & G5.6 & G5.2 & Anthr. & OpenAI \\
  \midrule
  \tabband{10}{Moonshot family} \\
  \tabhair
  Kimi K2.5 & $+0.139$ & $+0.049$ & $+2.56$ (0.010) & $-2.53$ (0.989) & $+1.44$ & $-1.46$ & $-2.66$ & $+1.96$ & $-1.91$ \\
  Kimi K2.6 & $+0.135$ & $+0.114$ & $+1.15$ (0.133) & $-1.09$ (0.854) & $+1.47$ & $+0.15$ & $-2.48$ & $+0.99$ & $-1.14$ \\
  Kimi K2.7 Code & $+0.064$ & $+0.116$ & $-0.11$ (0.544) & $+0.45$ (0.328) & $+1.84$ & $+2.25$ & $-2.91$ & $-0.30$ & $+0.04$ \\
  Kimi K3 & $+0.359$ & $+0.413$ & $+0.29$ (0.389) & $+0.42$ (0.340) & $+2.85$ & $+2.97$ & $-4.57$ & $+0.07$ & $-0.46$ \\
  Kimi K3.1 Pro & $+0.279$ & $+0.365$ & $-0.29$ (0.612) & $+1.19$ (0.125) & $+2.68$ & $+4.21$ & $-3.97$ & $-1.31$ & $+0.78$ \\
  \midrule
  \tabband{10}{Tencent family} \\
  \tabhair
  Hy3-preview-Base & $+0.199$ & $+0.174$ & $+0.97$ (0.172) & $-1.15$ (0.867) & $+0.39$ & $-0.03$ & $-2.33$ & $+1.32$ & $-1.40$ \\
  Hy-Memory-30B-A3B & $-0.183$ & $-0.260$ & $+3.70$ (0.001) & $-2.32$ (0.983) & $+5.60$ & $-1.24$ & $-3.28$ & $+1.02$ & $-0.96$ \\
  Hy4 base & $-0.060$ & $+0.001$ & $-0.48$ (0.681) & $+0.57$ (0.287) & $-1.04$ & $+1.01$ & $-1.71$ & $+0.92$ & $-0.80$ \\
  \tabmark Hy4 & $+0.074$ & $+0.223$ & $-2.04$ (0.972) & $+2.57$ (0.010) & $+1.41$ & $+4.71$ & $-2.07$ & $-2.09$ & $+1.64$ \\
  \midrule
  \tabband{10}{Other high-scoring models on GPT-5.6 Sol} \\
  \tabhair
  Mistral 5 Flash & $+0.127$ & $+0.208$ & $-0.15$ (0.560) & $+1.05$ (0.154) & $+2.50$ & $+4.13$ & $-4.35$ & $-1.00$ & $+0.55$ \\
  Inkling 2 Small* & $+0.202$ & $+0.334$ & $-1.24$ (0.885) & $+2.22$ (0.021) & $+1.90$ & $+4.07$ & $-1.87$ & $-3.53$ & $+2.80$ \\
  Qwen3.8-2.4T-A95B & $+0.144$ & $+0.251$ & $-0.75$ (0.769) & $+1.71$ (0.054) & $+2.31$ & $+3.89$ & $-2.16$ & $-2.90$ & $+2.58$ \\
  \bottomrule
\end{tabular}
}{Raw mean $r_T$ is averaged over the six Anthropic or four OpenAI teachers before ten-teacher centering. Hy4 is shaded as the sole model of 2026 crossing the OpenAI cutoff ($p \le 0.0125$).}
\end{table}

\subsection{Case Study: Tencent (Hy4 and Hy-Memory-30B-A3B)}
\label{app:hy4-case}

Among the public models of 2026, Tencent's Hy4 \citep{tencent2026hy4fp8} is the sole model called GPT-like (\cref{fig:map-openai}).
Because 1.1 false positives are expected by chance at $\alpha = 0.0125$, a single crossing could reflect base-model noise.
Comparing Hy4 with Hy4 base suggests a real post-training tilt.
Post-training lowers loss on all ten teachers, raising OpenAI raw $r_T$ more than Anthropic's (\cref{tab:case-studies}), with a wider gap outside shell calls ($+0.186$ against $+0.072$).

Hy4 leads all 2026 models on GPT-5.6 Sol (\cref{tab:case-studies}) and exceeds every earlier model on GPT-5.4, GPT-5.5, and GPT-5.6 Sol, while lagging sharply on Opus 4.7 ($z_T = -3.20$).
Comparators with similar GPT-5.6 Sol spikes, such as Kimi K3.1 Pro and Mistral 5 Flash, drop roughly twice as far on GPT-5.2, keeping their four-teacher OpenAI averages below the cutoff while Hy4 crosses (\cref{tab:case-studies}).

Even with that post-training tilt, the GPT-like call is borderline and fails most stability checks.
Hy4 drops below the cutoff under the uncalibrated $t_3$ null ($p = 0.041$) and on the first reference sets ($p = 0.136$).
The call also vanishes without shell calls, when dropping GPT-5.6 Sol, or when removing EXAONE or Gemma 4 from the reference set.
Every linear-score variant misses Hy4, and it fails on three of five training seeds.
No per-character command trace is stored for Hy4, so we cannot test whether it shares GPT's shell flags.

Within Tencent, Hy-Memory-30B-A3B \citep{tencent2026hymemory} moves in the opposite direction, correlating negatively with Hy4 across the ten teachers ($r = -0.53$).
It carries much higher overall loss than Hy4 and loses less on newer Claude teachers than on GPT (\cref{tab:case-studies}).
Its Claude-like call relies entirely on shell commands and disappears once shell calls are removed (\cref{tab:case-studies}), leaving neither Tencent model with a signal that holds across~tool~types.

\subsection{Calendar-Time Trend Variants}
\label{sec:trend-versions}

\cref{tab:trend-versions} checks whether the weak calendar-time slope depends on lab grouping, model subset, size stratum, or time scale, with \cref{fig:closest-claude} plotting the first comparison.
Most slices tilt toward reported labs, yet every pooled confidence interval still includes zero.
Individual trajectories also break the group ordering, since Moonshot declines across Claude releases while outside labs such as Arcee and Google rise faster than most named labs.

\begin{table}[!htbp]
  \centering
  \caption{Of the pooled gaps in rise toward Claude, none has $p<0.05$.}
  \label{tab:trend-versions}
  \tabtextstyle
\fontsize{8}{9.4}\selectfont
\setlength{\extrarowheight}{0.2pt}
\setlength{\tabcolsep}{2.8pt}
\renewcommand{\arraystretch}{1.12}
\begin{tabular}{rL{101pt}L{56pt}L{54pt}L{54pt}L{58pt}L{113pt}}
  \toprule
  \tabhead & Comparison & Labs & First group & Other labs & Gap in rise (two-sided $p$) & Weak or contrary result \\
  \midrule
  \tabband{7}{Closeness to Claude, in standard deviations of the 19 reference models} \\
  \tabhair
  1 & The 20 models closest to Claude ($z$ on the 19 reference models) & China-based, other & 19 of 20 & 1 of 20 & \tabmuted{--} & 34 of 57 models from China-based labs are not Claude-like; the 20th closest is K-EXAONE 2.0, from outside China \\
  \tabhair
  2 & Median model by newest Claude at release, first to last period & 6~named, 18~other & $+0.2$ to $+4.6$ & $-0.5$ to $+0.7$ & \tabmuted{--} & Named median falls in 2 of 6 steps; one model per group in the Opus 4.8 period \\
  \tabhair
  3 & Median model by size: under 10B, 10B to 100B, over 100B & 6~named, 13~other & $+0.6$, $+0.7$, $+3.8$ & $-0.5$, $-0.2$, $+0.6$ & \tabmuted{--} & 22 of 99 models have no known size; only 5 models of other labs are over 100B \\
  \tabhair
  4 & Median model by days since a Claude release: under 30, 30 to 90, over 90 & 6~named, 16~other & $+2.1$, $+4.2$, $+3.1$ & $-0.1$, $+0.8$, $+0.5$ & \tabmuted{--} & 26 of 99 models came out before Opus 4.5; only 3~named models over 90 days \\
  \tabhair
  5 & Closest Claude teacher released before the model & 6~named, no~other & Opus 4.8 for 10 of 19, Opus 4.5 for 5 & \tabmuted{--} & \tabmuted{--} & No other labs to compare; no model is closest to Opus 5 or Fable 5 \\
  \midrule
  \tabband{7}{Rise in closeness per Claude release, median lab} \\
  \tabhair
  6 & All models & 6~named, 10~other & $+0.69$ & $+0.35$ & $+0.29$ (0.091) & Moonshot falls ($-0.53$); Arcee ($+0.90$) rises more than 5~named labs \\
  \tabhair
  7 & Top model of each period & 6~named, 10~other & $+0.70$ & $+0.41$ & \tabmuted{--} & Moonshot falls ($-0.51$); Google ($+1.07$) rises more than every named lab \\
  \tabhair
  8 & All models, per calendar month & 6~named, 10~other & $+0.22$ & $+0.12$ & \tabmuted{--} & Moonshot falls ($-0.31$); Arcee ($+0.22$) rises more than 3~named labs \\
  \tabhair
  9 & China-based labs against labs outside China & 7~China-based, 10~other & $+0.69$ & $+0.35$ & $+0.23$ (0.15) & The 95\% interval includes 0 \\
  \tabhair
  10 & Labs named in any public report & 7~reported, 10~other & $+0.69$ & $+0.35$ & $+0.30$ (0.079) & The medians come from the same labs as in row 9 \\
  \tabhair
  11 & Labs with a model over 100B & 7~reported, 3~other & $+0.69$ & $+0.17$ & $+0.38$ (0.12) & Only 3~other labs; 2.3 degrees of freedom \\
  \tabhair
  12 & By country: China against the US, South Korea, Europe, India & 7~China-based, 5, 2, 1, 1 & $+0.69$ & $+0.45$, $+0.45$, $+0.04$, $+0.26$ & China $+0.23$ (0.15) & US $-0.20$ (0.24), South Korea $-0.25$ (0.47); no fit for Europe and India, with one lab each \\
  \tabhair
  13 & All models pooled, per calendar month, before and after Feb 23, 2026 & 6~named, 18~other & $+0.11$, $+0.34$ & $+0.02$, $+0.04$ & \tabmuted{--} & Other labs steepen too (2.4 times against 3.0); 4 of 6~named labs have one earlier model \\
  \midrule
  \tabband{7}{Pooled gap in the rise per Claude release, all models} \\
  \tabhair
  14 & Four choices of models: all 127, without base models, without starred models, also without StepFun & 7~reported, 28, 28, 18~other; 6~named, 18~other & \tabmuted{--} & \tabmuted{--} & $+0.27$ (0.11), $+0.27$ (0.11), $+0.30$ (0.079), $+0.29$ (0.091) & Every 95\% interval includes 0; the first two sets are identical \\
  \tabhair
  15 & Rise toward Claude and toward GPT, in $r_T$, 39 models & 5~named, 13~other & \tabmuted{--} & \tabmuted{--} & Claude $+0.043$ (0.34), GPT $+0.036$ (0.50) & Difference $+0.007$ (0.61), so the rise is not shown to be specific to Claude \\
  \bottomrule
\end{tabular}
\tabnote{Named: the labs in Anthropic's report. Reported: these and StepFun, which only the advisory names. A lab's rise needs models in two release periods, which 10 of the other labs have; the pooled fits use every lab.}

\end{table}
\section{Documented Training Sources for 2026 Public Models}
\label{app:sources}

\cref{tab:map-sources} lists the documented training sources of the public models of 2026, grouped into China-based labs and labs outside China, setting the stars of \cref{sec:map} and \cref{app:public-list}.
A model receives a star if its documentation or linked dataset cards report training on weights or outputs of another lab's model (or, for K-EXAONE 2.0, tool-use runs from unnamed teachers), whereas citing another lab's model only for filtering, verification, or ordering adds no star.
Because labs vary in how openly they disclose upstream generators, more detailed documentation draws more stars while an unstarred row means only that the sources we read are silent or that we read none, so \cref{sec:map} and \cref{app:public} report counts both with and without starred models.

\begingroup
\tabcatalogstyle\tabcitetie
\setlength{\LTcapwidth}{\linewidth}
\setlength{\LTpre}{10pt}
\begin{longtable}{A{43.5pt}N{113pt}L{\dimexpr\linewidth-8\tabcolsep-259pt\relax}L{102.5pt}}
  \caption{Documented training sources of the public models of 2026. *Documented as trained on outputs or weights of another lab's model.}%
  \label{tab:map-sources}\\
  \toprule
  \tabhead\normalfont Developer & Model & Documented training sources & Source \\
  \midrule
  \endfirsthead
  \multicolumn{4}{@{}l}{\tabcontinued} \\[2pt]
  \toprule
  \tabhead\normalfont Developer & Model & Documented training sources & Source \\
  \midrule
  \endhead
  \bottomrule
  \endfoot
  \bottomrule
  \addlinespace[-2pt]
  \multicolumn{4}{@{}l@{}}{\tabnotebox{Where an entry names no model of another lab, the sources that we read are silent, and the lab may still have used one. ``No source read'' means that we read no source on the training data of the model, and a citation beside it only identifies the model.}} \\
  \endlastfoot
  \tabgroup{4}{China-based labs}
  Alibaba & Qwen3-Coder-Next & Starts from the base of Qwen3-Next. Synthetic data and distillation use Qwen3-Coder-480B-A35B-Instruct, a model of the same lab. & \citep{alibaba2026qwen3codernext} \\*
  & Qwen3.5-27B, Qwen3.6-27B, Qwen3.6-35B-A3B, Qwen3.8-27B, Qwen4-35B-A3B & Cards state pre-training and post-training. No data source or model named. & \citep{qwen3.5, alibaba2026qwen3627b, alibaba2026qwen3635ba3b, alibaba2026qwen3827b, alibaba2026qwen435ba3b} \\*
  & Qwen3.5-35B-A3B, Qwen3.5-397B-A17B, Qwen3.5-9B & \tabmuted{No source read.} & \citep{qwen3.5} \\*
  & Qwen3.8-2.4T-A95B & \tabmuted{No source read.} & \\
  \tabbreak
  DeepSeek & DeepSeek-V4-Flash, DeepSeek-V4-Pro & Pre-training data extends that of DeepSeek-V3. Post-training ends with on-policy distillation from ``more than ten teacher models'', which are not named. & \citep{deepseek2026v4} \\*
  & DeepSeek-V4-Flash-0731, DeepSeek-V4-Pro-0813 & \tabmuted{No source read.} & \citep{deepseek2026v4} \\*
  & DeepSeek-V4.1-Flash & ``Trained from scratch''. On-policy distillation from ``over 40 teacher models'', which are not named. & \citep{deepseek2026v41} \\*
  & DeepSeek-V4.1-Flash-1017 & \tabmuted{No source read.} & \citep{deepseek2026v41} \\*
  & DeepSeek-V4.1-Flash-1214 & \tabmuted{No source read.} & \\
  \tabbreak
  inclusionAI & Ling-3.0-tiny & Common Crawl and the lab's own crawl. Synthetic data from its own Ling-2.6 models. & \citep{inclusionai2026ling30tiny} \\
  \tabbreak
  MiniMax & MiniMax-M2.7 & \tabmuted{No source read.} & \citep{minimax2026m27} \\*
  & MiniMax-M3 & \tabmuted{Not stated in the sources read.} & \citep{minimax2026m3} \\*
  & MiniMax-M3.1-Flash & Builds on MiniMax-M3. No data source named. & \citep{minimax2026m31flash} \\
  \tabbreak
  Moonshot & Kimi K2.5 & Continued pre-training of Kimi K2 Base, then SFT and RL. No model of another lab named. & \citep{moonshot2026kimik25} \\*
  & Kimi K2.6 & \tabmuted{No source read.} & \citep{moonshot2026kimik26} \\*
  & Kimi K2.7 Code & Built on Kimi K2.6. No data source named. & \citep{moonshot2026kimik27code} \\*
  & Kimi K3 & Synthetic trajectories from ``domain-specialized models from the prior Kimi series'', then multi-teacher on-policy distillation. & \citep{moonshot2026kimik3} \\*
  & Kimi K3.1 Pro & Post-trained from Kimi K3 with RL. & \citep{moonshot2026kimik31pro} \\
  \tabbreak
  StepFun & Step 3.5 Flash & Synthetic data, generator not named. Distillation from its own expert models. DeepSeek-R1 and gpt-oss-120b are named only as a filter and a verifier. & \citep{stepfun2026step35flash} \\*
  & Step 3.7 Flash,\newline Step 5 Preview & \tabmuted{No source read.} & \citep{stepfun2026step37flash, stepfun2026step5preview} \\
  \tabbreak
  Tencent & Hy-Memory-30B-A3B & Starts from Hy3-30B-A3B. Distillation from the Hy3 flagship model of the same lab. & \citep{tencent2026hymemory} \\*
  & Hy4 & \tabmuted{No source read.} & \citep{tencent2026hy4fp8} \\*
  & Hy4 base & \tabmuted{No source read.} & \\
  \tabbreak
  Xiaomi & MiMo-V2.5 & SFT, RL and multi-teacher on-policy distillation. Teachers not named. & \citep{xiaomi2026mimov25} \\*
  & MiMo-V2.6-Flash-RL, MiMo-V2.6-Pro-RL & RL after a cold start from the model's own rewritten turns. No data source or model named. & \citep{xiaomi2026mimov26} \\*
  & MiMo-V2.6-Flash-MOPD, MiMo-V2.6-Pro-MOPD & Starts from the RL checkpoint of the same size. On-policy distillation from ``several domain-specialized teachers'', which are not named. & \citep{xiaomi2026mimov26} \\*
  & MiMo-V2.5-Pro & \tabmuted{No source read.} & \\
  \tabbreak
  Zhipu & GLM-4.7-Flash & \tabmuted{No source read.} & \citep{zhipu2026glm47flash} \\*
  & GLM-5 & Synthetic data by rejection sampling. Distillation from its own earlier checkpoints. GPT-5.2 and Gemini 3 Pro Preview are named only for checking that problems are solvable. & \citep{zhipu2026glm5} \\*
  & GLM-5.1, GLM-5.2 & \tabmuted{No source read.} & \citep{zhipu2026glm5} \\*
  & GLM-5.3 & Same base model as GLM-5.2, with new post-training. No data source named. & \citep{zhipu2026glm53} \\*
  & GLM-5.3-Flash & A newly trained base model. No data source named. & \citep{zhipu2026glm5} \\
  \midrule
  \tabgroup{4}{Labs outside China}
  \tabmark AI2 & Olmo Hybrid Think SFT* & SFT on Dolci-Think-SFT-7B. The report names GPT-4.1 as the generator of part of that data. & \citep{allenai2026olmohybrid} \\*
  \tabmark & SERA-32B* & Card lists Qwen3-32B as base model and GLM-4.6 as teacher. & \citep{allenai2026sera32b} \\
  \tabbreak
  AI21 & Jamba2 3B & Starts from Jamba 1.5 pre-training, then SFT, DPO and RL. No data source or model named. & \citep{ai212026jamba23b} \\
  \tabbreak
  Amazon & Ergo & Synthetic data from ``its own and third-party general-purpose AI models''. The third-party models are not named. & \citep{amazon2026ergo} \\
  \tabbreak
  Cohere & North Mini Code & \tabmuted{Not stated in the sources read.} & \citep{cohere2026northminicode} \\
  \tabbreak
  Google & Gemma 4 26B A4B,\newline Gemma 4 31B, Gemma 4 E2B & Post-training ``similar'' to that of Gemma 3, which uses distillation from a teacher that is not named. & \citep{google2026gemma4} \\*
  & Gemma 4 E4B & \tabmuted{Not stated in the sources read.} & \citep{google2026gemma4} \\
  \tabbreak
  \tabmark IBM & Granite-4.1-30B* & IBM's disclosure lists the Llama-Nemotron post-training dataset, whose card lists DeepSeek-R1 and Qwen2.5 models among its generators. & \citep{ibm2026granite41, bercovich2025llamanemotron} \\*
  \tabmark & Granite-4.2-30B*, Granite-4.2-3B* & IBM's disclosure lists Nemotron-Cascade-2-SFT-Data, with ``responses generated by DeepSeek-V3.2, DeepSeek-V3.2-Speciale, and gpt-oss-120b''. & \citep{ibm2026granite42, ibm2026disclosures, nvidia2026cascade2data} \\*
  \tabmark & Granite-4.2-8B* & Synthetic code from IBM's CodeAlchemy pipeline, whose paper prompts gpt-oss-20b for the rewrites. & \citep{ibm2026granite42, gupta2026codealchemy} \\
  \tabbreak
  Kakao & Kanana-2-30B-A3B, Kanana-2-3B & Post-trained with SFT and RL. No data source or model named. & \citep{kakao2026kanana230b, kakao2026kanana23b} \\
  \tabbreak
  LG & EXAONE 4.5 & Generators of its captioning and chain-of-thought data are not named. & \citep{lgai2026exaone45} \\*
  \tabmark & K-EXAONE 2.0* & Report states training on tool-use runs from teacher models that it does not name (arXiv 2608.04505, sections 4.3 and 5.1.2). & \citep{lgai2026kexaone2} \\
  \tabbreak
  Liquid AI & LFM2-24B-A2B & The LFM2 report names five Qwen3 models in an ensemble used only to order training examples by difficulty. & \citep{liquidai2026lfm224ba2b} \\*
  & LFM2.5-1.2B-Thinking & \tabmuted{Not stated in the sources read.} & \citep{liquidai2026lfm2512bthinking} \\*
  & LFM2.5-2.6B & SFT, RL and on-policy distillation from specialist teachers. No model of another lab named. & \citep{liquidai2026lfm2526b} \\*
  & LFM2.5-24B-A2B, LFM3-1.7B & \tabmuted{Post-training data not described in the sources read.} & \citep{liquidai2026lfm2524ba2b, liquidai2026lfm317b} \\
  \tabbreak
  Meta & Muse Glimmer & Distilled from Muse Spark, a model of the same lab. & \citep{meta2026museglimmer30b} \\*
  & Muse Glimmer 1.5 & Data are public, third-party and Meta product data. No model of another lab named. & \citep{meta2026museglimmer15} \\*
  & Muse Spark Open & Data include synthetically generated data. No generator named. & \citep{meta2026musesparkopen} \\
  \tabbreak
  \tabmark Microsoft & AesCode* & Base model Qwen3-VL-8B-Instruct. SFT demonstrations built with GPT-5.5. & \citep{microsoft2026aescode8b} \\*
  \tabmark & Fara1.5-27B* & Fine-tuned from Qwen3.5-27B on FaraGen1.5 data, in which a ``GPT-5.4-based solver'' attempts each task. & \citep{microsoft2026fara15} \\*
  \tabmark & FrogBoss-32B-2510*, FrogMini-14B-2510* & Fine-tuned from Qwen3-32B and Qwen3-14B on debugging trajectories generated by Claude Sonnet~4. & \citep{microsoft2025frogmini} \\
  \tabbreak
  Mistral & Leanstral 1.5, Leanstral 2603 & \tabmuted{No source read.} & \citep{mistral2026leanstral15, mistral2026leanstral2603} \\*
  & Mistral Medium 3.5 & \tabmuted{Not stated in the sources read.} & \citep{mistralai2026mistralmedium35} \\*
  & Mistral 5 Nano Preview,\newline Mistral 5 Flash Preview & Cards are silent on post-training data. Jointly pre-trained with NVIDIA. & \citep{mistral2026nemochonknano, mistral2026nemochonkflash} \\
  \tabbreak
  \tabmark NVIDIA & Nemotron 3 Ultra* & Card lists generators of synthetic data, among them DeepSeek-V3, Qwen3-235B-A22B, DeepSeek-R1-0528, gpt-oss-120b and GPT-5.5. Claude Sonnet~4 is listed for filtering only. & \citep{nvidia2026nemotron3ultra} \\*
  \tabmark & Nemotron 3.5 Bolt* & Post-trained from Google's Gemma 4 E4B. Card lists synthetic data from GLM-4.7, DeepSeek-V3.2 and DeepSeek-V4-Pro. & \citep{nvidia2026nemotron35bolt} \\*
  \tabmark & Nemotron 3.5 Super VL* & Card lists synthetic data from DeepSeek-V4-Pro and GLM-5.2, and names Kimi K3 for private datasets. & \citep{nvidia2026nemotron35supervl} \\*
  \tabmark & Nemotron-Cascade-2-30B-A3B* & Its SFT dataset card has ``responses generated by DeepSeek-V3.2, DeepSeek-V3.2-Speciale, and gpt-oss-120b''. & \citep{nvidia2026nemotroncascade2, nvidia2026cascade2data} \\
  \tabbreak
  \tabmark OpenLLM-France & Luciole-23B-Instruct-1.1*, Luciole-8B-Instruct-1.1* & In the post-training dataset card, the preference pairs ``were generated with Qwen3-32B and Qwen3-0.6B''. & \citep{openllmfrance2026luciole11, openllmfrance2026postdata} \\
  \tabbreak
  \tabmark Reflection & Beam-1.0* & The report's pool of coding tasks includes Scale-SWE, whose tasks were generated with DeepSeek-V3.1 or DeepSeek-V3.2 and whose problem statements were written with Gemini~3 Pro. Other ``open source models'' in the pipeline are not named. & \citep{reflection2026beam, zhao2026scaleswe} \\
  \tabbreak
  Sarvam AI & Sarvam-105B-1711 & \tabmuted{Not stated in the sources read.} & \citep{sarvam2026sarvam105b} \\*
  & Sarvam-105B & \tabmuted{No source read.} & \citep{sarvam2026sarvam105b} \\
  \tabbreak
  Thinking Machines & Inkling 2 Mini & ``Distilled from a larger internal Inkling model''. & \citep{thinkingmachines2026inkling2mini} \\*
  \tabmark & Inkling 2 Small* & The launch post describes two of its training mixtures as ``mostly'' trajectories sampled from Kimi K3. & \citep{thinkingmachines2026inkling2small} \\*
  & Inkling & ``Internal models and third party models'' were used in the synthetic data pipeline. The third-party models are not named. & \citep{thinkingmachines2026inkling} \\
  \tabbreak
  \tabmark Zyphra & ZAYA1-8B* & Mid-training and SFT use open reasoning datasets such as OpenMathReasoning, whose card gives DeepSeek-R1 or QwQ-32B as the generation model. & \citep{zyphra2026zaya18b, moshkov2025openmathreasoning} \\
\end{longtable}
\endgroup

\end{document}